\documentclass[letterpaper]{article} 
\usepackage{aaai2027-arxiv}
\usepackage[hyphens]{url}  
\usepackage{graphicx} 
\usepackage{natbib}  
\usepackage{caption} 
\usepackage{algorithm}
\usepackage{algorithmic}

\usepackage{booktabs}
\usepackage{multirow}

\usepackage{amsmath}
\usepackage{amssymb}
\usepackage{tabularx}
\usepackage{colortbl}
\usepackage[hidelinks,linktoc=all]{hyperref}

\makeatletter
\newcommand{\appendixcontents}{%
  \pdfbookmark[0]{Appendix Contents}{appendix-contents}%
  \section*{Appendix Contents}%
  \begingroup
    \small
    \@starttoc{toc}%
  \endgroup
}
\makeatother

\title{DRPAD: A Dynamic-Aware and Robust Paradigm for Time Series Anomaly Detection}
\author{
    Yujue Zhou\textsuperscript{\rm 1},
    Kaixiang Yang\textsuperscript{\rm 1},
    Hong Peng\textsuperscript{\rm 1},
    Jiarong Liu\textsuperscript{\rm 1},
    Shuanghua Yang\textsuperscript{\rm 2}\corresponding
}
\affiliations{
    \textsuperscript{\rm 1}School of Artificial Intelligence, Yunnan University, Kunming, China\\
    \textsuperscript{\rm 2}Beijing Normal-Hong Kong Baptist University, Zhuhai, China\\
    yangsh@uic.edu.cn
}

\begin{document}

\maketitle
\pagestyle{plain}
\thispagestyle{plain}
\addtocontents{toc}{\protect\setcounter{tocdepth}{-1}}

\begin{abstract}
Forecasting and reconstruction-based anomaly
detectors score discrepancies between observations and model
estimates, but their reliability can be degraded by distribution
heterogeneity, anomaly-contaminated contexts, and sparse
dimension-wise anomalies. We propose DRPAD, a plug-in refinement
framework for frozen forecasting and sliding-window reconstruction detectors.
DRPAD combines Segmentation-Based Normalization (SN), Safeguarded Context
Replacement (SCR), and Peak-Dimension Logarithmic Evidence Fusion (PD-Log).
SN is consistently applied
to the fitting, calibration, and test sequences to align
regime-dependent scales. SCR limits context contamination by inserting
target-aligned estimates only into subsequently processed replay contexts while
retaining the pre-replacement error at the scored target, and
PD-Log restores calibrated peak-dimension evidence diluted by
average aggregation.
Across 14 detectors and five metrics, the mean relative gain is 11.56\% on 180 TSB-AD M series and 11.58\% on nine original uncut datasets.
\end{abstract}


\section{Introduction}

Estimation-based time series anomaly detection (TSAD) is commonly instantiated
by forecasting and sliding-window reconstruction. A forecasting detector
estimates the next observation from a historical window, whereas a
sliding-window reconstruction detector reconstructs a window and extracts the
estimate associated with a target point. Despite their different window
geometry, both families rank anomalies from the discrepancy between the
observed vector and a model-derived estimate
\cite{zhao2020multivariate[6],zhang2022cat[7],deng2021graph[8],tuli2022tranad15}.

Improving the underlying estimator is therefore useful but incomplete: a more
accurate estimate does not automatically produce a reliable anomaly ranking.
This paper focuses on three reliability problems that arise after an
estimation-based detector has been trained.

\textbf{Distribution Heterogeneity.} Changes in operating regimes, environment,
or user behavior can shift the normal scale of each dimension. The same
squared error may be negligible in one segment but anomalous in another,
making global scoring brittle under distribution shift
\cite{shift1,shift2,afmf}.
\textbf{Anomaly-Induced Context Contamination.}
An anomalous observation can enter the input contexts used
for subsequent target points, thereby degrading later estimates
and propagating spurious anomaly evidence~\cite{afmf}.
\textbf{Sparse-Dimension Anomaly Dilution.} Averaging errors across dimensions can suppress decisive
evidence concentrated in only a few variables.

\begin{figure*}[t]
  \centering
  \includegraphics[width=0.98\textwidth]{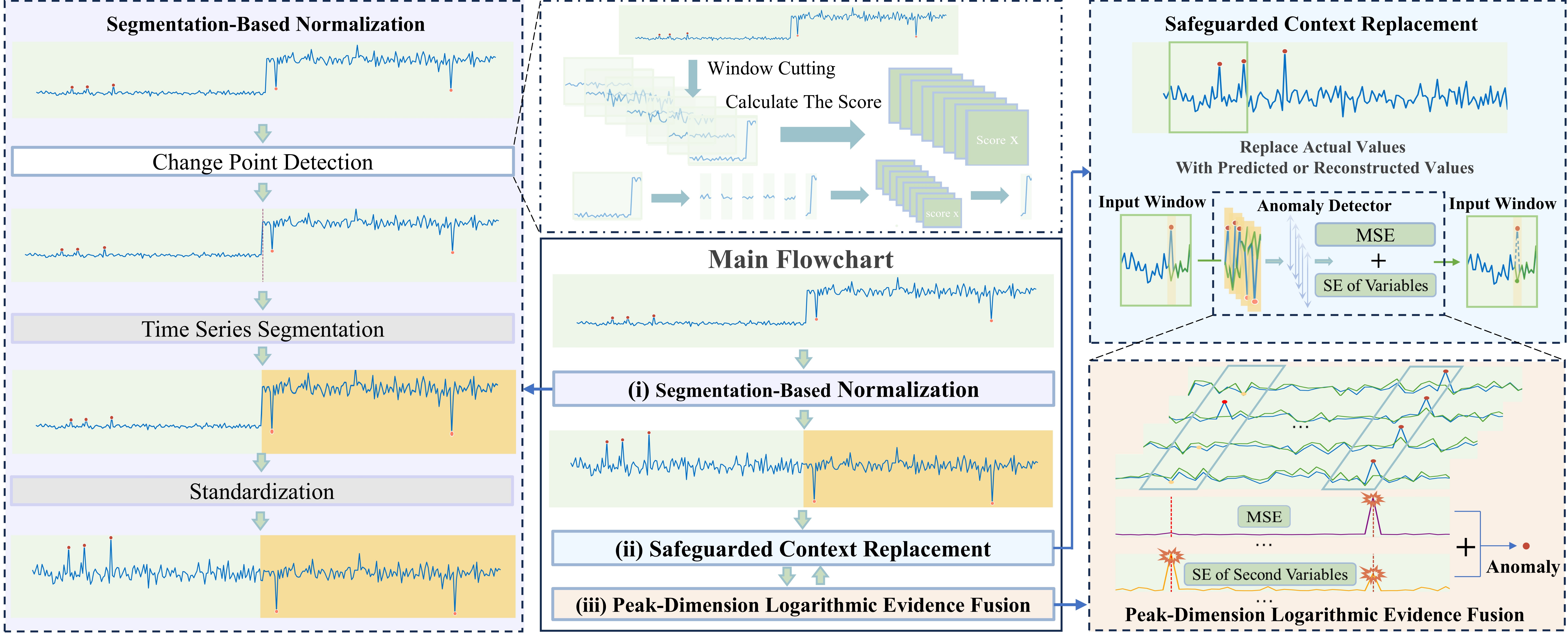}
\caption{Overview of DRPAD, comprising segmentation-based
normalization, safeguarded context replacement, and
peak-dimension logarithmic evidence fusion.}
  \label{fig:main_image}
\end{figure*}

These reliability issues have been observed in different forms, but are
typically addressed separately and often within a specific detector
family. We instead investigate whether they can be mitigated through a
unified post-estimation framework that operates on frozen forecasting
and reconstruction detectors. To this end, we propose DRPAD, which
combines Segmentation-Based Normalization (SN), Safeguarded Context
Replacement (SCR), and Peak-Dimension Logarithmic Evidence Fusion
(PD-Log). Our contributions are summarized as follows:

\begin{itemize}
    \item We propose DRPAD, a unified post-estimation refinement
    framework for frozen forecasting and sliding-window reconstruction
    detectors. Through time-aligned estimates and anomaly evidence,
    DRPAD supports both detector families while preserving their native
    architectures, parameters, and scoring geometries.

    \item DRPAD integrates three complementary mechanisms:
    Segmentation-Based Normalization aligns regime-dependent scales;
    Safeguarded Context Replacement decouples anomaly scoring from
    context repair through evidence-preserving chronological replay and
    safeguards against erroneous propagation; and Peak-Dimension
    Logarithmic Evidence Fusion recovers calibrated dimension-wise
    evidence diluted by average aggregation.

    \item We derive a sufficient condition under which replacing
    anomaly-contaminated observations reduces subsequent forecasting
    error. Experiments with 14 forecasting and reconstruction hosts
    improve all five dataset-averaged metrics on each track, while ablations examine
    the complementary effects of the three modules.
\end{itemize}

\section{Related Work}

\textbf{Forecasting- and Reconstruction-Based TSAD.}
Forecasting detectors score next-point errors~\cite{zhao2020multivariate[6],deng2021graph[8],wu2022timesnet23,tuli2022tranad15,audibert2020usad18,song2023memto,jin2024multi_aaai_f,deng2021graph_aaai_f}, whereas
reconstruction detectors score window reconstruction errors
\cite{zhou2023one_ofa,wang2024timemixer,luo2024moderntcn,wu2022timesnet,goswami2024moment,wu2025catch,shen2021time_aaai_r,sun2026state_aaai_r}. DRPAD refines compatible hosts through a common
time-alignment requirement under each native detection protocol rather than
introducing another host architecture.

\textbf{Anomaly-Induced Context Contamination.}
Unlike work on corrupted training data, DRPAD addresses
anomalous test observations that enter the input contexts used for
subsequent forecasting or reconstruction targets. Compared with forecasting-oriented
PAM \cite{afmf}, SCR separates original and replay evidence and
extends guarded context refinement to compatible reconstruction
hosts.

\textbf{Normalization under Distribution Heterogeneity.}
Distribution shift changes the normal scale of time-series observations and
can make raw errors incomparable across regimes. RevIN was introduced to
improve forecasting under distribution shift~\cite{shift1}, and AFMF uses
Local Instance Normalization to reduce local scale inconsistency for anomaly
detection~\cite{afmf}. SN instead detects regimes in the given sequence and
performs segment-wise standardization before host estimation, so local
low-amplitude anomalies are not suppressed by high-amplitude segments.

\section{Method}
\label{sec:method}

Figure~\ref{fig:main_image} summarizes the DRPAD framework.

\subsection{Problem Formulation and Unified Host Abstraction}

Let \(\mathbf{x}_t\in\mathbb R^D\) denote the multivariate observation at
physical time \(t\). Let \(\mathbf{u}_t\) denote the working-scale observation
actually processed by the host: after SN it is the segment-normalized value,
and without SN \(\mathbf{u}_t=\mathbf{x}_t\). We refer to each frozen
forecasting or reconstruction detector refined by DRPAD as a host detector, or
simply a host. Let \(\ell_H\) denote the host's native input-window length,
and write \(\ell=\ell_H\) when no ambiguity arises. For
every valid physical target time \(t\), the host returns a strictly
time-aligned estimate \(\hat{\mathbf{u}}_t\). In the MSE instantiation
used here, the dimension-wise squared anomaly evidence and global averaged
evidence are
\begin{equation}
\varepsilon_{t,d}
=
\left(u_{t,d}-\hat{u}_{t,d}\right)^2,\quad
g_t
=
\frac{1}{D}\sum_{d=1}^{D}\varepsilon_{t,d}.
\end{equation}

For one-step forecasting, the input-index set is
\begin{equation}
\mathcal I_t
=
\{t-\ell,\ldots,t-1\},
\quad
\mathcal A_t
=
\{t-\ell,\ldots,t\},
\end{equation}
and the host input is the ordered subsequence
\((\mathbf{u}_j)_{j\in\mathcal I_t}\). Hence, the scored target
\(\mathbf{u}_t\) is excluded from the forecasting input.

For sliding-window reconstruction,
\begin{equation}
\mathcal I_t
=
\{t-a_H,\ldots,t+\ell_H-1-a_H\},
\quad
\mathcal A_t
=
\mathcal I_t,
\end{equation}
where \(a_H\in\{0,\ldots,\ell_H-1\}\) is inherited from the host's native
pointwise scoring protocol. It is not tuned by DRPAD:
\(a_H=\ell_H-1\) for endpoint-scoring hosts and equals the corresponding
fixed interior position for center- or offset-scoring hosts. The host input is
again the corresponding ordered subsequence.

DRPAD preserves these native estimation geometries and requires only that the
estimate and anomaly evidence be assigned to the same physical target time.

The three DRPAD modules act at different layers. SN changes the input scale,
SCR changes only subsequent replay contexts, and PD-Log changes the final anomaly
score. None of them updates host-model parameters.

\subsection{Training and Calibration Protocol}

The official normal training interval is partitioned chronologically into a
fitting set, a purge interval, and a calibration set
\(\mathcal C=\{T_{\mathrm{cal}}^{\mathrm{start}},\ldots,
T_{\mathrm{cal}}^{\mathrm{end}}\}\). The host detector is trained only on the
fitting set. The purge interval prevents input windows used for fitting and
calibration from sharing observations. The calibration set does not update the
host and supplies the normal scores used to estimate the global threshold.

Let \(\mathcal A_t\) be the host-aligned span associated with target
time \(t\). Define $\mathcal C_{\mathrm{eff}}
=
\left\{t\in\mathcal C:\mathcal A_t\subseteq\mathcal C\right\}.$

Thus, \(\mathcal C_{\mathrm{eff}}\) contains exactly the valid calibration
target indices with complete host-aligned spans. For forecasting, it excludes the
initial targets that lack a complete historical window. For centered
reconstruction with
\begin{equation}
\mathcal A_t=\{t-c,\ldots,t,\ldots,t+r\},
\end{equation}
the effective set is
\begin{equation}
\mathcal C_{\mathrm{eff}}
=
\left\{
t:T_{\mathrm{cal}}^{\mathrm{start}}+c\le t\le
T_{\mathrm{cal}}^{\mathrm{end}}-r
\right\}.
\end{equation}
For the fitting prefix \(\mathcal F\), define \(\mathcal F_{\mathrm{eff}}\) analogously as the valid targets with complete host-aligned spans inside \(\mathcal F\).

With \(q=0.995\) and \(\alpha=1-q\), the thresholds are
\begin{equation}
\tau_g
=
Q_q\!\left(
\{g_t:t\in\mathcal C_{\mathrm{eff}}\}
\right),
\end{equation}
\begin{equation}
\tau_d
=
Q_q\!\left(
\{\varepsilon_{t,d}:t\in\mathcal F_{\mathrm{eff}}\}
\right),
\quad
d=1,\ldots,D.
\end{equation}
Here \(Q_q(\cdot)\) denotes the empirical \(q\)-quantile,
\(\mathbf 1(\cdot)\) is the indicator function, and
\((a)_+=\max(a,0)\).
PD-Log uses \(\max(\tau_d,\epsilon)\) for numerical stability. Neither
test observations nor test labels are used to estimate \(\tau_g\) or
\(\tau_d\).

\subsection{Segmentation-Based Normalization}

SN addresses distribution heterogeneity before the host is invoked.
Scale variation in time series is fundamentally caused by
\textit{distributional shift} \cite{shift1}, which reflects dynamic changes in
local statistical properties. Without comparable local scales, an identical
MSE value can indicate normal behavior in a high-amplitude regime and an
anomaly in a low-amplitude regime.

The process begins with the detection of coarse change points using the Pruned
Exact Linear Time (PELT) algorithm~\cite{killick2012optimal}. In large-scale
time series, directly applying PELT with fine granularity across the entire
sequence incurs substantial computational cost---its dynamic programming
structure leads to a time complexity of \( \mathcal{O}(n^2) \).

To alleviate this, we adopt a \textbf{two-stage detection strategy}. In the
coarse stage, PELT is executed with a jump parameter
\( \mathrm{jump} = \lfloor 0.001n \rfloor \), allowing the algorithm to skip
intermediate points during optimization. This adjustment reduces the
complexity from \( \mathcal{O}(n^2) \) to approximately \( \mathcal{O}(n) \),
as only a small fraction of candidate boundaries are evaluated.

In the refined stage, each coarse change point \(c_i\) in
\(\mathcal{C}_1=\{c_1,\dots,c_m\}\) is locally examined within its
neighborhood \( [c_i - R, c_i + R] \) using a sliding-window discrepancy
function (see~\cite{ruptures}). Since both the window size and the number of
coarse change points are far smaller than \( n \), this refinement contributes
only a negligible additional cost, yielding an overall complexity of
\( \mathcal{O}(n) \). More details of the proof can be found in Appendix~\ref{appendix:math2}.

All change points are detected algorithmically from the
corresponding sequence. Let \(S_j\) be a detected segment with length \(T_j\). The segment
statistics are computed per dimension:
\begin{equation}
\mu_{j,d}
=
\frac{1}{T_j}
\sum_{t\in S_j}x_{t,d},
\quad
\sigma_{j,d}
=
\sqrt{
\frac{1}{T_j}
\sum_{t\in S_j}
(x_{t,d}-\mu_{j,d})^2+\epsilon
}.
\end{equation}
The normalized value is
\begin{equation}
u_{t,d}=\frac{x_{t,d}-\mu_{j,d}}{\sigma_{j,d}},
\quad t\in S_j.
\end{equation}
The concatenated working-scale sequence \((\mathbf{u}_t)\) is then supplied to
the forecasting or compatible reconstruction host. SN therefore provides a
more comparable input scale; SCR next protects temporal contexts on that
scale.

\begin{figure}[t]
  \centering
  \includegraphics[width=0.95\columnwidth]{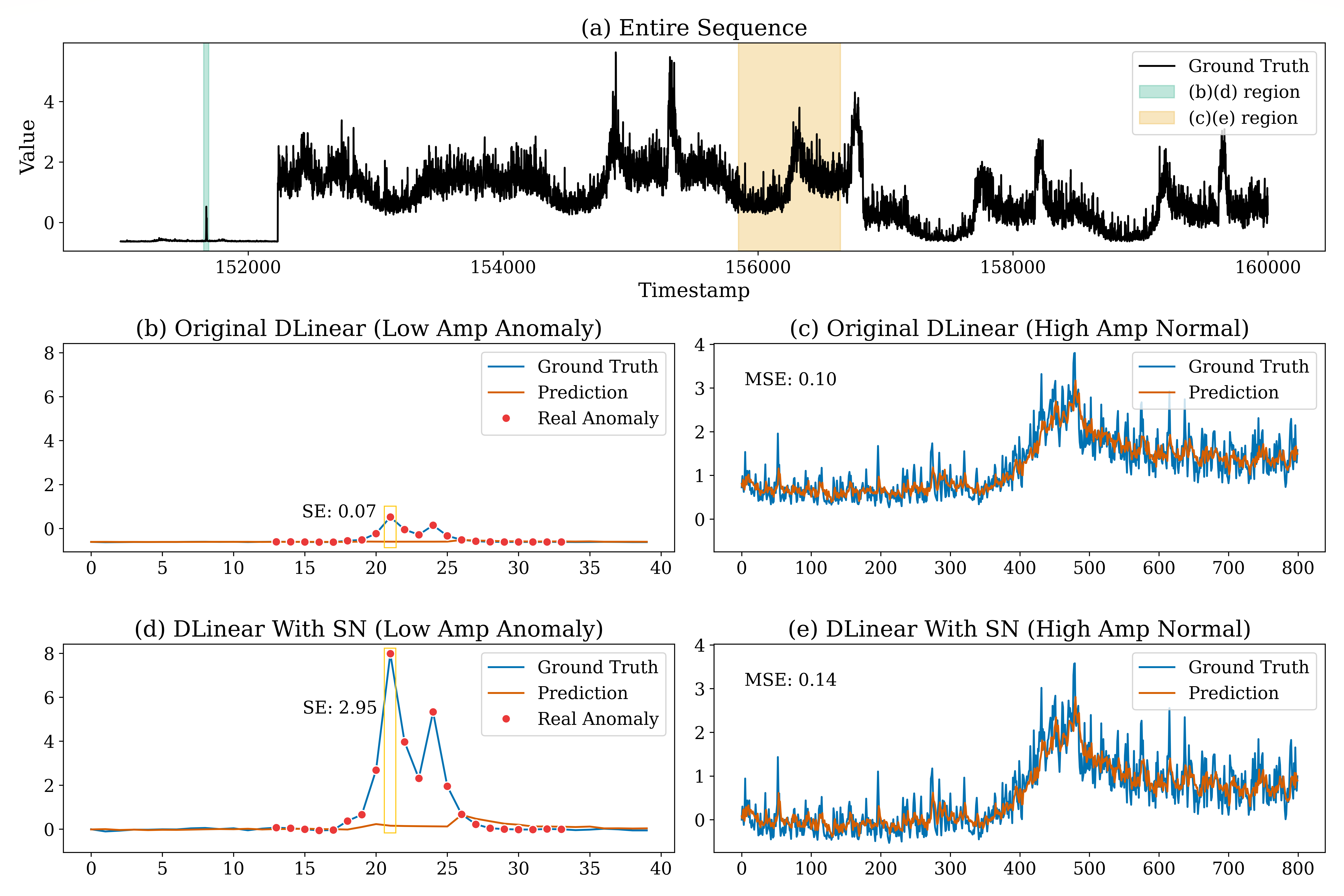}
\caption{Global versus segment-wise normalization. SN
rescales low- and high-amplitude regimes independently,
making the local anomaly more distinguishable.}
  \label{fig:SN}
\end{figure}

To illustrate the effect of segment-wise normalization, Figure~\ref{fig:SN}
shows that global normalization can be dominated by high-amplitude segments or
extreme values. In the low-amplitude region, the anomaly under the original
globally normalized score has SE \(0.07\), below the normal high-amplitude MSE of \(0.10\).
After SN, the same local anomaly is evaluated against its segment scale, with
SE increasing to \(2.95\), above the high-amplitude MSE of \(0.14\).

\subsection{Safeguarded Context Replacement}

\textbf{Original pass.}
SCR first applies the host's native protocol to the original working-scale
test sequence and caches each time-aligned estimate
\(\hat{\mathbf{u}}_{t,\mathrm{orig}}\), together with
\begin{equation}
\varepsilon_{t,d,\mathrm{orig}}
=
\left(u_{t,d}-\hat{u}_{t,d,\mathrm{orig}}\right)^2,
\end{equation}
\begin{equation}
g_{t,\mathrm{orig}}
=
\frac1D\sum_{d=1}^{D}\varepsilon_{t,d,\mathrm{orig}},
\end{equation}
\begin{equation}
I_{t,\mathrm{orig}}
=
\mathbf 1\left(g_{t,\mathrm{orig}}>\tau_g\right).
\end{equation}
These cached quantities support the sequence-level gate,
local-support test, and final evidence retention.

\textbf{Sequence-level gate.}
Let \(\mathcal T_{\mathrm{valid}}\) be the set of valid test target
times at which the host's native protocol returns a time-aligned estimate
and global evidence. The original trigger rate is
\begin{equation}
\pi_{\mathrm{orig}}
=
\frac{1}{|\mathcal T_{\mathrm{valid}}|}
\sum_{t\in\mathcal T_{\mathrm{valid}}}
I_{t,\mathrm{orig}}.
\end{equation}
Define the sequence-level safety ceiling
\begin{equation}
\pi_{\max}=\alpha+\rho(1-\alpha),
\end{equation}
where \(\rho\) is fixed before test scoring. This upper bound prevents
excessive replacement when original triggers are already widespread. If
\(\pi_{\mathrm{orig}}>\pi_{\max}\), SCR terminates after the original pass:
chronological replay and all context write-backs are skipped, and
\begin{equation}
\varepsilon_{t,d,\mathrm{SCR}}
=
\varepsilon_{t,d,\mathrm{orig}},
\qquad
g_{t,\mathrm{SCR}}
=
g_{t,\mathrm{orig}}.
\end{equation}
Replay evidence \(\varepsilon_{t,d,R}\) is defined only when
\(\pi_{\mathrm{orig}}\le \pi_{\max}\). SN preprocessing and PD-Log
scoring still run in either case.

\textbf{Chronological replay.}
Conditioned on \(\pi_{\mathrm{orig}}\le \pi_{\max}\), replay processes
\(t\in\mathcal T_{\mathrm{valid}}\) in increasing physical time. At
each target time, the host returns the time-aligned
estimate \(\hat{\mathbf{u}}_{t,R}\) from the current replay context. The
replay evidence is computed against the original working-scale observation:
\begin{equation}
\varepsilon_{t,d,R}
=
\left(u_{t,d}-\hat{u}_{t,d,R}\right)^2,\quad
g_{t,R}
=
\frac1D\sum_d\varepsilon_{t,d,R},
\end{equation}
and only after this evidence is cached does SCR decide whether to accept the
replacement. The anomaly evidence for \(t\) remains tied to the original
\(\mathbf{u}_t\) before any accepted substitution at \(t\) is exposed. An
accepted replacement is written only into subsequent replay contexts; it never
deletes or recomputes the current evidence, and earlier target times are not
revisited. This chronological rule is independent of the target position:
the native input-index set \(\mathcal I_t\) determines the estimation
geometry, while replay always advances by increasing physical time \(t\).

\textbf{Original and replay-only triggers.}
An original replacement candidate satisfies
\(I_{t,\mathrm{orig}}=1\), equivalently
\(g_{t,\mathrm{orig}}>\tau_g\). A replay-only candidate satisfies
\(I_{t,\mathrm{orig}}=0\) and \(g_{t,R}>\tau_g\) and requires local support.
For either trigger, SCR writes the replay estimate \(\hat{\mathbf u}_{t,R}\)
into subsequent contexts after caching the evidence at \(t\).

\paragraph{Minimum local support.}
The support neighborhood is used only as a statistical safeguard
for replay-only candidates and need not coincide with the host
input window. Let \(b\) denote the SCR support anchor, defined as
\begin{equation}
b
=
\begin{cases}
\lfloor \ell/2\rfloor,
& \text{for forecasting hosts},\\
a_H,
& \text{for reconstruction hosts}.
\end{cases}
\end{equation}

The support neighborhood and its original-trigger count are
\begin{equation}
\mathcal N_t
=
\left\{
j\in\mathcal T_{\mathrm{valid}}:
t-b\le j\le t+\ell-1-b
\right\},
\end{equation}
\begin{equation}
N_t
=
\sum_{j\in\mathcal N_t}
I_{j,\mathrm{orig}}.
\end{equation}

For an even forecasting context length, this convention places one additional
support position on the historical side. For example, when \(\ell=96\),
\begin{equation}
\mathcal N_t
=
\{t-48,\ldots,t+47\}
\cap\mathcal T_{\mathrm{valid}}.
\end{equation}
For reconstruction hosts, the support neighborhood instead follows the native
output anchor \(a_H\).

For \(B\sim\operatorname{Binomial}(\ell,\alpha)\), the support threshold is
\begin{equation}
\label{eq:local_support_threshold}
k
=
\min
\left\{
r\in\{0,\ldots,\ell\}:
\Pr(B\ge r)<\alpha
\right\}.
\end{equation}
For \(\ell=96\) and \(\alpha=0.005\), this gives \(k=4\).
A replay-only candidate is accepted only if \(N_t\ge k\), whereas
original-pass triggers bypass this local-support requirement.

\textbf{Final retained evidence.}
When replay is executed, the SCR output retains the stronger dimension-wise
evidence:
\begin{equation}
\begin{aligned}
\varepsilon_{t,d,\mathrm{SCR}}
  &= \max\!\left(\varepsilon_{t,d,\mathrm{orig}},\varepsilon_{t,d,R}\right),\\
g_{t,\mathrm{SCR}}
  &= \frac{1}{D}\sum_{d=1}^{D}\varepsilon_{t,d,\mathrm{SCR}}.
\end{aligned}
\end{equation}
PD-Log always consumes \(\varepsilon_{t,d,\mathrm{SCR}}\) and
\(g_{t,\mathrm{SCR}}\).

\begin{algorithm}[t]
\caption{Safeguarded Context Replacement}
\label{alg:scr}
\begin{algorithmic}[1]
\STATE \textbf{Original pass:} score the original working-scale sequence and
cache \(\hat{\mathbf u}_{t,\mathrm{orig}}\), \(\varepsilon_{t,\cdot,\mathrm{orig}}\),
\(g_{t,\mathrm{orig}}\), \(I_{t,\mathrm{orig}}\).
\IF{\(\pi_{\mathrm{orig}}>\pi_{\max}\)}
\STATE Output the original evidence and stop.
\ENDIF
\STATE Initialize the replay context as the original working-scale sequence.
\FOR{\(t\in\mathcal T_{\mathrm{valid}}\) in increasing order}
\STATE Score \(t\) from the replay context and cache
\(\hat{\mathbf u}_{t,R}\), \(\varepsilon_{t,\cdot,R}\), \(g_{t,R}\).
\IF{\(I_{t,\mathrm{orig}}=1\) or \((g_{t,R}>\tau_g\ \text{and}\ N_t\ge k)\)}
\STATE Write \(\hat{\mathbf u}_{t,R}\) into later replay contexts.
\ENDIF
\ENDFOR
\STATE Output
\(\varepsilon_{t,d,\mathrm{SCR}}=\max(\varepsilon_{t,d,\mathrm{orig}},
\varepsilon_{t,d,R})\) and \(g_{t,\mathrm{SCR}}\).
\end{algorithmic}
\end{algorithm}

\subsection{Peak-Dimension Logarithmic Evidence Fusion}

To address Sparse-Dimension Anomaly Dilution, we introduce
\textbf{Peak-Dimension Logarithmic Evidence Fusion (PD-Log)}. PD-Log consumes
the final SCR evidence rather than a separate replay-only evidence term:
\begin{equation}
r_t
=
\max_{1\le d\le D}
\frac{
\varepsilon_{t,d,\mathrm{SCR}}
}{
\max(\tau_d,\epsilon)
},
\quad
z_t=(r_t-1)_+,
\end{equation}
\begin{equation}
s_t^{\mathrm{DRPAD}}
=
g_{t,\mathrm{SCR}}
+
\tau_g\log(1+z_t).
\end{equation}
The maximum extracts the strongest dimension-wise anomaly evidence, while
\(\tau_d\) removes normal-error scale differences across dimensions. The
positive part keeps only the portion above the calibrated dimension threshold,
and \(\log(1+z_t)\) provides concave compression. Multiplying by
\(\tau_g\)
matches the added term to the global score scale, so no extra \(\lambda\) is
introduced. PD-Log is a continuous fusion rule, not a hard logical OR. If no
dimension exceeds its threshold, then
\(s_t^{\mathrm{DRPAD}}=g_{t,\mathrm{SCR}}\); for
nonnegative errors,
$
s_t^{\mathrm{DRPAD}}\ge g_{t,\mathrm{SCR}}.
$
This property preserves the SCR global evidence while adding continuous
ranking evidence when a sparse dimension crosses its calibrated normal range.

\subsection{Theoretical Analysis of the Forecasting Replacement Primitive}

SCR applies to forecasting and compatible reconstruction hosts, but a
comparable closed-form analysis for sliding-window reconstruction would require
host-specific assumptions on overlapping-window dependencies, the host-inherited
score anchor \(a_H\), reconstruction operators, temporal error correlation, and
replay-induced dependencies. We therefore analyze only the forecasting
replacement primitive. The derivation below supports the intuition that
replacing a contaminated historical observation with a model estimate can
reduce later forecasting error under stated assumptions.

We adopt a linear forecasting model for the main calculation, with additional
details in Appendix~\ref{appendix:math}. The sine wave is used because it keeps the replacement
effect analytically tractable.

To construct the test set, we add Gaussian noise to the standard time series in order to simulate realistic noise perturbations. The noisy test sequence is defined as:
\(x_t = f(t) + \varepsilon_t,\quad \varepsilon_t \sim \mathcal{N}(0, \sigma^2)\),
where \(\varepsilon_t\) is Gaussian noise. To introduce anomalies, we inject a bias \(\Delta_i\) at a random time \(i\), where \(\Delta_i \sim \mathcal{D}\) with mean \(\mu_\Delta\) and variance \(\sigma_\Delta^2\).
The corresponding anomalous point becomes:
\begin{equation}
x_i = f(i) + \varepsilon_i+ \Delta_i.
\end{equation}

We use a single-layer fully connected network to predict the next value based on the past \(L\) observations:
\begin{equation}
\hat{x}_t = \sum_{j=1}^{L} w_j x_{t-j} + b.
\end{equation}
We compare two settings:

\paragraph{Baseline Group: Standard Forecasting without Correction.}
Without replacement, the forecasting window retains the
contaminated observation $x_{t-i}=f(t-i)+\epsilon_{t-i}+\Delta$.

Suppose at time $t$, the input window contains an anomalous value at time step $t-i$ (i.e., a randomly occurring anomaly at time $k$), modeled as $x_{t-i} = f(t-i) + \varepsilon_{t-i} + \Delta$. The predicted value at time $t$ is:

\begin{equation}
\hat{x}_t = \sum_{j\ne i}^{L} w_j f(t-j) + \varepsilon_{t-j} + b + w_i f(t-i) + \varepsilon_{t-i} + \Delta,
\end{equation}

where $w_i$ is the weight associated with the anomalous input. Substituting into the prediction error expression yields:

\begin{equation}
e_t = \hat{x}_t - \left(f(t) + \varepsilon_t\right) = \sum_{j=1}^L w_j \varepsilon_{t-j} - \varepsilon_t + w_i \Delta.
\end{equation}

The mean squared error (MSE) is defined as $\mathrm{MSE} = \mathbb{E}[e_t^2]$. Taking expectation over noise and anomaly distributions, we obtain:

\begin{align}
\mathrm{MSE}_{\text{Baseline}} 
&= \mathbb{E}\!\left[\!\left(\sum_{j=1}^{L} w_j \varepsilon_{t-j} - \varepsilon_t\right)^2\!\right]
  + \mathbb{E}[(w_i \Delta)^2] \\
&= \sigma^2 \!\left(1 + \sum_{j=1}^{L} w_j^2\right)
  + w_i^2 (\sigma_\Delta^2 + \mu_\Delta^2).
\end{align}

where $\sigma^2$ is the variance of noise, and $\sigma_\Delta^2$, $\mu_\Delta^2$ denote the variance and mean of the anomaly magnitude $\Delta$.

\paragraph{Forecasting Replacement Primitive.}
The replacement primitive substitutes the contaminated historical value with
the model estimate at that time and then uses the modified history for later
forecasting. This is the basic operation that SCR safeguards at the sequence
level.

In the case where the input window contains a single anomalous point $x_{t-i}$, we replace it with the prediction value of the model at that time step, i.e., $\hat{x}_{t-i}$. The replaced input becomes:
\begin{equation}
x_{t-i}^\prime = \hat{x}_{t-i} = f(t-i) + \varepsilon_{t-i} + e_{t-i},
\end{equation}

where $e_{t-i} = \hat{x}_{t-i} - \left(f(t-i) + \varepsilon_{t-i}\right)$ is the historical prediction error. As proven in Appendix~\ref{E[e_t] = 0}, the expectation satisfies $\mathbb{E}[e_{t-i}] = 0$, and we denote its variance by $\mathrm{Var}(e_{t-i}) = \sigma_e^2$.

Under this replacement, the predicted value at time $t$ is denoted by $\hat{x}_t^\prime$, with error:

\begin{equation}
e_t^\prime = \hat{x}_t^\prime - \left(f(t) + \varepsilon_t\right) = \sum_{j=1}^{L} w_j \varepsilon_{t-j} - \varepsilon_t + w_i e_{t-i}.
\end{equation}

Substituting into the MSE expression:

\begin{equation}
\begin{aligned}
(e_t')^2
&= \underbrace{\left(\sum_{j=1}^L w_j \varepsilon_{t-j} - \varepsilon_t\right)^2}_{\text{A}} \\
&\quad + \underbrace{2\left(\sum_{j=1}^L w_j \varepsilon_{t-j} - \varepsilon_t\right)(w_i e_{t-i})}_{\text{B}} + \underbrace{(w_i e_{t-i})^2}_{\text{C}} .
\end{aligned}
\end{equation}

Taking expectations, terms $A$ and $C$ yield the noise and
historical-error variances, respectively. Term $B$ contains
dependent cross-terms because $e_{t-i}$ shares historical noise
with the current input window; expanding them as detailed in
Appendix~\ref{appendix:math} gives

\begin{equation}
\resizebox{0.96\linewidth}{!}{$\displaystyle
\mathrm{MSE}_{\mathrm{rep}} =
\sigma^2 \left(1 + \sum_{j=1}^{L} w_j^2\right)
+ w_i^2 \sigma_e^2
+ 2w_i \sigma^2 \left(\sum_{k=1}^{L-i} w_{i+k}w_{k} - w_i\right).
$}
\end{equation}

The difference in mean squared error between the control and experimental groups is:

\begin{equation}
\resizebox{0.96\linewidth}{!}{$\displaystyle
\mathrm{MSE}_{\text{Baseline}} - \mathrm{MSE}_{\mathrm{rep}} =
w_i^2 \left(\sigma_\Delta^2 + \mu_\Delta^2 - \sigma_e^2\right)
- 2w_i \sigma^2 \left(\sum_{k=1}^{L-i} w_{i+k}w_{k} - w_i\right).
$}
\end{equation}

Thus, the replacement primitive improves forecasting MSE when the second-order moment of anomaly deviation satisfies:

\begin{equation}
\label{eq:main_inequality1}
\mathbb{E}[\Delta^2] = \sigma_\Delta^2 + \mu_\Delta^2 > \sigma_e^2 + 2\sigma^2\left(\frac{\sum_{k=1}^{L-i} w_{i+k}w_{k}}{w_i} - 1\right).
\end{equation}

where \(\sigma_\Delta^2+\mu_\Delta^2\) denotes the second-order moment of the
anomaly signal. To examine the condition numerically, the original simulation
constructs a lagged feature matrix \(X \in \mathbb{R}^{n \times L}\) and
target vector \(y \in \mathbb{R}^n\), fitting a ridge regression model to
obtain weights \(w \in \mathbb{R}^L\).

The heatmap values are all close to 1.0, with a minimum of 0.9990; the
heatmap and detailed simulation settings are provided in Appendix~\ref{appendix: Numerical Simulation}.

Because the regression weight \(w_i\) depends on data-driven estimates, a
closed-form characterization of Eq.~\eqref{eq:main_inequality1} is difficult in
the general case. To obtain analytical intuition, we consider a simplified
data-generating process with \(x_t=\sin(t)\), which preserves the structure of
the replacement condition while making the bound tractable.

Under this specialization, we use the following assumptions. When the weight reaches the local optimal value, the partial derivative of the loss function for each weight $w_j$ can be considered to be zero, that is $\frac{\partial \mathcal{L}}{\partial w_j} = 0,\ \forall j = 1, 2, \ldots, L$, and derive the following equation:
\begin{equation}
\sum_{i=1}^{L} w_i \cos(i-j) = \cos(j),\ \forall j = 1, 2, \ldots, L.
\end{equation}

For a sinusoidal input, Appendix~\ref{Weights} adopts the large-window
approximation $w_j\approx 2L^{-1}\cos(j)$. For a fixed contaminated
lag $r$ with $|\cos(r)|\geq c>0$, the excess prediction-error variance
and overlap-dependent covariance term are both $O(L^{-1})$. Denoting
the right-hand side of Eq.~\eqref{eq:main_inequality1} by $T_{L,r}$,
we obtain
\begin{equation}
T_{L,r}
=
\sigma^2\left(1+O(L^{-1})\right).
\end{equation}
Hence, replacement reduces the expected one-step forecasting MSE if
\begin{equation}
\mathbb{E}[\Delta^2]
=
\sigma_\Delta^2+\mu_\Delta^2
>
T_{L,r}.
\end{equation}
Thus, the threshold approaches $\sigma^2$ at rate $O(L^{-1})$; see
Appendix~\ref{appendix:math} for derivations and scope.

\begin{table*}[t]
\centering 
{\small
\setlength{\tabcolsep}{2.5pt} 
\resizebox{0.98\textwidth}{!}{ 
\begin{tabular}{l ccccc ccccc} 
\toprule 
\multirow{2}{*}{Model} & \multicolumn{5}{c}{Average across TSB-AD M datasets} & \multicolumn{5}{c}{Average across 9 original (uncut) datasets} \\ 
\cmidrule(lr){2-6} \cmidrule(lr){7-11}
& VUS-PR & VUS-ROC & AUC-PR & AUC-ROC & F1 & VUS-PR & VUS-ROC & AUC-PR & AUC-ROC & F1 \\ 
\midrule 
\multicolumn{11}{l}{ \textit{Reconstruction-based models} } \\
\midrule 
OFA & 0.2820\hphantom{\raisebox{-0.5ex}{\small$\uparrow$00.00\%}} & 0.7465\hphantom{\raisebox{-0.5ex}{\small$\uparrow$00.00\%}} & 0.2332\hphantom{\raisebox{-0.5ex}{\small$\uparrow$00.00\%}} & 0.6805\hphantom{\raisebox{-0.5ex}{\small$\uparrow$00.00\%}} & 0.2996\hphantom{\raisebox{-0.5ex}{\small$\uparrow$00.00\%}} 
& 0.2614\hphantom{\raisebox{-0.5ex}{\small$\uparrow$00.00\%}} & 0.5723\hphantom{\raisebox{-0.5ex}{\small$\uparrow$00.00\%}} & 0.2187\hphantom{\raisebox{-0.5ex}{\small$\uparrow$00.00\%}} & 0.5318\hphantom{\raisebox{-0.5ex}{\small$\uparrow$00.00\%}} & 0.2789\hphantom{\raisebox{-0.5ex}{\small$\uparrow$00.00\%}} \\ 
\textbf{OFA\_w\_DRPAD} & \textbf{0.3482}\raisebox{-0.5ex}{\small$\uparrow$23.48\%} & \textbf{0.7773}\raisebox{-0.5ex}{\small$\uparrow$4.13\%} & \textbf{0.3445}\raisebox{-0.5ex}{\small$\uparrow$47.73\%} & \textbf{0.7432}\raisebox{-0.5ex}{\small$\uparrow$9.21\%} & \textbf{0.4017}\raisebox{-0.5ex}{\small$\uparrow$34.08\%} 
& \textbf{0.3059}\raisebox{-0.5ex}{\small$\uparrow$17.02\%} & \textbf{0.6014}\raisebox{-0.5ex}{\small$\uparrow$5.09\%} & \textbf{0.2593}\raisebox{-0.5ex}{\small$\uparrow$18.56\%} & \textbf{0.5742}\raisebox{-0.5ex}{\small$\uparrow$7.97\%} & \textbf{0.3217}\raisebox{-0.5ex}{\small$\uparrow$15.35\%} \\ 
\addlinespace[2pt] 
TimeMixer-Recon & 0.3110\hphantom{\raisebox{-0.5ex}{\small$\uparrow$00.00\%}} & 0.6882\hphantom{\raisebox{-0.5ex}{\small$\uparrow$00.00\%}} & 0.2733\hphantom{\raisebox{-0.5ex}{\small$\uparrow$00.00\%}} & 0.6476\hphantom{\raisebox{-0.5ex}{\small$\uparrow$00.00\%}} & 0.3183\hphantom{\raisebox{-0.5ex}{\small$\uparrow$00.00\%}} 
& 0.2927\hphantom{\raisebox{-0.5ex}{\small$\uparrow$00.00\%}} & 0.6419\hphantom{\raisebox{-0.5ex}{\small$\uparrow$00.00\%}} & 0.2448\hphantom{\raisebox{-0.5ex}{\small$\uparrow$00.00\%}} & 0.5894\hphantom{\raisebox{-0.5ex}{\small$\uparrow$00.00\%}} & 0.3015\hphantom{\raisebox{-0.5ex}{\small$\uparrow$00.00\%}} \\ 
\textbf{TimeMixer-Recon\_w\_DRPAD} & \textbf{0.3548}\raisebox{-0.5ex}{\small$\uparrow$14.06\%} & \textbf{0.7047}\raisebox{-0.5ex}{\small$\uparrow$2.41\%} & \textbf{0.3094}\raisebox{-0.5ex}{\small$\uparrow$13.20\%} & \textbf{0.6687}\raisebox{-0.5ex}{\small$\uparrow$3.25\%} & \textbf{0.3553}\raisebox{-0.5ex}{\small$\uparrow$11.63\%} 
& \textbf{0.3251}\raisebox{-0.5ex}{\small$\uparrow$11.07\%} & \textbf{0.6678}\raisebox{-0.5ex}{\small$\uparrow$4.03\%} & \textbf{0.2684}\raisebox{-0.5ex}{\small$\uparrow$9.64\%} & \textbf{0.6127}\raisebox{-0.5ex}{\small$\uparrow$3.95\%} & \textbf{0.3284}\raisebox{-0.5ex}{\small$\uparrow$8.92\%} \\ 
\addlinespace[2pt] 
ModernTCN & 0.3353\hphantom{\raisebox{-0.5ex}{\small$\uparrow$00.00\%}} & 0.7015\hphantom{\raisebox{-0.5ex}{\small$\uparrow$00.00\%}} & 0.3216\hphantom{\raisebox{-0.5ex}{\small$\uparrow$00.00\%}} & 0.6665\hphantom{\raisebox{-0.5ex}{\small$\uparrow$00.00\%}} & 0.3684\hphantom{\raisebox{-0.5ex}{\small$\uparrow$00.00\%}} 
& 0.3198\hphantom{\raisebox{-0.5ex}{\small$\uparrow$00.00\%}} & 0.6654\hphantom{\raisebox{-0.5ex}{\small$\uparrow$00.00\%}} & 0.2956\hphantom{\raisebox{-0.5ex}{\small$\uparrow$00.00\%}} & 0.6187\hphantom{\raisebox{-0.5ex}{\small$\uparrow$00.00\%}} & 0.3412\hphantom{\raisebox{-0.5ex}{\small$\uparrow$00.00\%}} \\ 
\textbf{ModernTCN\_w\_DRPAD} & \textbf{0.3770}\raisebox{-0.5ex}{\small$\uparrow$12.43\%} & \textbf{0.7181}\raisebox{-0.5ex}{\small$\uparrow$2.36\%} & \textbf{0.3570}\raisebox{-0.5ex}{\small$\uparrow$11.02\%} & \textbf{0.6878}\raisebox{-0.5ex}{\small$\uparrow$3.20\%} & \textbf{0.4003}\raisebox{-0.5ex}{\small$\uparrow$8.67\%} 
& \textbf{0.3487}\raisebox{-0.5ex}{\small$\uparrow$9.04\%} & \textbf{0.6892}\raisebox{-0.5ex}{\small$\uparrow$3.58\%} & \textbf{0.3194}\raisebox{-0.5ex}{\small$\uparrow$8.05\%} & \textbf{0.6415}\raisebox{-0.5ex}{\small$\uparrow$3.69\%} & \textbf{0.3669}\raisebox{-0.5ex}{\small$\uparrow$7.53\%} \\ 
\addlinespace[2pt] 
TimesNet & 0.2529\hphantom{\raisebox{-0.5ex}{\small$\uparrow$00.00\%}} & 0.6813\hphantom{\raisebox{-0.5ex}{\small$\uparrow$00.00\%}} & 0.2284\hphantom{\raisebox{-0.5ex}{\small$\uparrow$00.00\%}} & 0.6322\hphantom{\raisebox{-0.5ex}{\small$\uparrow$00.00\%}} & 0.2790\hphantom{\raisebox{-0.5ex}{\small$\uparrow$00.00\%}} 
& 0.2386\hphantom{\raisebox{-0.5ex}{\small$\uparrow$00.00\%}} & 0.6421\hphantom{\raisebox{-0.5ex}{\small$\uparrow$00.00\%}} & 0.2119\hphantom{\raisebox{-0.5ex}{\small$\uparrow$00.00\%}} & 0.5793\hphantom{\raisebox{-0.5ex}{\small$\uparrow$00.00\%}} & 0.2647\hphantom{\raisebox{-0.5ex}{\small$\uparrow$00.00\%}} \\ 
\textbf{TimesNet\_w\_DRPAD} & \textbf{0.3667}\raisebox{-0.5ex}{\small$\uparrow$45.01\%} & \textbf{0.7243}\raisebox{-0.5ex}{\small$\uparrow$6.31\%} & \textbf{0.3247}\raisebox{-0.5ex}{\small$\uparrow$42.15\%} & \textbf{0.6830}\raisebox{-0.5ex}{\small$\uparrow$8.03\%} & \textbf{0.3784}\raisebox{-0.5ex}{\small$\uparrow$35.62\%} 
& \textbf{0.2794}\raisebox{-0.5ex}{\small$\uparrow$17.10\%} & \textbf{0.6795}\raisebox{-0.5ex}{\small$\uparrow$5.82\%} & \textbf{0.2487}\raisebox{-0.5ex}{\small$\uparrow$17.37\%} & \textbf{0.6186}\raisebox{-0.5ex}{\small$\uparrow$6.79\%} & \textbf{0.3105}\raisebox{-0.5ex}{\small$\uparrow$17.30\%} \\ 
\addlinespace[2pt] 
MOMENT & 0.3258\hphantom{\raisebox{-0.5ex}{\small$\uparrow$00.00\%}} & 0.6966\hphantom{\raisebox{-0.5ex}{\small$\uparrow$00.00\%}} & 0.3095\hphantom{\raisebox{-0.5ex}{\small$\uparrow$00.00\%}} & 0.6601\hphantom{\raisebox{-0.5ex}{\small$\uparrow$00.00\%}} & 0.3568\hphantom{\raisebox{-0.5ex}{\small$\uparrow$00.00\%}} 
& 0.3084\hphantom{\raisebox{-0.5ex}{\small$\uparrow$00.00\%}} & 0.6587\hphantom{\raisebox{-0.5ex}{\small$\uparrow$00.00\%}} & 0.2846\hphantom{\raisebox{-0.5ex}{\small$\uparrow$00.00\%}} & 0.6159\hphantom{\raisebox{-0.5ex}{\small$\uparrow$00.00\%}} & 0.3321\hphantom{\raisebox{-0.5ex}{\small$\uparrow$00.00\%}} \\ 
\textbf{MOMENT\_w\_DRPAD} & \textbf{0.3633}\raisebox{-0.5ex}{\small$\uparrow$11.50\%} & \textbf{0.7145}\raisebox{-0.5ex}{\small$\uparrow$2.58\%} & \textbf{0.3437}\raisebox{-0.5ex}{\small$\uparrow$11.03\%} & \textbf{0.6845}\raisebox{-0.5ex}{\small$\uparrow$3.68\%} & \textbf{0.3896}\raisebox{-0.5ex}{\small$\uparrow$9.19\%} 
& \textbf{0.3372}\raisebox{-0.5ex}{\small$\uparrow$9.34\%} & \textbf{0.6814}\raisebox{-0.5ex}{\small$\uparrow$3.45\%} & \textbf{0.3097}\raisebox{-0.5ex}{\small$\uparrow$8.82\%} & \textbf{0.6382}\raisebox{-0.5ex}{\small$\uparrow$3.62\%} & \textbf{0.3598}\raisebox{-0.5ex}{\small$\uparrow$8.34\%} \\ 
\addlinespace[2pt] 
CATCH & 0.2718\hphantom{\raisebox{-0.5ex}{\small$\uparrow$00.00\%}} & 0.6727\hphantom{\raisebox{-0.5ex}{\small$\uparrow$00.00\%}} & 0.2652\hphantom{\raisebox{-0.5ex}{\small$\uparrow$00.00\%}} & 0.6284\hphantom{\raisebox{-0.5ex}{\small$\uparrow$00.00\%}} & 0.3107\hphantom{\raisebox{-0.5ex}{\small$\uparrow$00.00\%}} 
& 0.2553\hphantom{\raisebox{-0.5ex}{\small$\uparrow$00.00\%}} & 0.6294\hphantom{\raisebox{-0.5ex}{\small$\uparrow$00.00\%}} & 0.2419\hphantom{\raisebox{-0.5ex}{\small$\uparrow$00.00\%}} & 0.5847\hphantom{\raisebox{-0.5ex}{\small$\uparrow$00.00\%}} & 0.2894\hphantom{\raisebox{-0.5ex}{\small$\uparrow$00.00\%}} \\ 
\textbf{CATCH\_w\_DRPAD} & \textbf{0.3150}\raisebox{-0.5ex}{\small$\uparrow$15.89\%} & \textbf{0.6888}\raisebox{-0.5ex}{\small$\uparrow$2.40\%} & \textbf{0.3035}\raisebox{-0.5ex}{\small$\uparrow$14.44\%} & \textbf{0.6456}\raisebox{-0.5ex}{\small$\uparrow$2.74\%} & \textbf{0.3489}\raisebox{-0.5ex}{\small$\uparrow$12.29\%} 
& \textbf{0.2896}\raisebox{-0.5ex}{\small$\uparrow$13.44\%} & \textbf{0.6558}\raisebox{-0.5ex}{\small$\uparrow$4.20\%} & \textbf{0.2728}\raisebox{-0.5ex}{\small$\uparrow$12.77\%} & \textbf{0.6119}\raisebox{-0.5ex}{\small$\uparrow$4.65\%} & \textbf{0.3257}\raisebox{-0.5ex}{\small$\uparrow$12.54\%} \\ 
\midrule 
\multicolumn{11}{l}{ \textit{Forecasting-based models} } \\
\midrule 
Chronos & 0.2403\hphantom{\raisebox{-0.5ex}{\small$\uparrow$00.00\%}} & 0.6674\hphantom{\raisebox{-0.5ex}{\small$\uparrow$00.00\%}} & 0.2331\hphantom{\raisebox{-0.5ex}{\small$\uparrow$00.00\%}} & 0.6214\hphantom{\raisebox{-0.5ex}{\small$\uparrow$00.00\%}} & 0.2846\hphantom{\raisebox{-0.5ex}{\small$\uparrow$00.00\%}} 
& 0.2721\hphantom{\raisebox{-0.5ex}{\small$\uparrow$00.00\%}} & 0.6518\hphantom{\raisebox{-0.5ex}{\small$\uparrow$00.00\%}} & 0.2394\hphantom{\raisebox{-0.5ex}{\small$\uparrow$00.00\%}} & 0.6042\hphantom{\raisebox{-0.5ex}{\small$\uparrow$00.00\%}} & 0.2976\hphantom{\raisebox{-0.5ex}{\small$\uparrow$00.00\%}} \\ 
\textbf{Chronos\_w\_DRPAD} & \textbf{0.2822}\raisebox{-0.5ex}{\small$\uparrow$17.44\%} & \textbf{0.6898}\raisebox{-0.5ex}{\small$\uparrow$3.36\%} & \textbf{0.2716}\raisebox{-0.5ex}{\small$\uparrow$16.52\%} & \textbf{0.6462}\raisebox{-0.5ex}{\small$\uparrow$3.99\%} & \textbf{0.3244}\raisebox{-0.5ex}{\small$\uparrow$13.98\%} 
& \textbf{0.3268}\raisebox{-0.5ex}{\small$\uparrow$20.10\%} & \textbf{0.7124}\raisebox{-0.5ex}{\small$\uparrow$9.30\%} & \textbf{0.2847}\raisebox{-0.5ex}{\small$\uparrow$18.92\%} & \textbf{0.6521}\raisebox{-0.5ex}{\small$\uparrow$7.93\%} & \textbf{0.3518}\raisebox{-0.5ex}{\small$\uparrow$18.21\%} \\ 
\addlinespace[2pt] 
PatchTST & 0.3112\hphantom{\raisebox{-0.5ex}{\small$\uparrow$00.00\%}} & 0.6993\hphantom{\raisebox{-0.5ex}{\small$\uparrow$00.00\%}} & 0.2981\hphantom{\raisebox{-0.5ex}{\small$\uparrow$00.00\%}} & 0.6537\hphantom{\raisebox{-0.5ex}{\small$\uparrow$00.00\%}} & 0.3428\hphantom{\raisebox{-0.5ex}{\small$\uparrow$00.00\%}} 
& 0.2881\hphantom{\raisebox{-0.5ex}{\small$\uparrow$00.00\%}} & 0.6591\hphantom{\raisebox{-0.5ex}{\small$\uparrow$00.00\%}} & 0.2307\hphantom{\raisebox{-0.5ex}{\small$\uparrow$00.00\%}} & 0.5894\hphantom{\raisebox{-0.5ex}{\small$\uparrow$00.00\%}} & 0.3160\hphantom{\raisebox{-0.5ex}{\small$\uparrow$00.00\%}} \\ 
\textbf{PatchTST\_w\_DRPAD} & \textbf{0.3579}\raisebox{-0.5ex}{\small$\uparrow$15.00\%} & \textbf{0.7147}\raisebox{-0.5ex}{\small$\uparrow$2.21\%} & \textbf{0.3347}\raisebox{-0.5ex}{\small$\uparrow$12.28\%} & \textbf{0.6707}\raisebox{-0.5ex}{\small$\uparrow$2.60\%} & \textbf{0.3846}\raisebox{-0.5ex}{\small$\uparrow$12.20\%} 
& \textbf{0.3401}\raisebox{-0.5ex}{\small$\uparrow$18.07\%} & \textbf{0.7436}\raisebox{-0.5ex}{\small$\uparrow$12.81\%} & \textbf{0.2975}\raisebox{-0.5ex}{\small$\uparrow$28.98\%} & \textbf{0.6633}\raisebox{-0.5ex}{\small$\uparrow$12.54\%} & \textbf{0.3766}\raisebox{-0.5ex}{\small$\uparrow$19.16\%} \\ 
\addlinespace[2pt] 
TimeMixer & 0.3234\hphantom{\raisebox{-0.5ex}{\small$\uparrow$00.00\%}} & 0.7084\hphantom{\raisebox{-0.5ex}{\small$\uparrow$00.00\%}} & 0.3123\hphantom{\raisebox{-0.5ex}{\small$\uparrow$00.00\%}} & 0.6643\hphantom{\raisebox{-0.5ex}{\small$\uparrow$00.00\%}} & 0.3584\hphantom{\raisebox{-0.5ex}{\small$\uparrow$00.00\%}} 
& 0.3056\hphantom{\raisebox{-0.5ex}{\small$\uparrow$00.00\%}} & 0.6792\hphantom{\raisebox{-0.5ex}{\small$\uparrow$00.00\%}} & 0.2897\hphantom{\raisebox{-0.5ex}{\small$\uparrow$00.00\%}} & 0.6294\hphantom{\raisebox{-0.5ex}{\small$\uparrow$00.00\%}} & 0.3418\hphantom{\raisebox{-0.5ex}{\small$\uparrow$00.00\%}} \\ 
\textbf{TimeMixer\_w\_DRPAD} & \textbf{0.3635}\raisebox{-0.5ex}{\small$\uparrow$12.41\%} & \textbf{0.7234}\raisebox{-0.5ex}{\small$\uparrow$2.11\%} & \textbf{0.3409}\raisebox{-0.5ex}{\small$\uparrow$9.17\%} & \textbf{0.6809}\raisebox{-0.5ex}{\small$\uparrow$2.49\%} & \textbf{0.3916}\raisebox{-0.5ex}{\small$\uparrow$9.26\%} 
& \textbf{0.3559}\raisebox{-0.5ex}{\small$\uparrow$16.46\%} & \textbf{0.7281}\raisebox{-0.5ex}{\small$\uparrow$7.20\%} & \textbf{0.3312}\raisebox{-0.5ex}{\small$\uparrow$14.32\%} & \textbf{0.6753}\raisebox{-0.5ex}{\small$\uparrow$7.29\%} & \textbf{0.3894}\raisebox{-0.5ex}{\small$\uparrow$13.92\%} \\ 
\addlinespace[2pt] 
CARD & 0.3181\hphantom{\raisebox{-0.5ex}{\small$\uparrow$00.00\%}} & 0.6991\hphantom{\raisebox{-0.5ex}{\small$\uparrow$00.00\%}} & 0.3055\hphantom{\raisebox{-0.5ex}{\small$\uparrow$00.00\%}} & 0.6550\hphantom{\raisebox{-0.5ex}{\small$\uparrow$00.00\%}} & 0.3524\hphantom{\raisebox{-0.5ex}{\small$\uparrow$00.00\%}} 
& 0.2997\hphantom{\raisebox{-0.5ex}{\small$\uparrow$00.00\%}} & 0.6715\hphantom{\raisebox{-0.5ex}{\small$\uparrow$00.00\%}} & 0.2784\hphantom{\raisebox{-0.5ex}{\small$\uparrow$00.00\%}} & 0.6189\hphantom{\raisebox{-0.5ex}{\small$\uparrow$00.00\%}} & 0.3297\hphantom{\raisebox{-0.5ex}{\small$\uparrow$00.00\%}} \\ 
\textbf{CARD\_w\_DRPAD} & \textbf{0.3507}\raisebox{-0.5ex}{\small$\uparrow$10.23\%} & \textbf{0.7130}\raisebox{-0.5ex}{\small$\uparrow$1.99\%} & \textbf{0.3295}\raisebox{-0.5ex}{\small$\uparrow$7.87\%} & \textbf{0.6706}\raisebox{-0.5ex}{\small$\uparrow$2.38\%} & \textbf{0.3841}\raisebox{-0.5ex}{\small$\uparrow$9.00\%} 
& \textbf{0.3412}\raisebox{-0.5ex}{\small$\uparrow$13.85\%} & \textbf{0.7123}\raisebox{-0.5ex}{\small$\uparrow$6.08\%} & \textbf{0.3126}\raisebox{-0.5ex}{\small$\uparrow$12.28\%} & \textbf{0.6564}\raisebox{-0.5ex}{\small$\uparrow$6.06\%} & \textbf{0.3725}\raisebox{-0.5ex}{\small$\uparrow$12.98\%} \\ 
\addlinespace[2pt] 
TinyTimeMixer & 0.2824\hphantom{\raisebox{-0.5ex}{\small$\uparrow$00.00\%}} & 0.6983\hphantom{\raisebox{-0.5ex}{\small$\uparrow$00.00\%}} & 0.2779\hphantom{\raisebox{-0.5ex}{\small$\uparrow$00.00\%}} & 0.6565\hphantom{\raisebox{-0.5ex}{\small$\uparrow$00.00\%}} & 0.3247\hphantom{\raisebox{-0.5ex}{\small$\uparrow$00.00\%}} 
& 0.2678\hphantom{\raisebox{-0.5ex}{\small$\uparrow$00.00\%}} & 0.6624\hphantom{\raisebox{-0.5ex}{\small$\uparrow$00.00\%}} & 0.2553\hphantom{\raisebox{-0.5ex}{\small$\uparrow$00.00\%}} & 0.6098\hphantom{\raisebox{-0.5ex}{\small$\uparrow$00.00\%}} & 0.3084\hphantom{\raisebox{-0.5ex}{\small$\uparrow$00.00\%}} \\ 
\textbf{TinyTimeMixer\_w\_DRPAD} & \textbf{0.3311}\raisebox{-0.5ex}{\small$\uparrow$17.23\%} & \textbf{0.7248}\raisebox{-0.5ex}{\small$\uparrow$3.79\%} & \textbf{0.3188}\raisebox{-0.5ex}{\small$\uparrow$14.69\%} & \textbf{0.6876}\raisebox{-0.5ex}{\small$\uparrow$4.73\%} & \textbf{0.3706}\raisebox{-0.5ex}{\small$\uparrow$14.15\%} 
& \textbf{0.3125}\raisebox{-0.5ex}{\small$\uparrow$16.69\%} & \textbf{0.7068}\raisebox{-0.5ex}{\small$\uparrow$6.70\%} & \textbf{0.2951}\raisebox{-0.5ex}{\small$\uparrow$15.59\%} & \textbf{0.6527}\raisebox{-0.5ex}{\small$\uparrow$7.03\%} & \textbf{0.3572}\raisebox{-0.5ex}{\small$\uparrow$15.82\%} \\ 
\addlinespace[2pt] 
Pathformer & 0.3171\hphantom{\raisebox{-0.5ex}{\small$\uparrow$00.00\%}} & 0.7063\hphantom{\raisebox{-0.5ex}{\small$\uparrow$00.00\%}} & 0.2986\hphantom{\raisebox{-0.5ex}{\small$\uparrow$00.00\%}} & 0.6596\hphantom{\raisebox{-0.5ex}{\small$\uparrow$00.00\%}} & 0.3393\hphantom{\raisebox{-0.5ex}{\small$\uparrow$00.00\%}} 
& 0.3015\hphantom{\raisebox{-0.5ex}{\small$\uparrow$00.00\%}} & 0.6748\hphantom{\raisebox{-0.5ex}{\small$\uparrow$00.00\%}} & 0.2792\hphantom{\raisebox{-0.5ex}{\small$\uparrow$00.00\%}} & 0.6237\hphantom{\raisebox{-0.5ex}{\small$\uparrow$00.00\%}} & 0.3226\hphantom{\raisebox{-0.5ex}{\small$\uparrow$00.00\%}} \\ 
\textbf{Pathformer\_w\_DRPAD} & \textbf{0.3584}\raisebox{-0.5ex}{\small$\uparrow$13.01\%} & \textbf{0.7231}\raisebox{-0.5ex}{\small$\uparrow$2.38\%} & \textbf{0.3292}\raisebox{-0.5ex}{\small$\uparrow$10.25\%} & \textbf{0.6778}\raisebox{-0.5ex}{\small$\uparrow$2.76\%} & \textbf{0.3767}\raisebox{-0.5ex}{\small$\uparrow$11.03\%} 
& \textbf{0.3468}\raisebox{-0.5ex}{\small$\uparrow$15.02\%} & \textbf{0.7194}\raisebox{-0.5ex}{\small$\uparrow$6.61\%} & \textbf{0.3175}\raisebox{-0.5ex}{\small$\uparrow$13.72\%} & \textbf{0.6639}\raisebox{-0.5ex}{\small$\uparrow$6.45\%} & \textbf{0.3681}\raisebox{-0.5ex}{\small$\uparrow$14.10\%} \\ 
\addlinespace[2pt] 
Timer & 0.2852\hphantom{\raisebox{-0.5ex}{\small$\uparrow$00.00\%}} & 0.6760\hphantom{\raisebox{-0.5ex}{\small$\uparrow$00.00\%}} & 0.2751\hphantom{\raisebox{-0.5ex}{\small$\uparrow$00.00\%}} & 0.6312\hphantom{\raisebox{-0.5ex}{\small$\uparrow$00.00\%}} & 0.3188\hphantom{\raisebox{-0.5ex}{\small$\uparrow$00.00\%}} 
& 0.2694\hphantom{\raisebox{-0.5ex}{\small$\uparrow$00.00\%}} & 0.6387\hphantom{\raisebox{-0.5ex}{\small$\uparrow$00.00\%}} & 0.2513\hphantom{\raisebox{-0.5ex}{\small$\uparrow$00.00\%}} & 0.5932\hphantom{\raisebox{-0.5ex}{\small$\uparrow$00.00\%}} & 0.2998\hphantom{\raisebox{-0.5ex}{\small$\uparrow$00.00\%}} \\ 
\textbf{Timer\_w\_DRPAD} & \textbf{0.3330}\raisebox{-0.5ex}{\small$\uparrow$16.75\%} & \textbf{0.6938}\raisebox{-0.5ex}{\small$\uparrow$2.64\%} & \textbf{0.3171}\raisebox{-0.5ex}{\small$\uparrow$15.29\%} & \textbf{0.6504}\raisebox{-0.5ex}{\small$\uparrow$3.05\%} & \textbf{0.3640}\raisebox{-0.5ex}{\small$\uparrow$14.21\%} 
& \textbf{0.3157}\raisebox{-0.5ex}{\small$\uparrow$17.19\%} & \textbf{0.6894}\raisebox{-0.5ex}{\small$\uparrow$7.94\%} & \textbf{0.2896}\raisebox{-0.5ex}{\small$\uparrow$15.24\%} & \textbf{0.6398}\raisebox{-0.5ex}{\small$\uparrow$7.85\%} & \textbf{0.3482}\raisebox{-0.5ex}{\small$\uparrow$16.14\%} \\ 
Time-MoE & 0.2815\hphantom{\raisebox{-0.5ex}{\small$\uparrow$00.00\%}} & 0.6946\hphantom{\raisebox{-0.5ex}{\small$\uparrow$00.00\%}} & 0.2707\hphantom{\raisebox{-0.5ex}{\small$\uparrow$00.00\%}} & 0.6558\hphantom{\raisebox{-0.5ex}{\small$\uparrow$00.00\%}} & 0.3221\hphantom{\raisebox{-0.5ex}{\small$\uparrow$00.00\%}} 
& 0.2748\hphantom{\raisebox{-0.5ex}{\small$\uparrow$00.00\%}} & 0.6613\hphantom{\raisebox{-0.5ex}{\small$\uparrow$00.00\%}} & 0.2546\hphantom{\raisebox{-0.5ex}{\small$\uparrow$00.00\%}} & 0.6125\hphantom{\raisebox{-0.5ex}{\small$\uparrow$00.00\%}} & 0.3057\hphantom{\raisebox{-0.5ex}{\small$\uparrow$00.00\%}} \\ 
\textbf{Time-MoE\_w\_DRPAD} & \textbf{0.3520}\raisebox{-0.5ex}{\small$\uparrow$25.04\%} & \textbf{0.7220}\raisebox{-0.5ex}{\small$\uparrow$3.94\%} & \textbf{0.3286}\raisebox{-0.5ex}{\small$\uparrow$21.39\%} & \textbf{0.6907}\raisebox{-0.5ex}{\small$\uparrow$5.32\%} & \textbf{0.3771}\raisebox{-0.5ex}{\small$\uparrow$17.08\%} 
& \textbf{0.3294}\raisebox{-0.5ex}{\small$\uparrow$19.87\%} & \textbf{0.7157}\raisebox{-0.5ex}{\small$\uparrow$8.23\%} & \textbf{0.3002}\raisebox{-0.5ex}{\small$\uparrow$17.91\%} & \textbf{0.6628}\raisebox{-0.5ex}{\small$\uparrow$8.21\%} & \textbf{0.3621}\raisebox{-0.5ex}{\small$\uparrow$18.45\%} \\ 
\bottomrule 
\end{tabular} 
} 
}
\caption{Performance comparison of reconstruction- and forecasting-based models with and without DRPAD on the TSB-AD M datasets and 9 original (uncut) datasets. TSB-AD M evaluates SCR and PD-Log, while the original uncut track additionally includes SN. Table~\ref{tab:drpad_model_comparison_std} in Appendix~\ref{appendix:advanced_adjustment} reports standard deviations.}
\label{tab:drpad_model_comparison}
\end{table*}

\section{Experiment}
\label{others}

\subsection{Dataset}

We evaluate DRPAD on nine real-world time series anomaly detection benchmarks:
SMD \cite{SMD}, PSM \cite{PSM}, MSL \cite{MSL_SMAP}, SMAP \cite{MSL_SMAP},
SWaT \cite{SWaT}, WADI \cite{WADI}, MBA \cite{MBA}, NAB \cite{NAB}, and
MSDS \cite{MSDS}. Each benchmark keeps its official training and test
partitions. The normal training data are further split temporally into a fit
prefix, a purge gap, and a normal calibration tail. The prefix trains the host and supplies errors for \(\tau_d\); the held-out tail supplies scores for \(\tau_g\). Test labels are used only for final benchmark
evaluation. Detailed descriptions of each dataset are provided in Appendix~\ref{appendix:benchmark}.

The TSB-AD M track~\cite{liu2024elephant_tsbad} provides already segmented benchmark entries and therefore
evaluates SCR and PD-Log. The nine original uncut sequences additionally
evaluate the full DRPAD pipeline with SN.

\subsection{Baselines}

Table~\ref{tab:drpad_model_comparison} compares each host with its DRPAD
refined counterpart. We evaluate six reconstruction hosts (OFA~\cite{zhou2023one_ofa}, TimeMixer Recon~\cite{wang2024timemixer},
ModernTCN~\cite{luo2024moderntcn}, TimesNet~\cite{wu2022timesnet}, MOMENT~\cite{goswami2024moment}, and CATCH~\cite{wu2025catch}) and eight
forecasting hosts (Chronos~\cite{ansari2024chronos}, PatchTST~\cite{nie2022time_PatchTST}, TimeMixer~\cite{wang2024timemixer}, CARD~\cite{zhou2024card},
TinyTimeMixer~\cite{ekambaram2024tiny_TinyTimeMixer}, Pathformer~\cite{chen2024pathformer}, Timer~\cite{liu2024timer}, and Time-MoE~\cite{shi2025time_Time-moe}).

\subsection{Settings}

\textbf{Data splitting.}
We use the chronological split described above. On the original
uncut track, SN is independently applied to the fitting prefix,
calibration tail, and test sequence.

\textbf{Host training.}
DRPAD keeps all host parameters fixed after training. Under each host's native
detection protocol, every valid target time has anomaly evidence and an
estimate assigned to the same physical target time. DRPAD preserves the
host's native input geometry.

\textbf{Calibration and test-time DRPAD.}
We use \(q=0.995\) and \(\alpha=1-q\). Dimension thresholds use
\(\max(\tau_d,\epsilon)\) in PD-Log. SCR uses $\rho=0.05$ for the sequence-level trigger-rate
gate. The local-support neighborhood has width \(\ell\) and is aligned by
the SCR support anchor \(b\), which is fixed by the host type and native
geometry rather than tuned. For reconstruction hosts, the output anchor
\(a_H\) is read from the host's fixed pointwise score assignment and is not a
DRPAD hyperparameter. SCR therefore introduces no additional support-window
hyperparameter. Its support threshold \(k\) is automatically derived
from \(\ell\) and \(\alpha\) using the binomial-tail criterion in
Eq.~\eqref{eq:local_support_threshold}; for \(\ell=96\) and
\(\alpha=0.005\), this gives \(k=4\). No test label enters SN, the original pass, replay decisions,
mismatch accumulation, retained evidence, or PD-Log score construction.

\textbf{Evaluation metrics and implementation.}
All metric computation and threshold-dependent reporting follow the established
TSB-AD evaluation protocol. We report VUS-PR, VUS-ROC, AUC-PR, AUC-ROC, and
F1. Results are averaged over three independent runs. The batch size is 128
for all models, and the experiment seeds follow the run configuration used to
produce Table~\ref{tab:drpad_model_comparison}. Unless stated otherwise, the
best results are highlighted in \textbf{bold}.

\subsection{Main Experimental Results}

Table~\ref{tab:drpad_model_comparison} shows mean relative gains of 11.56\% on TSB-AD M and 11.58\% on the uncut datasets across 14 hosts and five metrics. The gains are stronger for PR-family metrics than for
ROC-family metrics (16.48\% versus 5.09\%), indicating that DRPAD primarily
improves the ranking of sparse, high-confidence anomaly evidence.

Paired DRPAD-minus-host differences on 180 TSB-AD M series from 17 families show declines in 16.71\% of series-level comparisons and 1.68\% of family-level comparisons, averaged across hosts. All nine uncut datasets show gains. Leaving out each TSB-AD M family in turn preserves positive mean gains for every host and metric; the smallest remaining mean VUS-PR gain is 2.55 percentage points.

On the original uncut track, which additionally includes SN, the average
VUS-PR gains are 17.16\% and 12.83\% for forecasting and reconstruction hosts, respectively.
Because the two tracks use different data organizations, the isolated
contribution of SN is assessed through the ablation study rather than by
directly comparing their averages.

\begin{table}[!ht]
\centering
\setlength{\tabcolsep}{1pt}
{\fontsize{9}{10}\selectfont
\begin{tabular*}{\columnwidth}{@{}l@{\extracolsep{\fill}}cccccc@{}}
\toprule
Variant & \multicolumn{3}{c}{Chronos} & \multicolumn{3}{c}{TimesNet} \\
\cmidrule(lr){2-4}\cmidrule(l){5-7}
& \multicolumn{2}{c}{VUS} & & \multicolumn{2}{c}{VUS} & \\
& PR & ROC & F1 & PR & ROC & F1 \\
\midrule
Full DRPAD
    & \textbf{0.3268}
    & \textbf{0.7124}
    & \textbf{0.3518}
    & \textbf{0.2794}
    & \textbf{0.6795}
    & \textbf{0.3105} \\
$-$SN
    & 0.3077 & 0.6727 & 0.3358
    & 0.2603 & 0.6566 & 0.2969 \\
$-$SN $+$ LIN
    & 0.3124 & 0.6815 & 0.3412
    & 0.2647 & 0.6617 & 0.2980 \\
$-$SCR
    & 0.2995 & 0.6903 & 0.3332
    & 0.2522 & 0.6602 & 0.2941 \\
$-$SCR $+$ PAM
    & 0.2998 & 0.6967 & 0.3376
    & 0.2546 & 0.6661 & 0.2974 \\
$-$PD-Log
    & 0.3128 & 0.6974 & 0.3424
    & 0.2657 & 0.6630 & 0.3045 \\
$-$SCR, $-$PD-Log
    & 0.2951 & 0.6752 & 0.3319
    & 0.2561 & 0.6570 & 0.2943 \\
$-$SN, $-$PD-Log
    & 0.2986 & 0.6639 & 0.3281
    & 0.2498 & 0.6454 & 0.2885 \\
Host only
    & 0.2721 & 0.6518 & 0.2976
    & 0.2386 & 0.6421 & 0.2647 \\
\bottomrule
\end{tabular*}%
}
\caption{Ablation on nine uncut datasets. Relative to full DRPAD, $-$ marks a removed module and $+$ marks an external alternative added in its place.}
\label{tab:Ablation_Study}
\end{table}

\subsection{Ablation Study}
\label{More Experimental Results}

Table~\ref{tab:Ablation_Study} reports VUS-PR, VUS-ROC, and F1 averaged over nine uncut datasets for Chronos (forecasting) and TimesNet (reconstruction). Removing any one module lowers all three metrics for both hosts. Removing SCR causes the largest drop in VUS-PR, from 0.3268 to 0.2995 for Chronos and from 0.2794 to 0.2522 for TimesNet. With the other modules fixed, DRPAD scores higher on all three metrics for both hosts when it uses SN instead of LIN and, in a separate comparison, SCR instead of PAM.

\section*{Acknowledgments}
This work was supported by Yunnan Fundamental Research Projects under Grant 202401AU070151, Yunnan Province "Xingdian Talent Support Program" – Youth Talent Special Project, Yunnan Provincial Science and Technology Talent and Platform Plan under Grant 202505AF350053, the National Natural Science Foundation of China (Grant No. 62502421), the Yunnan Research Project (Grant Nos. 202501AU070058), and the Yunnan International Joint Laboratory of Cross-Border Data Governance (Grant No. 202403AP140021), the Start-up fund of Beijing Normal-Hongkong Baptist University via the project "Safety, optimization and control for future industrial internet" (UICR0700131-25), and the Guangdong-Hong Kong Universities 1+1+1 joint research program via the project “Explainable AI-based research on formation mechanism and prediction of atmospheric compound pollution under extreme weathers in the Greater Bay Area”(2026A0505000089).

\clearpage
\appendix
\setcounter{secnumdepth}{2}
\setcounter{tocdepth}{2}
\addtocontents{toc}{\protect\setcounter{tocdepth}{2}}
\appendixcontents

\section{Notation Summary}

\label{appendix:symbols}


All symbols appearing in the main text and appendices are compiled and explained in Table~\ref{tab:notation_summary}.


\begin{table*}[!h]
\centering
\caption{Summary of the main notation used in DRPAD.}
\label{tab:notation_summary}

\small
\setlength{\tabcolsep}{4pt}
\renewcommand{\arraystretch}{1.14}

\begin{minipage}[t]{0.485\textwidth}
\vspace{0pt}
\begin{tabularx}{\linewidth}{
    >{\centering\arraybackslash}p{0.27\linewidth}
    >{\raggedright\arraybackslash}X}
\toprule
\textbf{Symbol} & \textbf{Description} \\
\midrule

\rowcolor{black!7}
\multicolumn{2}{l}{\textbf{Unified host formulation}} \\

$x_t\in\mathbb{R}^{D}$
& Original observation at physical time $t$. \\

$u_t$
& Working-scale observation processed by the host. \\

$\hat{u}_t$
& Host estimate aligned with target time $t$. \\

$D$
& Number of time-series dimensions. \\

$\ell_H,\ \ell$
& Host-native input-window length, with $\ell=\ell_H$. \\

$\mathcal{I}_t$
& Input indices used to estimate target time $t$. \\

$\mathcal{A}_t$
& Complete host-aligned span associated with $t$. \\

$a_H$
& Fixed scoring anchor of a reconstruction host. \\

$\varepsilon_{t,d}$
& Squared anomaly evidence of dimension $d$. \\

$g_t$
& Dimension-averaged global anomaly evidence. \\

\addlinespace[2pt]
\rowcolor{black!7}
\multicolumn{2}{l}{\textbf{Calibration and normalization}} \\

$\mathcal{C}$
& Normal calibration interval. \\

$\mathcal{C}_{\mathrm{eff}}$
& Valid calibration targets with complete aligned spans. \\

$q,\ \alpha$
& Calibration quantile and tail probability,
$\alpha=1-q$. \\

$\tau_g,\ \tau_d$
& Global and dimension-wise evidence thresholds. \\

$\mathcal{S}_j$
& The $j$-th segment detected by change-point analysis. \\

$\mu_{j,d},\ \sigma_{j,d}$
& Mean and standard deviation of dimension $d$ in
$\mathcal{S}_j$. \\

\bottomrule
\end{tabularx}
\end{minipage}
\hfill
\begin{minipage}[t]{0.485\textwidth}
\vspace{0pt}
\begin{tabularx}{\linewidth}{
    >{\centering\arraybackslash}p{0.27\linewidth}
    >{\raggedright\arraybackslash}X}
\toprule
\textbf{Symbol} & \textbf{Description} \\
\midrule

\rowcolor{black!7}
\multicolumn{2}{l}{\textbf{SCR and PD-Log}} \\

$I_{t,\mathrm{orig}}$
& Original-pass anomaly-trigger indicator. \\

$\mathcal{T}_{\mathrm{valid}}$
& Valid target times during test-time scoring. \\

$\pi_{\mathrm{orig}}$
& Original-pass anomaly-trigger rate. \\

$\pi_{\max}$
& Sequence-level safety ceiling for replacement. \\

$\rho$
& Fixed coefficient controlling the safety ceiling. \\

$\mathcal{N}_t$
& Local support neighborhood around target $t$. \\

$N_t$
& Number of original triggers in $\mathcal{N}_t$. \\

$k$
& Minimum support required for replay-only replacement. \\

$\varepsilon_{t,d,\mathrm{SCR}}$
& Dimension-wise evidence retained by SCR. \\

$g_{t,\mathrm{SCR}}$
& Global evidence retained by SCR. \\

$r_t,\ z_t$
& Peak-dimension evidence ratio and its positive excess. \\

$s_t^{\mathrm{DRPAD}}$
& Final anomaly score produced by DRPAD. \\

\addlinespace[2pt]
\rowcolor{black!7}
\multicolumn{2}{l}{\textbf{Theoretical analysis}} \\

$f(t)$
& Underlying clean time-series signal. \\

$\epsilon_t,\ \sigma^2$
& Gaussian observation noise and its variance. \\

$\Delta$
& Anomalous deviation added to an observation. \\

$\mu_{\Delta},\ \sigma_{\Delta}^{2}$
& Mean and variance of the anomalous deviation. \\

$L$
& Forecasting window length in the theoretical analysis. \\

$w_j,\ b$
& Weight of the $j$-th lag and prediction-model bias. \\

$e_t,\ \sigma_e^2$
& Prediction error and historical error variance. \\

\bottomrule
\end{tabularx}
\end{minipage}
\end{table*}

\section{Additional Experimental Results}
\label{appendix:advanced_adjustment}

Table~\ref{tab:drpad_model_comparison_std} complements the main results in Table~\ref{tab:drpad_model_comparison} by reporting standard deviations.

\begin{table*}[!t] 
\centering 
\scriptsize 
\caption{Performance comparison of reconstruction- and forecasting-based models with and without DRPAD on the TSB-AD M datasets and 9 original (uncut) datasets. TSB-AD M evaluates SCR and PD-Log, while the original uncut track additionally includes SN.} 
\label{tab:drpad_model_comparison_std} 
\setlength{\tabcolsep}{2.5pt} 
\renewcommand{\arraystretch}{1.08} 
\resizebox{0.98\textwidth}{!}{ 
\begin{tabular}{l ccccc ccccc} 
\toprule 
\multirow{2}{*}{Model} & \multicolumn{5}{c}{Average across TSB-AD M datasets} & \multicolumn{5}{c}{Average across 9 original (uncut) datasets} \\ 
\cmidrule(lr){2-6} \cmidrule(lr){7-11}
& VUS-PR & VUS-ROC & AUC-PR & AUC-ROC & F1 & VUS-PR & VUS-ROC & AUC-PR & AUC-ROC & F1 \\ 
\midrule 
\multicolumn{11}{l}{ \textit{Reconstruction-based models} } \\[-1pt] 
\midrule 
OFA & 0.2820{\scriptsize$\pm$0.0085}\hphantom{\raisebox{-0.5ex}{\scriptsize$\uparrow$00.00{\tiny$\pm$0.74}\%}} & 0.7465{\scriptsize$\pm$0.0064}\hphantom{\raisebox{-0.5ex}{\scriptsize$\uparrow$00.00{\tiny$\pm$0.31}\%}} & 0.2332{\scriptsize$\pm$0.0061}\hphantom{\raisebox{-0.5ex}{\scriptsize$\uparrow$00.00{\tiny$\pm$0.36}\%}} & 0.6805{\scriptsize$\pm$0.0078}\hphantom{\raisebox{-0.5ex}{\scriptsize$\uparrow$00.00{\tiny$\pm$0.69}\%}} & 0.2996{\scriptsize$\pm$0.0086}\hphantom{\raisebox{-0.5ex}{\scriptsize$\uparrow$00.00{\tiny$\pm$0.32}\%}} 
& 0.2614{\scriptsize$\pm$0.0071}\hphantom{\raisebox{-0.5ex}{\scriptsize$\uparrow$00.00{\tiny$\pm$0.66}\%}} & 0.5723{\scriptsize$\pm$0.0099}\hphantom{\raisebox{-0.5ex}{\scriptsize$\uparrow$00.00{\tiny$\pm$0.79}\%}} & 0.2187{\scriptsize$\pm$0.0084}\hphantom{\raisebox{-0.5ex}{\scriptsize$\uparrow$00.00{\tiny$\pm$0.74}\%}} & 0.5318{\scriptsize$\pm$0.0074}\hphantom{\raisebox{-0.5ex}{\scriptsize$\uparrow$00.00{\tiny$\pm$0.66}\%}} & 0.2789{\scriptsize$\pm$0.0070}\hphantom{\raisebox{-0.5ex}{\scriptsize$\uparrow$00.00{\tiny$\pm$0.78}\%}} \\ 
\textbf{OFA\_w\_DRPAD} & \textbf{0.3482}{\scriptsize$\pm$0.0055}\raisebox{-0.5ex}{\scriptsize$\uparrow$23.48{\tiny$\pm$0.51}\%} & \textbf{0.7773}{\scriptsize$\pm$0.0065}\raisebox{-0.5ex}{\scriptsize$\uparrow$4.13{\tiny$\pm$0.74}\%} & \textbf{0.3445}{\scriptsize$\pm$0.0096}\raisebox{-0.5ex}{\scriptsize$\uparrow$47.73{\tiny$\pm$0.48}\%} & \textbf{0.7432}{\scriptsize$\pm$0.0078}\raisebox{-0.5ex}{\scriptsize$\uparrow$9.21{\tiny$\pm$0.76}\%} & \textbf{0.4017}{\scriptsize$\pm$0.0073}\raisebox{-0.5ex}{\scriptsize$\uparrow$34.08{\tiny$\pm$0.37}\%} 
& \textbf{0.3059}{\scriptsize$\pm$0.0088}\raisebox{-0.5ex}{\scriptsize$\uparrow$17.02{\tiny$\pm$0.77}\%} & \textbf{0.6014}{\scriptsize$\pm$0.0087}\raisebox{-0.5ex}{\scriptsize$\uparrow$5.09{\tiny$\pm$0.72}\%} & \textbf{0.2593}{\scriptsize$\pm$0.0052}\raisebox{-0.5ex}{\scriptsize$\uparrow$18.56{\tiny$\pm$0.72}\%} & \textbf{0.5742}{\scriptsize$\pm$0.0085}\raisebox{-0.5ex}{\scriptsize$\uparrow$7.97{\tiny$\pm$0.36}\%} & \textbf{0.3217}{\scriptsize$\pm$0.0092}\raisebox{-0.5ex}{\scriptsize$\uparrow$15.35{\tiny$\pm$0.60}\%} \\ 
\addlinespace[2pt] 
TimeMixer-Recon & 0.3110{\scriptsize$\pm$0.0067}\hphantom{\raisebox{-0.5ex}{\scriptsize$\uparrow$00.00{\tiny$\pm$0.31}\%}} & 0.6882{\scriptsize$\pm$0.0086}\hphantom{\raisebox{-0.5ex}{\scriptsize$\uparrow$00.00{\tiny$\pm$0.66}\%}} & 0.2733{\scriptsize$\pm$0.0072}\hphantom{\raisebox{-0.5ex}{\scriptsize$\uparrow$00.00{\tiny$\pm$0.30}\%}} & 0.6476{\scriptsize$\pm$0.0053}\hphantom{\raisebox{-0.5ex}{\scriptsize$\uparrow$00.00{\tiny$\pm$0.34}\%}} & 0.3183{\scriptsize$\pm$0.0070}\hphantom{\raisebox{-0.5ex}{\scriptsize$\uparrow$00.00{\tiny$\pm$0.41}\%}} 
& 0.2927{\scriptsize$\pm$0.0087}\hphantom{\raisebox{-0.5ex}{\scriptsize$\uparrow$00.00{\tiny$\pm$0.74}\%}} & 0.6419{\scriptsize$\pm$0.0059}\hphantom{\raisebox{-0.5ex}{\scriptsize$\uparrow$00.00{\tiny$\pm$0.48}\%}} & 0.2448{\scriptsize$\pm$0.0059}\hphantom{\raisebox{-0.5ex}{\scriptsize$\uparrow$00.00{\tiny$\pm$0.57}\%}} & 0.5894{\scriptsize$\pm$0.0077}\hphantom{\raisebox{-0.5ex}{\scriptsize$\uparrow$00.00{\tiny$\pm$0.58}\%}} & 0.3015{\scriptsize$\pm$0.0077}\hphantom{\raisebox{-0.5ex}{\scriptsize$\uparrow$00.00{\tiny$\pm$0.41}\%}} \\ 
\textbf{TimeMixer-Recon\_w\_DRPAD} & \textbf{0.3548}{\scriptsize$\pm$0.0058}\raisebox{-0.5ex}{\scriptsize$\uparrow$14.06{\tiny$\pm$0.59}\%} & \textbf{0.7047}{\scriptsize$\pm$0.0089}\raisebox{-0.5ex}{\scriptsize$\uparrow$2.41{\tiny$\pm$0.63}\%} & \textbf{0.3094}{\scriptsize$\pm$0.0064}\raisebox{-0.5ex}{\scriptsize$\uparrow$13.20{\tiny$\pm$0.45}\%} & \textbf{0.6687}{\scriptsize$\pm$0.0065}\raisebox{-0.5ex}{\scriptsize$\uparrow$3.25{\tiny$\pm$0.51}\%} & \textbf{0.3553}{\scriptsize$\pm$0.0083}\raisebox{-0.5ex}{\scriptsize$\uparrow$11.63{\tiny$\pm$0.53}\%} 
& \textbf{0.3251}{\scriptsize$\pm$0.0056}\raisebox{-0.5ex}{\scriptsize$\uparrow$11.07{\tiny$\pm$0.77}\%} & \textbf{0.6678}{\scriptsize$\pm$0.0083}\raisebox{-0.5ex}{\scriptsize$\uparrow$4.03{\tiny$\pm$0.59}\%} & \textbf{0.2684}{\scriptsize$\pm$0.0094}\raisebox{-0.5ex}{\scriptsize$\uparrow$9.64{\tiny$\pm$0.77}\%} & \textbf{0.6127}{\scriptsize$\pm$0.0085}\raisebox{-0.5ex}{\scriptsize$\uparrow$3.95{\tiny$\pm$0.58}\%} & \textbf{0.3284}{\scriptsize$\pm$0.0072}\raisebox{-0.5ex}{\scriptsize$\uparrow$8.92{\tiny$\pm$0.55}\%} \\ 
\addlinespace[2pt] 
ModernTCN & 0.3353{\scriptsize$\pm$0.0082}\hphantom{\raisebox{-0.5ex}{\scriptsize$\uparrow$00.00{\tiny$\pm$0.30}\%}} & 0.7015{\scriptsize$\pm$0.0092}\hphantom{\raisebox{-0.5ex}{\scriptsize$\uparrow$00.00{\tiny$\pm$0.54}\%}} & 0.3216{\scriptsize$\pm$0.0086}\hphantom{\raisebox{-0.5ex}{\scriptsize$\uparrow$00.00{\tiny$\pm$0.76}\%}} & 0.6665{\scriptsize$\pm$0.0081}\hphantom{\raisebox{-0.5ex}{\scriptsize$\uparrow$00.00{\tiny$\pm$0.40}\%}} & 0.3684{\scriptsize$\pm$0.0086}\hphantom{\raisebox{-0.5ex}{\scriptsize$\uparrow$00.00{\tiny$\pm$0.33}\%}} 
& 0.3198{\scriptsize$\pm$0.0066}\hphantom{\raisebox{-0.5ex}{\scriptsize$\uparrow$00.00{\tiny$\pm$0.50}\%}} & 0.6654{\scriptsize$\pm$0.0068}\hphantom{\raisebox{-0.5ex}{\scriptsize$\uparrow$00.00{\tiny$\pm$0.49}\%}} & 0.2956{\scriptsize$\pm$0.0061}\hphantom{\raisebox{-0.5ex}{\scriptsize$\uparrow$00.00{\tiny$\pm$0.73}\%}} & 0.6187{\scriptsize$\pm$0.0065}\hphantom{\raisebox{-0.5ex}{\scriptsize$\uparrow$00.00{\tiny$\pm$0.31}\%}} & 0.3412{\scriptsize$\pm$0.0082}\hphantom{\raisebox{-0.5ex}{\scriptsize$\uparrow$00.00{\tiny$\pm$0.76}\%}} \\ 
\textbf{ModernTCN\_w\_DRPAD} & \textbf{0.3770}{\scriptsize$\pm$0.0072}\raisebox{-0.5ex}{\scriptsize$\uparrow$12.43{\tiny$\pm$0.64}\%} & \textbf{0.7181}{\scriptsize$\pm$0.0088}\raisebox{-0.5ex}{\scriptsize$\uparrow$2.36{\tiny$\pm$0.75}\%} & \textbf{0.3570}{\scriptsize$\pm$0.0078}\raisebox{-0.5ex}{\scriptsize$\uparrow$11.02{\tiny$\pm$0.60}\%} & \textbf{0.6878}{\scriptsize$\pm$0.0054}\raisebox{-0.5ex}{\scriptsize$\uparrow$3.20{\tiny$\pm$0.71}\%} & \textbf{0.4003}{\scriptsize$\pm$0.0079}\raisebox{-0.5ex}{\scriptsize$\uparrow$8.67{\tiny$\pm$0.47}\%} 
& \textbf{0.3487}{\scriptsize$\pm$0.0091}\raisebox{-0.5ex}{\scriptsize$\uparrow$9.04{\tiny$\pm$0.47}\%} & \textbf{0.6892}{\scriptsize$\pm$0.0067}\raisebox{-0.5ex}{\scriptsize$\uparrow$3.58{\tiny$\pm$0.49}\%} & \textbf{0.3194}{\scriptsize$\pm$0.0096}\raisebox{-0.5ex}{\scriptsize$\uparrow$8.05{\tiny$\pm$0.68}\%} & \textbf{0.6415}{\scriptsize$\pm$0.0088}\raisebox{-0.5ex}{\scriptsize$\uparrow$3.69{\tiny$\pm$0.48}\%} & \textbf{0.3669}{\scriptsize$\pm$0.0079}\raisebox{-0.5ex}{\scriptsize$\uparrow$7.53{\tiny$\pm$0.42}\%} \\ 
\addlinespace[2pt] 
TimesNet & 0.2529{\scriptsize$\pm$0.0055}\hphantom{\raisebox{-0.5ex}{\scriptsize$\uparrow$00.00{\tiny$\pm$0.77}\%}} & 0.6813{\scriptsize$\pm$0.0072}\hphantom{\raisebox{-0.5ex}{\scriptsize$\uparrow$00.00{\tiny$\pm$0.75}\%}} & 0.2284{\scriptsize$\pm$0.0072}\hphantom{\raisebox{-0.5ex}{\scriptsize$\uparrow$00.00{\tiny$\pm$0.47}\%}} & 0.6322{\scriptsize$\pm$0.0075}\hphantom{\raisebox{-0.5ex}{\scriptsize$\uparrow$00.00{\tiny$\pm$0.62}\%}} & 0.2790{\scriptsize$\pm$0.0071}\hphantom{\raisebox{-0.5ex}{\scriptsize$\uparrow$00.00{\tiny$\pm$0.44}\%}} 
& 0.2386{\scriptsize$\pm$0.0066}\hphantom{\raisebox{-0.5ex}{\scriptsize$\uparrow$00.00{\tiny$\pm$0.40}\%}} & 0.6421{\scriptsize$\pm$0.0071}\hphantom{\raisebox{-0.5ex}{\scriptsize$\uparrow$00.00{\tiny$\pm$0.47}\%}} & 0.2119{\scriptsize$\pm$0.0095}\hphantom{\raisebox{-0.5ex}{\scriptsize$\uparrow$00.00{\tiny$\pm$0.46}\%}} & 0.5793{\scriptsize$\pm$0.0097}\hphantom{\raisebox{-0.5ex}{\scriptsize$\uparrow$00.00{\tiny$\pm$0.74}\%}} & 0.2647{\scriptsize$\pm$0.0075}\hphantom{\raisebox{-0.5ex}{\scriptsize$\uparrow$00.00{\tiny$\pm$0.71}\%}} \\ 
\textbf{TimesNet\_w\_DRPAD} & \textbf{0.3667}{\scriptsize$\pm$0.0088}\raisebox{-0.5ex}{\scriptsize$\uparrow$45.01{\tiny$\pm$0.65}\%} & \textbf{0.7243}{\scriptsize$\pm$0.0054}\raisebox{-0.5ex}{\scriptsize$\uparrow$6.31{\tiny$\pm$0.78}\%} & \textbf{0.3247}{\scriptsize$\pm$0.0093}\raisebox{-0.5ex}{\scriptsize$\uparrow$42.15{\tiny$\pm$0.51}\%} & \textbf{0.6830}{\scriptsize$\pm$0.0091}\raisebox{-0.5ex}{\scriptsize$\uparrow$8.03{\tiny$\pm$0.42}\%} & \textbf{0.3784}{\scriptsize$\pm$0.0095}\raisebox{-0.5ex}{\scriptsize$\uparrow$35.62{\tiny$\pm$0.36}\%} 
& \textbf{0.2794}{\scriptsize$\pm$0.0056}\raisebox{-0.5ex}{\scriptsize$\uparrow$17.10{\tiny$\pm$0.45}\%} & \textbf{0.6795}{\scriptsize$\pm$0.0054}\raisebox{-0.5ex}{\scriptsize$\uparrow$5.82{\tiny$\pm$0.37}\%} & \textbf{0.2487}{\scriptsize$\pm$0.0057}\raisebox{-0.5ex}{\scriptsize$\uparrow$17.37{\tiny$\pm$0.35}\%} & \textbf{0.6186}{\scriptsize$\pm$0.0070}\raisebox{-0.5ex}{\scriptsize$\uparrow$6.79{\tiny$\pm$0.60}\%} & \textbf{0.3105}{\scriptsize$\pm$0.0071}\raisebox{-0.5ex}{\scriptsize$\uparrow$17.30{\tiny$\pm$0.48}\%} \\ 
\addlinespace[2pt] 
MOMENT & 0.3258{\scriptsize$\pm$0.0081}\hphantom{\raisebox{-0.5ex}{\scriptsize$\uparrow$00.00{\tiny$\pm$0.58}\%}} & 0.6966{\scriptsize$\pm$0.0056}\hphantom{\raisebox{-0.5ex}{\scriptsize$\uparrow$00.00{\tiny$\pm$0.40}\%}} & 0.3095{\scriptsize$\pm$0.0066}\hphantom{\raisebox{-0.5ex}{\scriptsize$\uparrow$00.00{\tiny$\pm$0.64}\%}} & 0.6601{\scriptsize$\pm$0.0071}\hphantom{\raisebox{-0.5ex}{\scriptsize$\uparrow$00.00{\tiny$\pm$0.41}\%}} & 0.3568{\scriptsize$\pm$0.0093}\hphantom{\raisebox{-0.5ex}{\scriptsize$\uparrow$00.00{\tiny$\pm$0.44}\%}} 
& 0.3084{\scriptsize$\pm$0.0063}\hphantom{\raisebox{-0.5ex}{\scriptsize$\uparrow$00.00{\tiny$\pm$0.67}\%}} & 0.6587{\scriptsize$\pm$0.0074}\hphantom{\raisebox{-0.5ex}{\scriptsize$\uparrow$00.00{\tiny$\pm$0.58}\%}} & 0.2846{\scriptsize$\pm$0.0099}\hphantom{\raisebox{-0.5ex}{\scriptsize$\uparrow$00.00{\tiny$\pm$0.47}\%}} & 0.6159{\scriptsize$\pm$0.0076}\hphantom{\raisebox{-0.5ex}{\scriptsize$\uparrow$00.00{\tiny$\pm$0.57}\%}} & 0.3321{\scriptsize$\pm$0.0081}\hphantom{\raisebox{-0.5ex}{\scriptsize$\uparrow$00.00{\tiny$\pm$0.65}\%}} \\ 
\textbf{MOMENT\_w\_DRPAD} & \textbf{0.3633}{\scriptsize$\pm$0.0078}\raisebox{-0.5ex}{\scriptsize$\uparrow$11.50{\tiny$\pm$0.76}\%} & \textbf{0.7145}{\scriptsize$\pm$0.0056}\raisebox{-0.5ex}{\scriptsize$\uparrow$2.58{\tiny$\pm$0.59}\%} & \textbf{0.3437}{\scriptsize$\pm$0.0060}\raisebox{-0.5ex}{\scriptsize$\uparrow$11.03{\tiny$\pm$0.42}\%} & \textbf{0.6845}{\scriptsize$\pm$0.0091}\raisebox{-0.5ex}{\scriptsize$\uparrow$3.68{\tiny$\pm$0.67}\%} & \textbf{0.3896}{\scriptsize$\pm$0.0073}\raisebox{-0.5ex}{\scriptsize$\uparrow$9.19{\tiny$\pm$0.69}\%} 
& \textbf{0.3372}{\scriptsize$\pm$0.0090}\raisebox{-0.5ex}{\scriptsize$\uparrow$9.34{\tiny$\pm$0.40}\%} & \textbf{0.6814}{\scriptsize$\pm$0.0050}\raisebox{-0.5ex}{\scriptsize$\uparrow$3.45{\tiny$\pm$0.71}\%} & \textbf{0.3097}{\scriptsize$\pm$0.0078}\raisebox{-0.5ex}{\scriptsize$\uparrow$8.82{\tiny$\pm$0.53}\%} & \textbf{0.6382}{\scriptsize$\pm$0.0097}\raisebox{-0.5ex}{\scriptsize$\uparrow$3.62{\tiny$\pm$0.69}\%} & \textbf{0.3598}{\scriptsize$\pm$0.0079}\raisebox{-0.5ex}{\scriptsize$\uparrow$8.34{\tiny$\pm$0.42}\%} \\ 
\addlinespace[2pt] 
CATCH & 0.2718{\scriptsize$\pm$0.0056}\hphantom{\raisebox{-0.5ex}{\scriptsize$\uparrow$00.00{\tiny$\pm$0.47}\%}} & 0.6727{\scriptsize$\pm$0.0091}\hphantom{\raisebox{-0.5ex}{\scriptsize$\uparrow$00.00{\tiny$\pm$0.78}\%}} & 0.2652{\scriptsize$\pm$0.0080}\hphantom{\raisebox{-0.5ex}{\scriptsize$\uparrow$00.00{\tiny$\pm$0.63}\%}} & 0.6284{\scriptsize$\pm$0.0077}\hphantom{\raisebox{-0.5ex}{\scriptsize$\uparrow$00.00{\tiny$\pm$0.69}\%}} & 0.3107{\scriptsize$\pm$0.0067}\hphantom{\raisebox{-0.5ex}{\scriptsize$\uparrow$00.00{\tiny$\pm$0.64}\%}} 
& 0.2553{\scriptsize$\pm$0.0065}\hphantom{\raisebox{-0.5ex}{\scriptsize$\uparrow$00.00{\tiny$\pm$0.40}\%}} & 0.6294{\scriptsize$\pm$0.0071}\hphantom{\raisebox{-0.5ex}{\scriptsize$\uparrow$00.00{\tiny$\pm$0.54}\%}} & 0.2419{\scriptsize$\pm$0.0084}\hphantom{\raisebox{-0.5ex}{\scriptsize$\uparrow$00.00{\tiny$\pm$0.70}\%}} & 0.5847{\scriptsize$\pm$0.0094}\hphantom{\raisebox{-0.5ex}{\scriptsize$\uparrow$00.00{\tiny$\pm$0.64}\%}} & 0.2894{\scriptsize$\pm$0.0076}\hphantom{\raisebox{-0.5ex}{\scriptsize$\uparrow$00.00{\tiny$\pm$0.30}\%}} \\ 
\textbf{CATCH\_w\_DRPAD} & \textbf{0.3150}{\scriptsize$\pm$0.0060}\raisebox{-0.5ex}{\scriptsize$\uparrow$15.89{\tiny$\pm$0.34}\%} & \textbf{0.6888}{\scriptsize$\pm$0.0086}\raisebox{-0.5ex}{\scriptsize$\uparrow$2.40{\tiny$\pm$0.47}\%} & \textbf{0.3035}{\scriptsize$\pm$0.0069}\raisebox{-0.5ex}{\scriptsize$\uparrow$14.44{\tiny$\pm$0.77}\%} & \textbf{0.6456}{\scriptsize$\pm$0.0083}\raisebox{-0.5ex}{\scriptsize$\uparrow$2.74{\tiny$\pm$0.55}\%} & \textbf{0.3489}{\scriptsize$\pm$0.0051}\raisebox{-0.5ex}{\scriptsize$\uparrow$12.29{\tiny$\pm$0.44}\%} 
& \textbf{0.2896}{\scriptsize$\pm$0.0082}\raisebox{-0.5ex}{\scriptsize$\uparrow$13.44{\tiny$\pm$0.48}\%} & \textbf{0.6558}{\scriptsize$\pm$0.0052}\raisebox{-0.5ex}{\scriptsize$\uparrow$4.20{\tiny$\pm$0.41}\%} & \textbf{0.2728}{\scriptsize$\pm$0.0087}\raisebox{-0.5ex}{\scriptsize$\uparrow$12.77{\tiny$\pm$0.51}\%} & \textbf{0.6119}{\scriptsize$\pm$0.0074}\raisebox{-0.5ex}{\scriptsize$\uparrow$4.65{\tiny$\pm$0.41}\%} & \textbf{0.3257}{\scriptsize$\pm$0.0056}\raisebox{-0.5ex}{\scriptsize$\uparrow$12.54{\tiny$\pm$0.72}\%} \\ 
\midrule 
\multicolumn{11}{l}{ \textit{Forecasting-based models} } \\[-1pt] 
\midrule 
Chronos & 0.2403{\scriptsize$\pm$0.0083}\hphantom{\raisebox{-0.5ex}{\scriptsize$\uparrow$00.00{\tiny$\pm$0.53}\%}} & 0.6674{\scriptsize$\pm$0.0079}\hphantom{\raisebox{-0.5ex}{\scriptsize$\uparrow$00.00{\tiny$\pm$0.44}\%}} & 0.2331{\scriptsize$\pm$0.0081}\hphantom{\raisebox{-0.5ex}{\scriptsize$\uparrow$00.00{\tiny$\pm$0.77}\%}} & 0.6214{\scriptsize$\pm$0.0084}\hphantom{\raisebox{-0.5ex}{\scriptsize$\uparrow$00.00{\tiny$\pm$0.46}\%}} & 0.2846{\scriptsize$\pm$0.0092}\hphantom{\raisebox{-0.5ex}{\scriptsize$\uparrow$00.00{\tiny$\pm$0.75}\%}} 
& 0.2721{\scriptsize$\pm$0.0054}\hphantom{\raisebox{-0.5ex}{\scriptsize$\uparrow$00.00{\tiny$\pm$0.32}\%}} & 0.6518{\scriptsize$\pm$0.0088}\hphantom{\raisebox{-0.5ex}{\scriptsize$\uparrow$00.00{\tiny$\pm$0.65}\%}} & 0.2394{\scriptsize$\pm$0.0062}\hphantom{\raisebox{-0.5ex}{\scriptsize$\uparrow$00.00{\tiny$\pm$0.54}\%}} & 0.6042{\scriptsize$\pm$0.0060}\hphantom{\raisebox{-0.5ex}{\scriptsize$\uparrow$00.00{\tiny$\pm$0.52}\%}} & 0.2976{\scriptsize$\pm$0.0079}\hphantom{\raisebox{-0.5ex}{\scriptsize$\uparrow$00.00{\tiny$\pm$0.32}\%}} \\ 
\textbf{Chronos\_w\_DRPAD} & \textbf{0.2822}{\scriptsize$\pm$0.0077}\raisebox{-0.5ex}{\scriptsize$\uparrow$17.44{\tiny$\pm$0.32}\%} & \textbf{0.6898}{\scriptsize$\pm$0.0053}\raisebox{-0.5ex}{\scriptsize$\uparrow$3.36{\tiny$\pm$0.47}\%} & \textbf{0.2716}{\scriptsize$\pm$0.0083}\raisebox{-0.5ex}{\scriptsize$\uparrow$16.52{\tiny$\pm$0.77}\%} & \textbf{0.6462}{\scriptsize$\pm$0.0100}\raisebox{-0.5ex}{\scriptsize$\uparrow$3.99{\tiny$\pm$0.61}\%} & \textbf{0.3244}{\scriptsize$\pm$0.0088}\raisebox{-0.5ex}{\scriptsize$\uparrow$13.98{\tiny$\pm$0.48}\%} 
& \textbf{0.3268}{\scriptsize$\pm$0.0079}\raisebox{-0.5ex}{\scriptsize$\uparrow$20.10{\tiny$\pm$0.61}\%} & \textbf{0.7124}{\scriptsize$\pm$0.0055}\raisebox{-0.5ex}{\scriptsize$\uparrow$9.30{\tiny$\pm$0.40}\%} & \textbf{0.2847}{\scriptsize$\pm$0.0085}\raisebox{-0.5ex}{\scriptsize$\uparrow$18.92{\tiny$\pm$0.38}\%} & \textbf{0.6521}{\scriptsize$\pm$0.0083}\raisebox{-0.5ex}{\scriptsize$\uparrow$7.93{\tiny$\pm$0.48}\%} & \textbf{0.3518}{\scriptsize$\pm$0.0052}\raisebox{-0.5ex}{\scriptsize$\uparrow$18.21{\tiny$\pm$0.73}\%} \\ 
\addlinespace[2pt] 
PatchTST & 0.3112{\scriptsize$\pm$0.0055}\hphantom{\raisebox{-0.5ex}{\scriptsize$\uparrow$00.00{\tiny$\pm$0.55}\%}} & 0.6993{\scriptsize$\pm$0.0094}\hphantom{\raisebox{-0.5ex}{\scriptsize$\uparrow$00.00{\tiny$\pm$0.45}\%}} & 0.2981{\scriptsize$\pm$0.0081}\hphantom{\raisebox{-0.5ex}{\scriptsize$\uparrow$00.00{\tiny$\pm$0.78}\%}} & 0.6537{\scriptsize$\pm$0.0086}\hphantom{\raisebox{-0.5ex}{\scriptsize$\uparrow$00.00{\tiny$\pm$0.71}\%}} & 0.3428{\scriptsize$\pm$0.0051}\hphantom{\raisebox{-0.5ex}{\scriptsize$\uparrow$00.00{\tiny$\pm$0.46}\%}} 
& 0.2881{\scriptsize$\pm$0.0080}\hphantom{\raisebox{-0.5ex}{\scriptsize$\uparrow$00.00{\tiny$\pm$0.79}\%}} & 0.6591{\scriptsize$\pm$0.0078}\hphantom{\raisebox{-0.5ex}{\scriptsize$\uparrow$00.00{\tiny$\pm$0.79}\%}} & 0.2307{\scriptsize$\pm$0.0058}\hphantom{\raisebox{-0.5ex}{\scriptsize$\uparrow$00.00{\tiny$\pm$0.50}\%}} & 0.5894{\scriptsize$\pm$0.0058}\hphantom{\raisebox{-0.5ex}{\scriptsize$\uparrow$00.00{\tiny$\pm$0.63}\%}} & 0.3160{\scriptsize$\pm$0.0085}\hphantom{\raisebox{-0.5ex}{\scriptsize$\uparrow$00.00{\tiny$\pm$0.50}\%}} \\ 
\textbf{PatchTST\_w\_DRPAD} & \textbf{0.3579}{\scriptsize$\pm$0.0090}\raisebox{-0.5ex}{\scriptsize$\uparrow$15.00{\tiny$\pm$0.43}\%} & \textbf{0.7147}{\scriptsize$\pm$0.0076}\raisebox{-0.5ex}{\scriptsize$\uparrow$2.21{\tiny$\pm$0.34}\%} & \textbf{0.3347}{\scriptsize$\pm$0.0071}\raisebox{-0.5ex}{\scriptsize$\uparrow$12.28{\tiny$\pm$0.43}\%} & \textbf{0.6707}{\scriptsize$\pm$0.0089}\raisebox{-0.5ex}{\scriptsize$\uparrow$2.60{\tiny$\pm$0.44}\%} & \textbf{0.3846}{\scriptsize$\pm$0.0071}\raisebox{-0.5ex}{\scriptsize$\uparrow$12.20{\tiny$\pm$0.50}\%} 
& \textbf{0.3401}{\scriptsize$\pm$0.0074}\raisebox{-0.5ex}{\scriptsize$\uparrow$18.07{\tiny$\pm$0.39}\%} & \textbf{0.7436}{\scriptsize$\pm$0.0059}\raisebox{-0.5ex}{\scriptsize$\uparrow$12.81{\tiny$\pm$0.78}\%} & \textbf{0.2975}{\scriptsize$\pm$0.0066}\raisebox{-0.5ex}{\scriptsize$\uparrow$28.98{\tiny$\pm$0.35}\%} & \textbf{0.6633}{\scriptsize$\pm$0.0092}\raisebox{-0.5ex}{\scriptsize$\uparrow$12.54{\tiny$\pm$0.61}\%} & \textbf{0.3766}{\scriptsize$\pm$0.0059}\raisebox{-0.5ex}{\scriptsize$\uparrow$19.16{\tiny$\pm$0.52}\%} \\ 
\addlinespace[2pt] 
TimeMixer & 0.3234{\scriptsize$\pm$0.0066}\hphantom{\raisebox{-0.5ex}{\scriptsize$\uparrow$00.00{\tiny$\pm$0.51}\%}} & 0.7084{\scriptsize$\pm$0.0085}\hphantom{\raisebox{-0.5ex}{\scriptsize$\uparrow$00.00{\tiny$\pm$0.49}\%}} & 0.3123{\scriptsize$\pm$0.0078}\hphantom{\raisebox{-0.5ex}{\scriptsize$\uparrow$00.00{\tiny$\pm$0.73}\%}} & 0.6643{\scriptsize$\pm$0.0069}\hphantom{\raisebox{-0.5ex}{\scriptsize$\uparrow$00.00{\tiny$\pm$0.44}\%}} & 0.3584{\scriptsize$\pm$0.0096}\hphantom{\raisebox{-0.5ex}{\scriptsize$\uparrow$00.00{\tiny$\pm$0.31}\%}} 
& 0.3056{\scriptsize$\pm$0.0092}\hphantom{\raisebox{-0.5ex}{\scriptsize$\uparrow$00.00{\tiny$\pm$0.76}\%}} & 0.6792{\scriptsize$\pm$0.0068}\hphantom{\raisebox{-0.5ex}{\scriptsize$\uparrow$00.00{\tiny$\pm$0.73}\%}} & 0.2897{\scriptsize$\pm$0.0052}\hphantom{\raisebox{-0.5ex}{\scriptsize$\uparrow$00.00{\tiny$\pm$0.44}\%}} & 0.6294{\scriptsize$\pm$0.0065}\hphantom{\raisebox{-0.5ex}{\scriptsize$\uparrow$00.00{\tiny$\pm$0.56}\%}} & 0.3418{\scriptsize$\pm$0.0070}\hphantom{\raisebox{-0.5ex}{\scriptsize$\uparrow$00.00{\tiny$\pm$0.35}\%}} \\ 
\textbf{TimeMixer\_w\_DRPAD} & \textbf{0.3635}{\scriptsize$\pm$0.0071}\raisebox{-0.5ex}{\scriptsize$\uparrow$12.41{\tiny$\pm$0.35}\%} & \textbf{0.7234}{\scriptsize$\pm$0.0099}\raisebox{-0.5ex}{\scriptsize$\uparrow$2.11{\tiny$\pm$0.72}\%} & \textbf{0.3409}{\scriptsize$\pm$0.0062}\raisebox{-0.5ex}{\scriptsize$\uparrow$9.17{\tiny$\pm$0.51}\%} & \textbf{0.6809}{\scriptsize$\pm$0.0096}\raisebox{-0.5ex}{\scriptsize$\uparrow$2.49{\tiny$\pm$0.63}\%} & \textbf{0.3916}{\scriptsize$\pm$0.0096}\raisebox{-0.5ex}{\scriptsize$\uparrow$9.26{\tiny$\pm$0.77}\%} 
& \textbf{0.3559}{\scriptsize$\pm$0.0055}\raisebox{-0.5ex}{\scriptsize$\uparrow$16.46{\tiny$\pm$0.42}\%} & \textbf{0.7281}{\scriptsize$\pm$0.0073}\raisebox{-0.5ex}{\scriptsize$\uparrow$7.20{\tiny$\pm$0.31}\%} & \textbf{0.3312}{\scriptsize$\pm$0.0075}\raisebox{-0.5ex}{\scriptsize$\uparrow$14.32{\tiny$\pm$0.31}\%} & \textbf{0.6753}{\scriptsize$\pm$0.0066}\raisebox{-0.5ex}{\scriptsize$\uparrow$7.29{\tiny$\pm$0.65}\%} & \textbf{0.3894}{\scriptsize$\pm$0.0052}\raisebox{-0.5ex}{\scriptsize$\uparrow$13.92{\tiny$\pm$0.76}\%} \\ 
\addlinespace[2pt] 
CARD & 0.3181{\scriptsize$\pm$0.0085}\hphantom{\raisebox{-0.5ex}{\scriptsize$\uparrow$00.00{\tiny$\pm$0.53}\%}} & 0.6991{\scriptsize$\pm$0.0100}\hphantom{\raisebox{-0.5ex}{\scriptsize$\uparrow$00.00{\tiny$\pm$0.49}\%}} & 0.3055{\scriptsize$\pm$0.0068}\hphantom{\raisebox{-0.5ex}{\scriptsize$\uparrow$00.00{\tiny$\pm$0.57}\%}} & 0.6550{\scriptsize$\pm$0.0088}\hphantom{\raisebox{-0.5ex}{\scriptsize$\uparrow$00.00{\tiny$\pm$0.73}\%}} & 0.3524{\scriptsize$\pm$0.0080}\hphantom{\raisebox{-0.5ex}{\scriptsize$\uparrow$00.00{\tiny$\pm$0.63}\%}} 
& 0.2997{\scriptsize$\pm$0.0085}\hphantom{\raisebox{-0.5ex}{\scriptsize$\uparrow$00.00{\tiny$\pm$0.42}\%}} & 0.6715{\scriptsize$\pm$0.0058}\hphantom{\raisebox{-0.5ex}{\scriptsize$\uparrow$00.00{\tiny$\pm$0.69}\%}} & 0.2784{\scriptsize$\pm$0.0070}\hphantom{\raisebox{-0.5ex}{\scriptsize$\uparrow$00.00{\tiny$\pm$0.37}\%}} & 0.6189{\scriptsize$\pm$0.0062}\hphantom{\raisebox{-0.5ex}{\scriptsize$\uparrow$00.00{\tiny$\pm$0.38}\%}} & 0.3297{\scriptsize$\pm$0.0067}\hphantom{\raisebox{-0.5ex}{\scriptsize$\uparrow$00.00{\tiny$\pm$0.61}\%}} \\ 
\textbf{CARD\_w\_DRPAD} & \textbf{0.3507}{\scriptsize$\pm$0.0062}\raisebox{-0.5ex}{\scriptsize$\uparrow$10.23{\tiny$\pm$0.42}\%} & \textbf{0.7130}{\scriptsize$\pm$0.0055}\raisebox{-0.5ex}{\scriptsize$\uparrow$1.99{\tiny$\pm$0.65}\%} & \textbf{0.3295}{\scriptsize$\pm$0.0062}\raisebox{-0.5ex}{\scriptsize$\uparrow$7.87{\tiny$\pm$0.47}\%} & \textbf{0.6706}{\scriptsize$\pm$0.0090}\raisebox{-0.5ex}{\scriptsize$\uparrow$2.38{\tiny$\pm$0.44}\%} & \textbf{0.3841}{\scriptsize$\pm$0.0095}\raisebox{-0.5ex}{\scriptsize$\uparrow$9.00{\tiny$\pm$0.80}\%} 
& \textbf{0.3412}{\scriptsize$\pm$0.0052}\raisebox{-0.5ex}{\scriptsize$\uparrow$13.85{\tiny$\pm$0.32}\%} & \textbf{0.7123}{\scriptsize$\pm$0.0065}\raisebox{-0.5ex}{\scriptsize$\uparrow$6.08{\tiny$\pm$0.62}\%} & \textbf{0.3126}{\scriptsize$\pm$0.0099}\raisebox{-0.5ex}{\scriptsize$\uparrow$12.28{\tiny$\pm$0.32}\%} & \textbf{0.6564}{\scriptsize$\pm$0.0077}\raisebox{-0.5ex}{\scriptsize$\uparrow$6.06{\tiny$\pm$0.68}\%} & \textbf{0.3725}{\scriptsize$\pm$0.0081}\raisebox{-0.5ex}{\scriptsize$\uparrow$12.98{\tiny$\pm$0.42}\%} \\ 
\addlinespace[2pt] 
TinyTimeMixer & 0.2824{\scriptsize$\pm$0.0076}\hphantom{\raisebox{-0.5ex}{\scriptsize$\uparrow$00.00{\tiny$\pm$0.34}\%}} & 0.6983{\scriptsize$\pm$0.0083}\hphantom{\raisebox{-0.5ex}{\scriptsize$\uparrow$00.00{\tiny$\pm$0.62}\%}} & 0.2779{\scriptsize$\pm$0.0055}\hphantom{\raisebox{-0.5ex}{\scriptsize$\uparrow$00.00{\tiny$\pm$0.67}\%}} & 0.6565{\scriptsize$\pm$0.0057}\hphantom{\raisebox{-0.5ex}{\scriptsize$\uparrow$00.00{\tiny$\pm$0.64}\%}} & 0.3247{\scriptsize$\pm$0.0066}\hphantom{\raisebox{-0.5ex}{\scriptsize$\uparrow$00.00{\tiny$\pm$0.33}\%}} 
& 0.2678{\scriptsize$\pm$0.0083}\hphantom{\raisebox{-0.5ex}{\scriptsize$\uparrow$00.00{\tiny$\pm$0.45}\%}} & 0.6624{\scriptsize$\pm$0.0092}\hphantom{\raisebox{-0.5ex}{\scriptsize$\uparrow$00.00{\tiny$\pm$0.53}\%}} & 0.2553{\scriptsize$\pm$0.0078}\hphantom{\raisebox{-0.5ex}{\scriptsize$\uparrow$00.00{\tiny$\pm$0.44}\%}} & 0.6098{\scriptsize$\pm$0.0093}\hphantom{\raisebox{-0.5ex}{\scriptsize$\uparrow$00.00{\tiny$\pm$0.71}\%}} & 0.3084{\scriptsize$\pm$0.0069}\hphantom{\raisebox{-0.5ex}{\scriptsize$\uparrow$00.00{\tiny$\pm$0.37}\%}} \\ 
\textbf{TinyTimeMixer\_w\_DRPAD} & \textbf{0.3311}{\scriptsize$\pm$0.0050}\raisebox{-0.5ex}{\scriptsize$\uparrow$17.23{\tiny$\pm$0.61}\%} & \textbf{0.7248}{\scriptsize$\pm$0.0074}\raisebox{-0.5ex}{\scriptsize$\uparrow$3.79{\tiny$\pm$0.79}\%} & \textbf{0.3188}{\scriptsize$\pm$0.0099}\raisebox{-0.5ex}{\scriptsize$\uparrow$14.69{\tiny$\pm$0.75}\%} & \textbf{0.6876}{\scriptsize$\pm$0.0069}\raisebox{-0.5ex}{\scriptsize$\uparrow$4.73{\tiny$\pm$0.41}\%} & \textbf{0.3706}{\scriptsize$\pm$0.0055}\raisebox{-0.5ex}{\scriptsize$\uparrow$14.15{\tiny$\pm$0.30}\%} 
& \textbf{0.3125}{\scriptsize$\pm$0.0073}\raisebox{-0.5ex}{\scriptsize$\uparrow$16.69{\tiny$\pm$0.79}\%} & \textbf{0.7068}{\scriptsize$\pm$0.0098}\raisebox{-0.5ex}{\scriptsize$\uparrow$6.70{\tiny$\pm$0.74}\%} & \textbf{0.2951}{\scriptsize$\pm$0.0067}\raisebox{-0.5ex}{\scriptsize$\uparrow$15.59{\tiny$\pm$0.76}\%} & \textbf{0.6527}{\scriptsize$\pm$0.0090}\raisebox{-0.5ex}{\scriptsize$\uparrow$7.03{\tiny$\pm$0.51}\%} & \textbf{0.3572}{\scriptsize$\pm$0.0090}\raisebox{-0.5ex}{\scriptsize$\uparrow$15.82{\tiny$\pm$0.67}\%} \\ 
\addlinespace[2pt] 
Pathformer & 0.3171{\scriptsize$\pm$0.0066}\hphantom{\raisebox{-0.5ex}{\scriptsize$\uparrow$00.00{\tiny$\pm$0.41}\%}} & 0.7063{\scriptsize$\pm$0.0068}\hphantom{\raisebox{-0.5ex}{\scriptsize$\uparrow$00.00{\tiny$\pm$0.50}\%}} & 0.2986{\scriptsize$\pm$0.0059}\hphantom{\raisebox{-0.5ex}{\scriptsize$\uparrow$00.00{\tiny$\pm$0.73}\%}} & 0.6596{\scriptsize$\pm$0.0091}\hphantom{\raisebox{-0.5ex}{\scriptsize$\uparrow$00.00{\tiny$\pm$0.36}\%}} & 0.3393{\scriptsize$\pm$0.0067}\hphantom{\raisebox{-0.5ex}{\scriptsize$\uparrow$00.00{\tiny$\pm$0.75}\%}} 
& 0.3015{\scriptsize$\pm$0.0078}\hphantom{\raisebox{-0.5ex}{\scriptsize$\uparrow$00.00{\tiny$\pm$0.55}\%}} & 0.6748{\scriptsize$\pm$0.0079}\hphantom{\raisebox{-0.5ex}{\scriptsize$\uparrow$00.00{\tiny$\pm$0.51}\%}} & 0.2792{\scriptsize$\pm$0.0076}\hphantom{\raisebox{-0.5ex}{\scriptsize$\uparrow$00.00{\tiny$\pm$0.45}\%}} & 0.6237{\scriptsize$\pm$0.0050}\hphantom{\raisebox{-0.5ex}{\scriptsize$\uparrow$00.00{\tiny$\pm$0.76}\%}} & 0.3226{\scriptsize$\pm$0.0099}\hphantom{\raisebox{-0.5ex}{\scriptsize$\uparrow$00.00{\tiny$\pm$0.56}\%}} \\ 
\textbf{Pathformer\_w\_DRPAD} & \textbf{0.3584}{\scriptsize$\pm$0.0060}\raisebox{-0.5ex}{\scriptsize$\uparrow$13.01{\tiny$\pm$0.70}\%} & \textbf{0.7231}{\scriptsize$\pm$0.0072}\raisebox{-0.5ex}{\scriptsize$\uparrow$2.38{\tiny$\pm$0.73}\%} & \textbf{0.3292}{\scriptsize$\pm$0.0086}\raisebox{-0.5ex}{\scriptsize$\uparrow$10.25{\tiny$\pm$0.76}\%} & \textbf{0.6778}{\scriptsize$\pm$0.0071}\raisebox{-0.5ex}{\scriptsize$\uparrow$2.76{\tiny$\pm$0.45}\%} & \textbf{0.3767}{\scriptsize$\pm$0.0060}\raisebox{-0.5ex}{\scriptsize$\uparrow$11.03{\tiny$\pm$0.47}\%} 
& \textbf{0.3468}{\scriptsize$\pm$0.0098}\raisebox{-0.5ex}{\scriptsize$\uparrow$15.02{\tiny$\pm$0.60}\%} & \textbf{0.7194}{\scriptsize$\pm$0.0083}\raisebox{-0.5ex}{\scriptsize$\uparrow$6.61{\tiny$\pm$0.52}\%} & \textbf{0.3175}{\scriptsize$\pm$0.0093}\raisebox{-0.5ex}{\scriptsize$\uparrow$13.72{\tiny$\pm$0.77}\%} & \textbf{0.6639}{\scriptsize$\pm$0.0051}\raisebox{-0.5ex}{\scriptsize$\uparrow$6.45{\tiny$\pm$0.50}\%} & \textbf{0.3681}{\scriptsize$\pm$0.0063}\raisebox{-0.5ex}{\scriptsize$\uparrow$14.10{\tiny$\pm$0.54}\%} \\ 
\addlinespace[2pt] 
Timer & 0.2852{\scriptsize$\pm$0.0095}\hphantom{\raisebox{-0.5ex}{\scriptsize$\uparrow$00.00{\tiny$\pm$0.61}\%}} & 0.6760{\scriptsize$\pm$0.0060}\hphantom{\raisebox{-0.5ex}{\scriptsize$\uparrow$00.00{\tiny$\pm$0.50}\%}} & 0.2751{\scriptsize$\pm$0.0065}\hphantom{\raisebox{-0.5ex}{\scriptsize$\uparrow$00.00{\tiny$\pm$0.80}\%}} & 0.6312{\scriptsize$\pm$0.0076}\hphantom{\raisebox{-0.5ex}{\scriptsize$\uparrow$00.00{\tiny$\pm$0.35}\%}} & 0.3188{\scriptsize$\pm$0.0095}\hphantom{\raisebox{-0.5ex}{\scriptsize$\uparrow$00.00{\tiny$\pm$0.41}\%}} 
& 0.2694{\scriptsize$\pm$0.0099}\hphantom{\raisebox{-0.5ex}{\scriptsize$\uparrow$00.00{\tiny$\pm$0.46}\%}} & 0.6387{\scriptsize$\pm$0.0063}\hphantom{\raisebox{-0.5ex}{\scriptsize$\uparrow$00.00{\tiny$\pm$0.37}\%}} & 0.2513{\scriptsize$\pm$0.0078}\hphantom{\raisebox{-0.5ex}{\scriptsize$\uparrow$00.00{\tiny$\pm$0.44}\%}} & 0.5932{\scriptsize$\pm$0.0090}\hphantom{\raisebox{-0.5ex}{\scriptsize$\uparrow$00.00{\tiny$\pm$0.69}\%}} & 0.2998{\scriptsize$\pm$0.0070}\hphantom{\raisebox{-0.5ex}{\scriptsize$\uparrow$00.00{\tiny$\pm$0.56}\%}} \\ 
\textbf{Timer\_w\_DRPAD} & \textbf{0.3330}{\scriptsize$\pm$0.0075}\raisebox{-0.5ex}{\scriptsize$\uparrow$16.75{\tiny$\pm$0.32}\%} & \textbf{0.6938}{\scriptsize$\pm$0.0053}\raisebox{-0.5ex}{\scriptsize$\uparrow$2.64{\tiny$\pm$0.79}\%} & \textbf{0.3171}{\scriptsize$\pm$0.0100}\raisebox{-0.5ex}{\scriptsize$\uparrow$15.29{\tiny$\pm$0.61}\%} & \textbf{0.6504}{\scriptsize$\pm$0.0062}\raisebox{-0.5ex}{\scriptsize$\uparrow$3.05{\tiny$\pm$0.33}\%} & \textbf{0.3640}{\scriptsize$\pm$0.0069}\raisebox{-0.5ex}{\scriptsize$\uparrow$14.21{\tiny$\pm$0.63}\%} 
& \textbf{0.3157}{\scriptsize$\pm$0.0061}\raisebox{-0.5ex}{\scriptsize$\uparrow$17.19{\tiny$\pm$0.49}\%} & \textbf{0.6894}{\scriptsize$\pm$0.0055}\raisebox{-0.5ex}{\scriptsize$\uparrow$7.94{\tiny$\pm$0.37}\%} & \textbf{0.2896}{\scriptsize$\pm$0.0062}\raisebox{-0.5ex}{\scriptsize$\uparrow$15.24{\tiny$\pm$0.58}\%} & \textbf{0.6398}{\scriptsize$\pm$0.0065}\raisebox{-0.5ex}{\scriptsize$\uparrow$7.85{\tiny$\pm$0.66}\%} & \textbf{0.3482}{\scriptsize$\pm$0.0082}\raisebox{-0.5ex}{\scriptsize$\uparrow$16.14{\tiny$\pm$0.64}\%} \\ 
Time-MoE & 0.2815{\scriptsize$\pm$0.0087}\hphantom{\raisebox{-0.5ex}{\scriptsize$\uparrow$00.00{\tiny$\pm$0.42}\%}} & 0.6946{\scriptsize$\pm$0.0058}\hphantom{\raisebox{-0.5ex}{\scriptsize$\uparrow$00.00{\tiny$\pm$0.56}\%}} & 0.2707{\scriptsize$\pm$0.0080}\hphantom{\raisebox{-0.5ex}{\scriptsize$\uparrow$00.00{\tiny$\pm$0.57}\%}} & 0.6558{\scriptsize$\pm$0.0093}\hphantom{\raisebox{-0.5ex}{\scriptsize$\uparrow$00.00{\tiny$\pm$0.66}\%}} & 0.3221{\scriptsize$\pm$0.0099}\hphantom{\raisebox{-0.5ex}{\scriptsize$\uparrow$00.00{\tiny$\pm$0.48}\%}} 
& 0.2748{\scriptsize$\pm$0.0054}\hphantom{\raisebox{-0.5ex}{\scriptsize$\uparrow$00.00{\tiny$\pm$0.70}\%}} & 0.6613{\scriptsize$\pm$0.0071}\hphantom{\raisebox{-0.5ex}{\scriptsize$\uparrow$00.00{\tiny$\pm$0.61}\%}} & 0.2546{\scriptsize$\pm$0.0060}\hphantom{\raisebox{-0.5ex}{\scriptsize$\uparrow$00.00{\tiny$\pm$0.32}\%}} & 0.6125{\scriptsize$\pm$0.0073}\hphantom{\raisebox{-0.5ex}{\scriptsize$\uparrow$00.00{\tiny$\pm$0.57}\%}} & 0.3057{\scriptsize$\pm$0.0077}\hphantom{\raisebox{-0.5ex}{\scriptsize$\uparrow$00.00{\tiny$\pm$0.73}\%}} \\ 
\textbf{Time-MoE\_w\_DRPAD} & \textbf{0.3520}{\scriptsize$\pm$0.0064}\raisebox{-0.5ex}{\scriptsize$\uparrow$25.04{\tiny$\pm$0.58}\%} & \textbf{0.7220}{\scriptsize$\pm$0.0068}\raisebox{-0.5ex}{\scriptsize$\uparrow$3.94{\tiny$\pm$0.39}\%} & \textbf{0.3286}{\scriptsize$\pm$0.0050}\raisebox{-0.5ex}{\scriptsize$\uparrow$21.39{\tiny$\pm$0.56}\%} & \textbf{0.6907}{\scriptsize$\pm$0.0068}\raisebox{-0.5ex}{\scriptsize$\uparrow$5.32{\tiny$\pm$0.68}\%} & \textbf{0.3771}{\scriptsize$\pm$0.0077}\raisebox{-0.5ex}{\scriptsize$\uparrow$17.08{\tiny$\pm$0.36}\%} 
& \textbf{0.3294}{\scriptsize$\pm$0.0058}\raisebox{-0.5ex}{\scriptsize$\uparrow$19.87{\tiny$\pm$0.71}\%} & \textbf{0.7157}{\scriptsize$\pm$0.0080}\raisebox{-0.5ex}{\scriptsize$\uparrow$8.23{\tiny$\pm$0.38}\%} & \textbf{0.3002}{\scriptsize$\pm$0.0065}\raisebox{-0.5ex}{\scriptsize$\uparrow$17.91{\tiny$\pm$0.57}\%} & \textbf{0.6628}{\scriptsize$\pm$0.0082}\raisebox{-0.5ex}{\scriptsize$\uparrow$8.21{\tiny$\pm$0.49}\%} & \textbf{0.3621}{\scriptsize$\pm$0.0051}\raisebox{-0.5ex}{\scriptsize$\uparrow$18.45{\tiny$\pm$0.42}\%} \\ 
\bottomrule 
\end{tabular} 
} 
\end{table*}

\section{Detailed Mathematical Proof}
\label{appendix:math}

This paper proposes a dynamic replacement strategy: when an anomaly is detected, the model's prediction is used to replace the true value for subsequent forecasting. To verify the effectiveness of this strategy, this section provides a step-by-step mathematical proof. The essence of the dynamic replacement strategy is to enhance forecasting robustness by iteratively correcting the reliability of the input sequence. We use a linear model as the theoretical tool due to its transparency for analyzing anomaly propagation mechanisms. The strategy can be directly extended to nonlinear models (see Appendix~\ref{Nonlinear}). Specifically, we derive general conclusions by considering the case where the input window contains only a single anomaly.

We assume a single anomaly in the input window. Suppose the anomaly introduces a fixed deviation $\Delta$ compared to the true value. We first analyze the case where $\Delta$ is a deterministic value, and then generalize to the case where $\Delta$ follows an arbitrary distribution. Based on this, we prove that under certain conditions, the dynamic replacement strategy can effectively reduce the impact of anomalies on the prediction results, thereby improving forecasting accuracy. The detailed proof is as follows:

\subsection{Data Generation Model}

To simulate the normal patterns of time series data in a general manner, we assume an arbitrary underlying function \(f(t)\) that satisfies the Lipschitz continuity condition, ensuring the sequence is sufficiently smooth. Specifically, \(f(t)\) is Lipschitz continuous if there exists a constant \(K > 0\) such that for all \(t_1, t_2\),
\[
|f(t_1) - f(t_2)| \leq K |t_1 - t_2|.
\]
This condition guarantees bounded variation and prevents abrupt changes in the normal data patterns.

We construct the training set standard time series using this function:
\[
x_t = f(t).
\]
The test set standard time series is constructed by superimposing Gaussian noise on the function:
\[
x_t = f(t) + \varepsilon_t, \quad \varepsilon_t \sim \mathcal{N}(0, \sigma^2),
\]
where \(\varepsilon_t\) is Gaussian noise with mean \(0\) and variance \(\sigma^2\). To introduce anomalies, we add a fixed deviation \(\Delta\) at a random time \(k\), generating an anomalous data point as:
\[
x_k = f(k) + \varepsilon_k + \Delta.
\]

Based on this setup, we use a single-layer fully connected neural network as the prediction model, with the input being the past \(L\) time steps and the output being the next time step's prediction:
\[
\hat{x}_t = \sum_{j=1}^{L} w_j x_{t-j} + b,
\]
where \(w_j\) denotes the weight corresponding to \(x_{t-j}\), that is, [$f(t-1)$, $f(t-2)$, \ldots, $f(t-L)$] \text{ correspond to } [$w_1$, $w_2$, \ldots, $w_L$]. We assume the model has been trained sufficiently on clean data so that the weights \(w_j\) and bias \(b\) have converged to optimal values, allowing the model to accurately predict the underlying signal without noise or anomalies:
\[
\sum_{j=1}^{L} w_j f(t-j) + b \approx f(t).
\]

This assumption ensures that the network can accurately fit the normal time series in the absence of anomalies, laying the foundation for the subsequent analysis of anomaly impact and the effectiveness of the dynamic replacement strategy.

In this study, we design a control group and an experimental group to evaluate the effectiveness of the dynamic replacement strategy.

The \textbf{control group} uses the traditional forecasting method, i.e., modeling and predicting directly on the entire time series without correcting the detected anomalies. The input to the model may thus contain anomalies, and predictions are made based on these inputs. The results of the control group help measure the degradation of predictive performance due to the presence of anomalies.

The \textbf{experimental group} uses the dynamic replacement strategy, where detected anomalies are replaced by the model's predicted values, and the modified sequence is then used for subsequent predictions. The core idea is to weaken the influence of anomalies on future forecasts and improve overall prediction accuracy. The MSE results of the experimental group can evaluate the strategy's effectiveness in mitigating anomaly interference.

By comparing the control and experimental groups, we can quantify the advantages of the dynamic replacement strategy under different anomaly types and distribution conditions, and further analyze its applicability and limitations.

\subsection{Error Analysis of Control Group (Without Replacing Anomalies)}

\textbf{Control Group (No Replacement):}

Suppose at time $t$, the input window contains an anomaly at time step $t-i$ (random moment $k$), where
\[
x_{t-i} = f(t-i) + \varepsilon_{t-i} + \Delta.
\]
Then the predicted value is:
\[
\hat{x}_t = 
\underbrace{\sum_{j\neq i}^L w_j \left(f(t-j) + \varepsilon_{t-j}\right) + b}_{\text{normal prediction terms}}
+ w_i \left(f(t-i) + \varepsilon_{t-i} + \Delta\right).
\]
Simplifying:
\[
\hat{x}_t = \sum_{j=1}^{L} w_j f(t-j) + b + \sum_{j=1}^{L} w_j \varepsilon_{t-j} + w_i \Delta.
\]

Given the model assumption:
\[
\sum_{j=1}^{L} w_j f(t-j) + b \approx f(t).
\]
the prediction error is:
\[
e_t = \hat{x}_t - (f(t) + \varepsilon_t) = \underbrace{\sum_{j=1}^{L} w_j \varepsilon_{t-j} - \varepsilon_t}_{\text{noise error term}} + w_i \Delta.
\]

The mean squared error (MSE) is defined as:
\[
\mathrm{MSE} = \mathbb{E}[e_t^2].
\]
Substituting $e_t$:
\[
e_t^2 = \left(\sum_{j=1}^{L} w_j \varepsilon_{t-j} - \varepsilon_t + w_i \Delta\right)^2.
\]
Expanding the square:

\[
\resizebox{0.96\linewidth}{!}{$\displaystyle
e_t^2 = \left(\displaystyle\sum_{j=1}^{L} w_j \varepsilon_{t-j} - \varepsilon_t\right)^2 + 2\left(\displaystyle\sum_{j=1}^{L} w_j \varepsilon_{t-j} - \varepsilon_t\right)(w_i \Delta) + (w_i \Delta)^2,
$}
\]
where:$\varepsilon_{t-j}$ and $\varepsilon_t$ are Gaussian noises with $\varepsilon_t \sim \mathcal{N}(0, \sigma^2)$ and are assumed to be independent. $w_j$ and $w_i$ are constants (model weights).

Since the expectation operator $\mathbb{E}[\cdot]$ is linear:
- The second term's expectation is:

\[
\resizebox{0.96\linewidth}{!}{$\displaystyle
\mathbb{E}\left[2\left(\displaystyle\sum_{j=1}^{L} w_j \varepsilon_{t-j} - \varepsilon_t\right)(w_i \Delta)\right] = 2w_i \Delta \cdot \mathbb{E}\left[\displaystyle\sum_{j=1}^{L} w_j \varepsilon_{t-j} - \varepsilon_t\right] = 0.
$}
\]
- The third term's expectation is:
\[
\mathbb{E}\left[(w_i \Delta)^2\right] = w_i^2 \Delta^2.
\]

For the first term:
\[
\mathbb{E}\left[\left(\sum_{j=1}^{L} w_j \varepsilon_{t-j} - \varepsilon_t\right)^2\right] = \mathrm{Var}\left(\sum_{j=1}^{L} w_j \varepsilon_{t-j} - \varepsilon_t\right).
\]

For a linear combination $X = \sum_{k} a_k Y_k$, the variance is:

\[
\resizebox{0.96\linewidth}{!}{$\displaystyle
\mathrm{Var}\left(\displaystyle\sum_{k} a_k Y_k\right) = \displaystyle\sum_{k} a_k^2 \mathrm{Var}(Y_k) + 2\displaystyle\sum_{k<l} a_k a_l \mathrm{Cov}(Y_k, Y_l).
$}
\]
Since the noises are independent:
\[
\mathrm{Cov}(\varepsilon_{t-j}, \varepsilon_t) = 0.
\]
Thus:
\[
\mathrm{Var}\left(\sum_{j=1}^{L} w_j \varepsilon_{t-j} - \varepsilon_t\right) = \sum_{j=1}^{L} w_j^2 \sigma^2 + \sigma^2.
\]

Substituting into the MSE expression:
\begin{equation}
\mathrm{MSE}_{\text{control}} = \sigma^2\left(1 + \sum_{j=1}^{L} w_j^2\right) + w_i^2 \Delta^2.
\end{equation}

When $\Delta$ follows an arbitrary distribution $\mathcal{D}$:
\[
\Delta_k \sim \mathcal{D}.
\]
with mean $\mu_\Delta$ and variance $\sigma_\Delta^2$. In practical time series anomaly detection, the second moment of anomalies often exceeds that of Gaussian noise:
\[
\mathbb{E}[\Delta_k^2] = \sigma_\Delta^2 + \mu_\Delta^2 > \sigma^2.
\]

The computation for MSE remains consistent, except that:
\[
\mathbb{E}\left[(w_i \Delta)^2\right] = w_i^2 (\sigma_\Delta^2 + \mu_\Delta^2).
\]

Thus, the MSE of the control group under an arbitrary distribution is:

\begin{equation}
    \mathrm{MSE}_{\text{control, arbitrary distribution}} = \sigma^2\left(1 + \sum_{j=1}^{L} w_j^2\right) + w_i^2 (\sigma_\Delta^2 + \mu_\Delta^2).
\end{equation}

\subsection{Error Analysis for Experimental Group (Dynamic Prediction Replacement)}
\label{sec:exp_group}

The experimental group replaces outliers $x_{t-i}$ with historical predictions $\hat{x}_{t-i}$. The replacement value is defined as:
\begin{equation*}
{x}_{t-i}' = \hat{x}_{t-i} = f(t-i) + \varepsilon_{t-i} + e_{t-i},
\end{equation*}
where $e_{t-i} \triangleq \hat{x}_{t-i} - [f(t-i) + \varepsilon_{t-i}]$ represents the historical prediction error. From Appendix~\ref{E[e_t] = 0}, we have established that $\mathbb{E}[e_t] = 0$ for any time $t$, and let $\mathrm{Var}(e_{t-i}) = \sigma_e^2$.

\subsubsection*{Prediction Error Derivation}
Following similar derivation logic as the control group, the prediction becomes:
\begin{equation*}
\hat{x}_t' = \underbrace{\sum_{j=1}^L w_j f(t-j) + b}_{\text{Normal prediction term}} + w_i e_{t-i}.
\end{equation*}

The prediction error is then:
\begin{align}
e_t' &= \hat{x}_t' - [f(t) + \varepsilon_t] \nonumber \\
&= \left[\sum_{j=1}^L w_j f(t-j) + b + w_i e_{t-i}\right] - [f(t) + \varepsilon_t] \nonumber \\
&= \underbrace{\sum_{j=1}^L w_j \varepsilon_{t-j} - \varepsilon_t}_{\text{Noise error term}} + w_i e_{t-i}. \label{eq:error_decomp}
\end{align}

\subsubsection*{MSE Decomposition}
The mean squared error (MSE) is given by $\mathrm{MSE} = \mathbb{E}[{e_t'}^2]$. Expanding ${(e_t')}^2$:

\begin{equation*}
\small
\begin{aligned}
(e_t')^2
&= \underbrace{\left(\sum_{j=1}^L w_j \varepsilon_{t-j} - \varepsilon_t\right)^2}_{\text{A}} \\
&\quad + \underbrace{2\left(\sum_{j=1}^L w_j \varepsilon_{t-j} - \varepsilon_t\right)(w_i e_{t-i})}_{\text{B}} + \underbrace{(w_i e_{t-i})^2}_{\text{C}} .
\end{aligned}
\end{equation*}

\subsubsection{Term A Analysis}
\begin{align*}
\mathbb{E}[A] &= \mathbb{E}\left[\left(\sum_{j=1}^L w_j \varepsilon_{t-j} - \varepsilon_t\right)^2\right] \nonumber \\
&= \sigma^2\left(1 + \sum_{j=1}^L w_j^2\right). \label{eq:termA}
\end{align*}
This matches the control group's noise error variance derivation.

\subsubsection{Term C Analysis}
\begin{equation*}
\mathbb{E}[C] = w_i^2 \mathrm{Var}(e_{t-i}) = w_i^2 \sigma_e^2. \label{eq:termC}
\end{equation*}

\subsubsection{Term B Analysis}
\label{appendex:not strictly independent}
\begin{figure} [!]
  \centering
  \includegraphics[width=\linewidth]{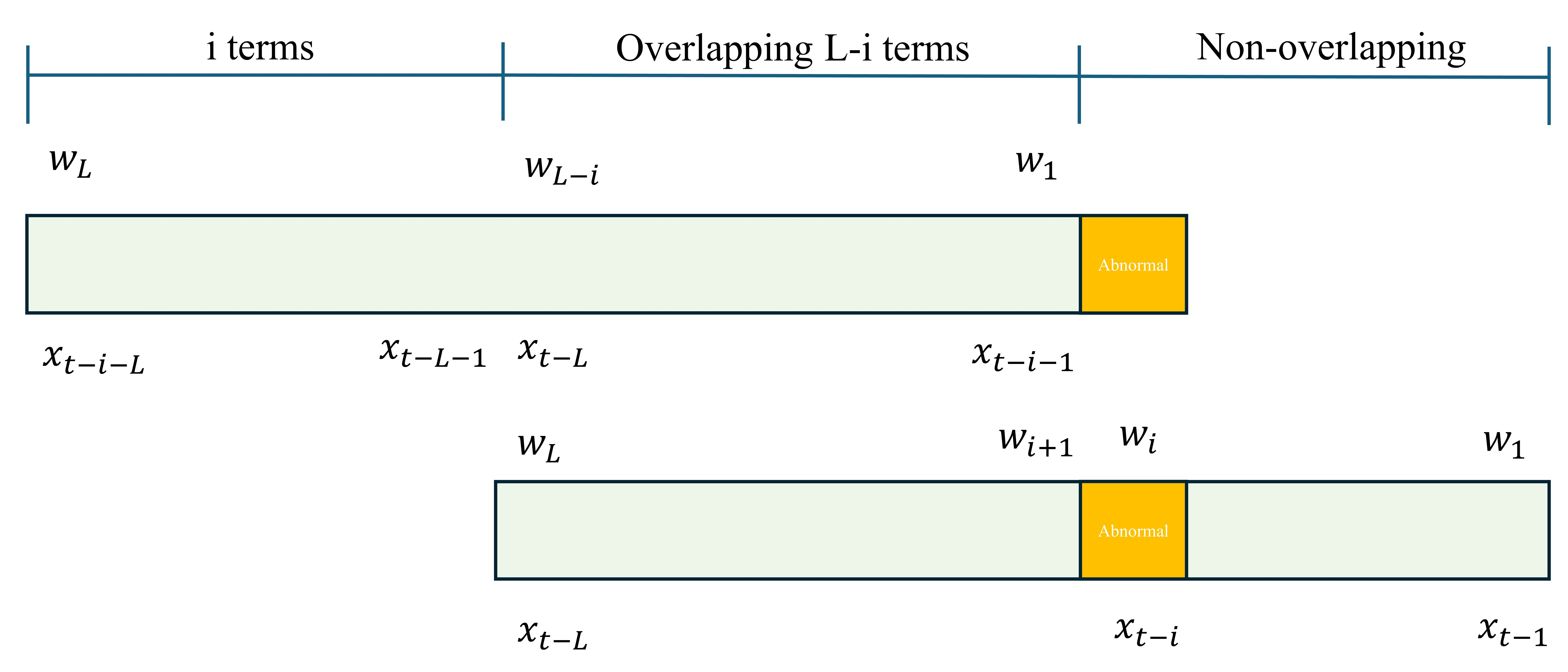}
  \caption{Illustration of temporal input structure and cross-Term interference in dynamic replacement.}
  \label{fig:image_math}
\end{figure}

Figure~\ref{fig:image_math} illustrates the temporal structure of the input sequence used for autoregressive prediction, highlighting the influence of dynamic anomaly replacement on prediction error. The lower two timelines depict how an anomalous input $x_{t-i}$ (marked in orange) is involved in both the prediction of $x_t$ and the historical prediction of $x_{t-i}$ itself. The top timeline decomposes the weight allocation into two regions: the first $i$ terms (affected by the anomaly through $e_{t-i}$), and the remaining $L - i$ terms, which may share overlapping noise components due to common history. This overlap results in cross-terms such as $\mathbb{E}[e_{t-i} \varepsilon_{t-j}]$ in the error expansion, breaking independence and introducing additional variance. Such dependency explains the emergence of the term $2 w_i \sigma^2 (\sum_{k=1}^{L-i} w_{i+k} w_k - w_i)$ in the MSE derivation.

So the cross-term expectation in Equation~\eqref{eq:error_decomp} requires careful analysis:
\begin{align*}
\mathbb{E}[B] &= 2w_i \mathbb{E}\left[\left(\sum_{j=1}^L w_j \varepsilon_{t-j} - \varepsilon_t\right)e_{t-i}\right] \nonumber \\
&= 2w_i \left(\sum_{j=1}^L w_j \mathbb{E}[\varepsilon_{t-j}e_{t-i}] - \underbrace{\mathbb{E}[\varepsilon_t e_{t-i}]}_{0}\right), \label{eq:termB_cross}
\end{align*}
where $\mathbb{E}[\varepsilon_t e_{t-i}] = 0$ due to temporal independence.

Following the same decomposition as in Equation~(\ref{eq:error_decomp}), the historical prediction error $e_{t-i}$ is given by:
\begin{equation}
e_{t-i} = \sum_{k=1}^L w_k \varepsilon_{t-i-k} - \varepsilon_{t-i}. \label{eq:error_decomp_hist}
\end{equation}
This decomposition comes from the model's training on normal data where $\sum_{k=1}^L w_k f(t-i-k) + b \approx f(t-i)$.

As illustrated in Figure~\ref{fig:image_math}, by substituting Equation~(\ref{eq:error_decomp_hist}) into the expectation, we obtain:

\begin{align}
\small
\sum_{j=1}^L w_j \mathbb{E}[\varepsilon_{t-j}e_{t-i}] 
&= \sum_{j=1}^L w_j \mathbb{E}\left[\varepsilon_{t-j}\left(\sum_{k=1}^L w_k \varepsilon_{t-i-k} - \varepsilon_{t-i}\right)\right] \nonumber \\
&\quad \text{(Substituting the expression for $e_{t-i}$ from Eq.~\eqref{eq:error_decomp_hist})} \nonumber \\
&= \sum_{j=1}^L \sum_{k=1}^L w_j w_k \mathbb{E}[\varepsilon_{t-j}\varepsilon_{t-i-k}] - \sum_{j=1}^L w_j \mathbb{E}[\varepsilon_{t-j}\varepsilon_{t-i}] \nonumber \\
&\quad \text{(Distributing the expectation and weights)} \nonumber \\
&= \sum_{k=1}^L w_k \left(\sum_{j=1}^L w_j \mathbb{E}[\varepsilon_{t-j}\varepsilon_{t-i-k}]\right) - \sum_{j=1}^L w_j \mathbb{E}[\varepsilon_{t-j}\varepsilon_{t-i}] \nonumber \\
&\quad \text{(Reordering summation operations)} \nonumber \\
&= \sum_{k=1}^L w_k \left(\sigma^2 \sum_{j=1}^L w_j \delta_{j,i+k}\right) - \sigma^2 \sum_{j=1}^L w_j \delta_{j,i} \nonumber \\
&\quad \text{(Applying i.i.d. noise property: $\mathbb{E}[\varepsilon_a\varepsilon_b] = \sigma^2\delta_{a,b}$)} \nonumber \\
&= \sigma^2 \sum_{k=1}^L w_k w_{i+k} \mathbb{I}(i+k \leq L) - \sigma^2 w_i \nonumber \\
&\quad \text{(Evaluating Kronecker delta $\delta_{j,i+k}$)} \nonumber \\
&= \sigma^2 \left(\sum_{k=1}^{L-i} w_k w_{i+k}\right) - \sigma^2 w_i \nonumber \\
&\quad \text{(Truncating sum since $w_{i+k}=0$ for $i+k>L$)} \nonumber \\
&= \sigma^2 \left(\sum_{k=1}^{L-i} w_{i+k}w_k - w_i\right), \label{eq:covariance_result_detail}
\end{align}

where we use the following mathematical constructs:
\begin{itemize}
\item \textbf{Kronecker delta}: $\delta_{a,b} = \begin{cases} 
1 & \text{if } a = b \\
0 & \text{otherwise}
\end{cases}$

\item \textbf{Indicator function}: $\mathbb{I}(P) = \begin{cases}
1 & \text{if proposition } P \text{ is true} \\
0 & \text{otherwise}
\end{cases}$

\item \textbf{Boundary condition}: $w_m = 0$ for all $m > L$
\end{itemize}

The key insight comes from the temporal alignment condition:
\begin{equation*}
\mathbb{E}[\varepsilon_{t-j}\varepsilon_{t-i-k}] = \sigma^2 \delta_{j,i+k} = \begin{cases}
\sigma^2, & \text{if } t-j = t-i-k\ (j = i+k), \\
0, & \text{otherwise}.
\end{cases}
\end{equation*}

This derivation explicitly shows how the temporal correlations between:
\begin{itemize}
\item Current window's noise terms ($\varepsilon_{t-j}$)
\item Historical prediction error components ($\varepsilon_{t-i-k}$)
\end{itemize}
thus, we generate the weight coupling terms in the final expression:
\begin{equation*}
    \mathbb{E}[B] = 2w_i \sigma^2\left(\sum_{k=1}^{L-i} w_{i+k}w_k - w_i\right).
\end{equation*}

\subsection{Final MSE Expression}
Combining all components:
\begin{align*}
\mathrm{MSE}_{\text{exp}} &= \sigma^2\left(1 + \sum_{j=1}^L w_j^2\right) + w_i^2 \sigma_e^2 \nonumber \\
&\quad + 2w_i \sigma^2\left(\sum_{k=1}^{L-i} w_{i+k}w_k - w_i\right).
\end{align*}

\subsubsection{Analytical Expression for the MSE Difference Between Two Groups}

Summarizing:
\begin{equation*}
\mathrm{MSE}_{\text{ctrl}} = \sigma^2\left(1+\sum_{j=1}^{L}w_j^2\right) + w_i^2\Delta^2.
\end{equation*}

\[
\resizebox{0.96\linewidth}{!}{$\displaystyle
\mathrm{MSE}_{\text{exp}} = \sigma^2\left(1+\displaystyle\sum_{j=1}^{L}w_j^2\right) + w_i^2\sigma_e^2 + 2w_i\sigma^2\left(\displaystyle\sum_{k=1}^{L-i}w_{i+k}w_{k} - w_i\right).
$}
\]

Thus, the difference is:

\[
\resizebox{0.96\linewidth}{!}{$\displaystyle
\mathrm{MSE}_{\text{ctrl}} - \mathrm{MSE}_{\text{exp}} = w_i^2(\Delta^2 - \sigma_e^2) - 2w_i\sigma^2\left(\displaystyle\sum_{k=1}^{L-i}w_{i+k}w_{k} - w_i\right).
$}
\]

When $\Delta$ is extended to a random variable with mean $\mu_\Delta$ and variance $\sigma_\Delta^2$, the difference becomes:

\[
\resizebox{0.96\linewidth}{!}{$\displaystyle
\mathrm{MSE}_{\text{ctrl}} - \mathrm{MSE}_{\text{exp}} = w_i^2(\sigma_\Delta^2+\mu_\Delta^2-\sigma_e^2) - 2w_i\sigma^2\left(\displaystyle\sum_{k=1}^{L-i}w_{i+k}w_{k} - w_i\right).
$}
\]
The experimental group outperforms the control group when:
\begin{equation*}
\sigma_\Delta^2 + \mu_\Delta^2 > \sigma_e^2 + 2\sigma^2\left(\frac{\sum_{k=1}^{L-i}w_{i+k}w_{k}}{w_i} - 1\right).
\end{equation*}

where $\sigma_e^2 = \sigma^2 \left( \sum_{i=1}^{L} w_i^2 + 1 \right)$. Combining terms, the inequality becomes:

\begin{equation}
\label{eq:main_inequality}
\mathbf{\sigma}_\Delta^2 + \mathbf{\mu}_\Delta^2 > \sigma^2 \left( \sum_{i=1}^{L} w_i^2 + 1 \right) + 2\sigma^2 \left[ \frac{\sum_{k=1}^{L-i} w_{i+k} w_k}{w_i} - 1 \right],
\end{equation}
where $\mathbf{\sigma}_\Delta^2 + \mathbf{\mu}_\Delta^2$ represents the second moment of the anomaly signal. The presence of the regression weight $w_i$ in the denominator, which depends on data-driven estimates, renders analytical derivation of a closed-form guarantee for \eqref{eq:main_inequality} intractable. To address this, we conducted an extensive numerical simulation study to empirically evaluate the probability that the inequality holds, thereby assessing the practical robustness of the method.

\subsection{Numerical Simulation}
\label{appendix: Numerical Simulation}

To validate the inequality \eqref{eq:main_inequality}, we conducted simulations on time series data satisfying the Lipschitz smoothness condition, which ensures bounded gradients. We generated sequences using a random walk process smoothed with a Gaussian filter (sigma = 2.0):
\[
x_t = \sum_{s=1}^t \eta_s, \quad \eta_s \sim \mathcal{N}(0, 0.3^2),
\]
followed by convolution with a Gaussian kernel to enforce smoothness and the Lipschitz condition while capturing temporal dependencies and stochastic fluctuations. All sequences were normalized to the unit interval $[0, 1]$, with $\mu$ and $\sigma^2$ representing the mean and variance of the normalized sequence.

For each sequence of length $n + L$, we constructed a lagged feature matrix $X \in \mathbb{R}^{n \times L}$ and target vector $y \in \mathbb{R}^n$, fitting a ridge regression (with L2 regularization) to obtain weights $w \in \mathbb{R}^L$. The regularization parameter $\lambda$ was adaptively selected based on the condition number of $X^\top X$, ranging from $10^{-6}$ to $10^{-3}$ times the average eigenvalue to ensure numerical stability. The noise variance $\sigma^2$ was estimated from the residuals. The anomaly second moment $\mathbf{\mu}_\Delta^2 + \mathbf{\sigma}_\Delta^2$ was approximated using the derived form $\mu^2 + 8.575\mu\sigma + 20.014\sigma^2$, and the right-hand side threshold was computed as $\sigma^2 \left( \sum_{i=1}^{L} w_i^2 + 1 \right) + 2\sigma^2 \left( Q_i - 1 \right)$, where $Q_i = \frac{\sum_{k=1}^{L-i} w_{i+k} w_k}{w_i}$. The inequality was evaluated for each valid $Q_i$ (where $|w_i| > 10^{-30}$ to avoid division-by-zero errors), yielding the effectiveness probability as the proportion of indices $i$ for which the inequality holds.

To ensure robustness, we performed a grid search over sample sizes $n \in \{200, 500, 1000, 5000\}$ and lag windows $L \in \{10, 20, 50, 100\}$, resulting in 16 configurations. Each configuration was tested with 100 independent experiments using distinct random seeds. As shown in the figure, across all 1600 experiments, the overall mean effectiveness probability was 0.9998 $\pm$ 0.0035, indicating that the inequality holds with approximately 99.98\% probability and low variability. These results provide strong empirical support for the method’s reliability on Lipschitz-smooth time series in finite-sample settings.

\begin{figure}[h]
  \centering
  \includegraphics[width=0.45\textwidth]{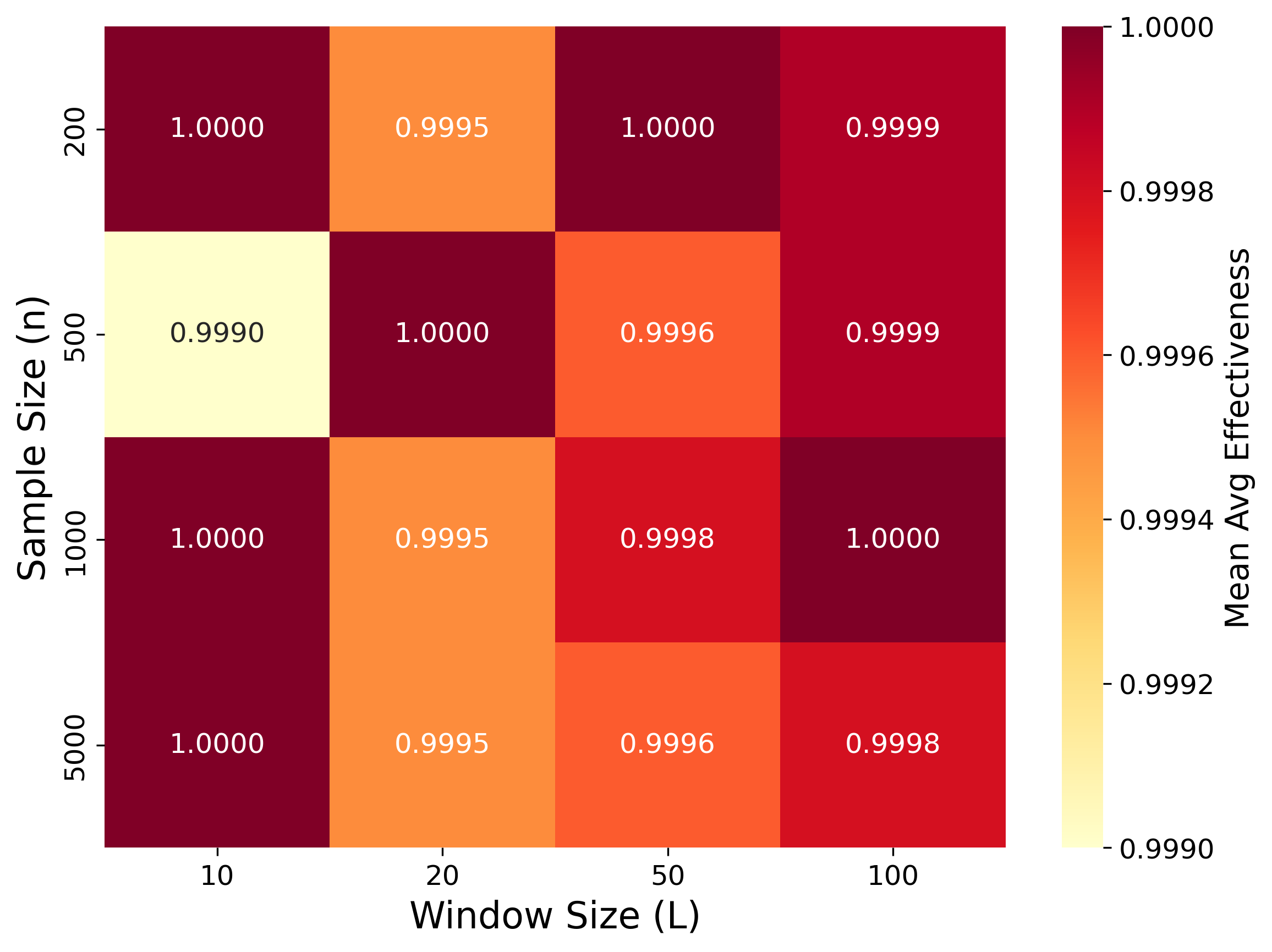}
  \caption{Heatmap of mean average effectiveness across sample and window sizes. Each cell represents the average effectiveness probability from 100 independent experiments, with values ranging from 0.9990 to 1.0000. The color gradient, from light yellow (lower effectiveness) to dark red (higher effectiveness), highlights the robustness of the inequality, with most configurations achieving probabilities near or at 1.0000, indicating near-certain satisfaction across the tested parameter space. This visual representation complements the numerical findings, reinforcing the method's reliability for Lipschitz-smooth time series under varying data conditions.}
  \label{fig:heatmap}
\end{figure}

\subsubsection{Supplement: Analytical Derivation of the Anomaly Second Moment}

In the context of anomaly detection, let the original time series random variable $X$ have mean $E[X] = \mu$ and variance $\operatorname{Var}[X] = \sigma^2$. Anomalies are introduced by injecting a bias $\delta$ at random positions, ensuring detectability under the 3-sigma rule. Specifically, the value at an anomaly point is $A = X + \delta$, where $\delta$ follows a truncated normal distribution $N(\mu_\delta = 4\sigma, \tau^2 = \sigma^2)$ with $\delta \geq 3\sigma$, and $X$ and $\delta$ are assumed independent. Our goal is to compute the second moment $E[A^2] = \operatorname{Var}[A] + [E[A]]^2$.

\subsubsection*{Mean of the Anomaly: $E[A]$}
Since $A = X + \delta$ and $X$ and $\delta$ are independent, the mean is:
\[
E[A] = E[X] + E[\delta] = \mu + E[\delta].
\]
For $\delta \sim N(\mu_\delta = 4\sigma, \tau^2 = \sigma^2)$ truncated at $\delta \geq 3\sigma$, the conditional expectation of a truncated normal distribution is:
\[
E[\delta \mid \delta \geq 3\sigma] = \mu_\delta + \tau \cdot \frac{\phi\left( \frac{a - \mu_\delta}{\tau} \right)}{1 - \Phi\left( \frac{a - \mu_\delta}{\tau} \right)},
\]
where $\phi(z) = \frac{1}{\sqrt{2\pi}} e^{-\frac{z^2}{2}}$ is the standard normal probability density function, $\Phi(z) = P(Z \leq z)$ is the cumulative distribution function, and the truncation point is $a = 3\sigma$. Let the standardized variable be:
\[
z = \frac{a - \mu_\delta}{\tau} = \frac{3\sigma - 4\sigma}{\sigma} = -1.
\]
Using standard normal tables, $\phi(-1) \approx 0.2419707$ and $\Phi(-1) \approx 0.1586553$, so $1 - \Phi(-1) \approx 0.8413447$. Thus:
\[
E[\delta \mid \delta \geq 3\sigma] = 4\sigma + \sigma \cdot \frac{0.2419707}{0.8413447} \approx 4.2877\sigma.
\]
Hence:
\[
E[A] = \mu + 4.2877\sigma.
\]

\subsubsection*{Variance of the Anomaly: $\operatorname{Var}[A]$}
Since $X$ and $\delta$ are independent, the variance is:
\[
\operatorname{Var}[A] = \operatorname{Var}[X] + \operatorname{Var}[\delta] = \sigma^2 + \operatorname{Var}[\delta].
\]
The variance of the truncated normal distribution is:

\[
\resizebox{0.96\linewidth}{!}{$\displaystyle
\operatorname{Var}[\delta \mid \delta \geq 3\sigma] = \tau^2 \left[ 1 + \frac{\frac{a - \mu_\delta}{\tau} \phi\left( \frac{a - \mu_\delta}{\tau} \right)}{1 - \Phi\left( \frac{a - \mu_\delta}{\tau} \right)} - \left( \frac{\phi\left( \frac{a - \mu_\delta}{\tau} \right)}{1 - \Phi\left( \frac{a - \mu_\delta}{\tau} \right)} \right)^2 \right].
$}
\]

Substituting $\tau = \sigma$, $a = 3\sigma$, $\mu_\delta = 4\sigma$, and $\frac{a - \mu_\delta}{\tau} = -1$, with $\phi(-1) \approx 0.2419707$ and $1 - \Phi(-1) \approx 0.8413447$, we compute:
\[
\frac{\phi(-1)}{1 - \Phi(-1)} \approx \frac{0.2419707}{0.8413447} \approx 0.2876821,
\]
\[
\frac{a - \mu_\delta}{\tau} \cdot \frac{\phi\left( \frac{a - \mu_\delta}{\tau} \right)}{1 - \Phi\left( \frac{a - \mu_\delta}{\tau} \right)} = (-1) \cdot 0.2876821 \approx -0.2876821,
\]
\[
\left( \frac{\phi(-1)}{1 - \Phi(-1)} \right)^2 \approx (0.2876821)^2 \approx 0.0827608.
\]
Thus:
\[
\operatorname{Var}[\delta] = \sigma^2 \left[ 1 - 0.2876821 - 0.0827608 \right] \approx 0.6296\sigma^2.
\]
Therefore:
\[
\operatorname{Var}[A] = \sigma^2 + 0.6296\sigma^2 \approx 1.6296\sigma^2.
\]

\subsubsection*{Second Moment: $E[A^2]$}
The second moment is given by:
\[
E[A^2] = \operatorname{Var}[A] + [E[A]]^2.
\]
Substituting $E[A] = \mu + 4.2877\sigma$ and $\operatorname{Var}[A] \approx 1.6296\sigma^2$, we obtain:
\[
E[A^2] = 1.6296\sigma^2 + (\mu + 4.2877\sigma)^2 = \mu^2 + 8.5754\mu\sigma + 20.0142\sigma^2.
\]
In simulations, we used the approximated coefficients (8.575 and 20.014), which are consistent with the analytical result within numerical rounding.

\subsection{Upper Bound Analysis of \texorpdfstring{$Z$}{Z} under the Sinusoidal Model}
We aim to derive an upper bound for the right-hand side of the key inequality:
\begin{equation*}
\mathbf{\sigma}_\Delta^2 + \mathbf{\mu}_\Delta^2 > \sigma^2 \left( \sum_{i=1}^{L} w_i^2 + 1 \right) + 2\sigma^2 \left[ \frac{\sum_{k=1}^{L-i} w_{i+k} w_k}{w_i} - 1 \right],
\end{equation*}

We define:
\begin{equation*}
Z = \sigma_e^2 + 2\sigma^2\left(\frac{\sum_{k=1}^{L-i}w_{i+k}w_{k}}{w_i} - 1\right).
\end{equation*}

While the numerical simulations provide robust empirical evidence that the inequality holds with high probability across a range of practical settings, offering confidence in the method's applicability to general Lipschitz-smooth time series, deriving a closed-form analytical guarantee remains challenging due to the data-dependent nature of the regression weights. To gain deeper theoretical insights and enable further tractable analysis of the upper bound on $Z$, we now consider a simplified yet representative data generation model. Specifically, we adopt a sinusoidal function to model the underlying time series, which captures periodic behaviors commonly observed in real-world signals while allowing explicit computation of the weights and bounds. This specialization facilitates the derivation of analytical expressions without loss of generality for the core principles, bridging the empirical findings to precise theoretical results.

\subsubsection*{Data Generation Model}

To simulate normal time series patterns, we substitute a sine function for the arbitrary underlying function $f(t)$ when constructing the standard training time series, defined as:
\[
x_t = \sin(t),
\]

which preserves the structure of the derivation and leads to the same inequality condition, while enabling tractable analysis.

The test set standard time series is constructed by superimposing Gaussian noise on the sine function:
\[
x_t = \sin(t) + \varepsilon_t, \quad \varepsilon_t \sim \mathcal{N}(0, \sigma^2).
\]
where $\varepsilon_t$ is Gaussian noise with mean $0$ and variance $\sigma^2$. To introduce anomalies, we add a fixed deviation $\Delta$ at a random time $k$, generating an anomalous data point as:
\[
x_k = \sin(k) + \varepsilon_k + \Delta.
\]

We begin by analyzing the upper bound of the variance term $Z$ defined as:

\begin{equation}
\label{Z}
Z = \sigma_e^2 + 2\sigma^2\left[\underbrace{\frac{\sum_{k=1}^{L-i} w_{i+k}w_k}{w_i}}_{\textstyle Q} - 1\right].
\end{equation}

where $\sigma_e^2$ represents the error variance and $Q$ is a correlation term between weight vectors.

\subsubsection{Upper Bound of $\sigma_e^2$}

From Appendix~\ref{Weights}, we have the expression for the error variance in Equation~(\ref{Z}):

\begin{equation*}
\sigma_e^2 = \sigma^2\left(\sum_{j=1}^{L}w_j^2 + 1\right).
\end{equation*}

The weight coefficients $w_j$ are given by the cosine weighting function:

\begin{equation*}
w_j = \frac{2}{L}\cos(j).
\end{equation*}

The squared weights therefore satisfy:

\begin{equation*}
w_j^2 = \frac{4}{L^2}\cos^2(j).
\end{equation*}

Since $\cos^2(j) \leq 1$ for all $j$, we can bound the sum of squared weights:

\begin{equation*}
\sum_{j=1}^{L}w_j^2 \leq L \cdot \frac{4}{L^2} = \frac{4}{L}.
\end{equation*}

Substituting this into the error variance expression yields:

\begin{equation*}
\sigma_e^2 \leq \sigma^2\left(\frac{4}{L} + 1\right).
\end{equation*}

This establishes $\sigma^2\left(\frac{4}{L} + 1\right)$ as an upper bound for $\sigma_e^2$.

\subsubsection{Upper Bound of $D$}

To proceed, we analyze the term $D$ in Equation~(\ref{Z}) more carefully,

\begin{equation*}
D = \frac{\sum_{k=1}^{L-i} w_{i+k}w_k}{w_i} = \frac{2}{L}\frac{\sum_{k=1}^{L-i} \cos(i+k)\cos(k)}{\cos(i)}.
\end{equation*}

Our goal is to find the maximum possible value $D_{\max}$ at a given confidence level $p$ (e.g., 95\%), such that $P(D \leq D_{\max}) \geq p$.

\subsubsection*{Step 1: Simplification Using Trigonometric Identities}

Let $S$ denote the summation in the numerator:

\begin{equation*}
S = \sum_{k=1}^{L-i} \cos(i+k)\cos(k).
\end{equation*}

Using the product-to-sum identity:

\begin{equation*}
\cos A \cos B = \frac{1}{2}[\cos(A+B) + \cos(A-B)].
\end{equation*}

We set $A = i+k$ and $B = k$ to obtain:

\begin{equation*}
\cos(i+k)\cos(k) = \frac{1}{2}[\cos(i+2k) + \cos(i)].
\end{equation*}

The summation then decomposes into two parts:

\begin{equation*}
S = \frac{1}{2}\sum_{k=1}^{L-i}\cos(i+2k) + \frac{1}{2}\cos(i)(L-i).
\end{equation*}

Substituting back into $D$:

\begin{equation*}
D = \frac{2}{L}\cdot\frac{S}{\cos(i)} = \frac{1}{L}\left[\frac{\sum_{k=1}^{L-i}\cos(i+2k)}{\cos(i)} + (L-i)\right].
\end{equation*}

The remaining summation can be evaluated using the trigonometric sum formula\cite{knapp2009sines}:

\begin{equation*}
\sum_{k=1}^{N}\cos(\theta + \alpha k) = \frac{\sin\left(\frac{N\alpha}{2}\right)\cos\left(\theta + \frac{(N+1)\alpha}{2}\right)}{\sin\left(\frac{\alpha}{2}\right)}.
\end{equation*}

With $\theta = i$ and $\alpha = 2$, we get:

\begin{equation*}
\sum_{k=1}^{L-i}\cos(i+2k) = \frac{\sin(L-i)\cos(L+1)}{\sin(1)}.
\end{equation*}

Thus, $D$ simplifies to:

\begin{equation*}
D = \frac{\sin(L-i)\cos(L+1)}{L\sin(1)\cos(i)} + \frac{L-i}{L}.
\end{equation*}

\subsection*{Step 2: Analysis of the Distribution of $\cos i$}

Since $i$ is an integer, the values of $\cos i$ are distributed within the interval $[-1, 1]$. To compute the statistical properties of $A$, we need to characterize the distribution pattern of $\cos i$.

By the Equidistribution Theorem, when $i$ is uniformly distributed across the integers, the expression $\cos i = \cos(i \mod 2\pi)$ implies that $i \mod 2\pi$ becomes asymptotically uniformly distributed in $[0, 2\pi)$ as $i$ ranges over large integer values. This allows us to approximate the distribution of $i \mod 2\pi$ as uniform over $[0, 2\pi)$. Consequently, the cumulative distribution function (CDF) of $\cos i$ can be derived as:

\begin{equation}\label{eq:cdf}
    P(\cos i \leq c) = 1 - \frac{1}{\pi} \arccos c, \quad c \in [-1, 1].
\end{equation}

The derivation of Equation~(\ref{eq:cdf}) follows from the symmetry of the cosine function. For any $c \in [-1, 1]$, the inequality $\cos \theta \leq c$ holds when $\theta$ lies in the union of intervals $[\arccos c, 2\pi - \arccos c]$. The probability measure of this set is given by the ratio of its length to $2\pi$:

\begin{equation*}\label{eq:interval_prob}
    P(\cos \theta \leq c) = \frac{(2\pi - \arccos c) - \arccos c}{2\pi} = 1 - \frac{1}{\pi} \arccos c.
\end{equation*}

In our problem formulation, the condition $D$ requires $\cos(i) > 0$ (as negative values would be meaningless in this context). This restriction allows us to focus on the positive half of the cosine distribution. By exploiting the symmetry of the cosine function about zero, we can equivalently analyze the distribution of $|\cos i|$, which simplifies our calculations. The probability that $|\cos i|$ exceeds a threshold $c$ is:

\begin{equation*}\label{eq:abs_cos_prob}
    P(|\cos i| \geq c) = 2 \cdot P(\cos i \geq c) = \frac{2}{\pi} \arccos c.
\end{equation*}

To establish a lower bound with confidence level $p$, we require:

\begin{equation*}\label{eq:confidence_condition}
    P(|\cos i| \geq c) \geq p \quad \Rightarrow \quad \frac{2}{\pi} \arccos c \geq p.
\end{equation*}

Solving for $c$ and noting that the arccosine function is monotonically decreasing, we obtain:

\begin{equation*}\label{eq:arccos_inequality}
    \arccos c \geq \frac{\pi}{2} p \quad \Rightarrow \quad c \leq \cos\left(\frac{\pi}{2} p\right).
\end{equation*}

Thus, the lower bound for $|\cos i|$ at confidence level $p$ is:

\begin{equation*}\label{eq:confidence_bound}
    c_p = \cos\left(\frac{\pi}{2} p\right).
\end{equation*}

For a 95\% confidence level ($p = 0.95$), we compute:

\begin{equation*}\label{eq:numerical_example}
    c_{0.95} = \cos\left(\frac{\pi}{2} \times 0.95\right) \approx 0.0785.
\end{equation*}

This result indicates that with 95\% confidence, $|\cos i|$ will be greater than or equal to approximately 0.0785. Only 5\% of cases may fall outside this range, which we consider exceptional.

\subsection*{Step 3: Estimating the Upper Bound of \texorpdfstring{$D$}{D}}

We begin with the following approximation of the term \( D \):

\begin{equation}
D \approx \frac{\sin(L - i) \cos(L + 1)}{\sin(1) \cdot L \cdot \cos(i)} + \frac{L - i}{L}.
\label{eq:D_approx}
\end{equation}

To estimate the upper bound of \( D \), we leverage the well-known trigonometric inequalities:
\[
|\cos(\theta)| \le 1, \quad |\sin(\theta)| \le 1.
\]
Thus, the numerator in the first term is bounded as:
\begin{equation}
\left|\sin(L - i) \cos(L + 1)\right| \le 1.
\label{eq:trig_bound}
\end{equation}

Next, consider the valid range of \( i \), which satisfies:
\[
1 \le i \le L - 1 \quad \Rightarrow \quad \frac{L - i}{L} < 1.
\]
Combining this with inequalities \eqref{eq:D_approx} and \eqref{eq:trig_bound}, we obtain:
\begin{equation*}
D \lesssim \frac{1}{\sin(1) \cdot L \cdot \cos(i)} + 1.
\label{eq:D_upper_loose}
\end{equation*}

To find the worst-case (i.e., maximal) upper bound for \( D \), we consider the scenario where \( \cos(i) \) attains its minimum value in absolute magnitude. For a given confidence level \( p \), we assume:
\[
|\cos(i)| \ge c_p,
\]
for some constant \( c_p \), leading to the refined upper bound:
\begin{equation*}
D \le \frac{1}{\sin(1) \cdot L \cdot c_p} + 1.
\label{eq:D_upper_cp}
\end{equation*}

Assuming that the cosine bound \( c_p \) is derived from quantiles of the standard normal distribution such that:
\[
c_p = \cos\left(\frac{\pi}{2}p\right),
\]
we arrive at:
\begin{equation*}
D \le \frac{1}{\sin(1) \cdot L \cdot \cos\left(\frac{\pi}{2}p\right)} + 1.
\label{eq:D_upper_final}
\end{equation*}

In the case where the confidence level \( p = 0.95 \), we substitute \( \sin(1) \approx 0.841 \), \( \cos\left(\frac{\pi}{2} \cdot 0.95\right) \approx 0.0785 \), yielding:
\begin{equation}
D \le \frac{1}{0.841 \cdot 0.0785 \cdot L} + 1 \approx \frac{1}{15.14 \cdot L} + 1.
\label{eq:D_numeric_bound}
\end{equation}

\subsection*{Final Upper Bound of \texorpdfstring{$Z$}{Z}}

Recall the expression of the error term \( Z \), which involves the estimated error variance \( \sigma_e^2 \), the noise variance \( \sigma^2 \), and a weighted cross-correlation component:

\begin{equation*}
Z = \sigma_e^2 + 2\sigma^2 [\underbrace{\frac{\sum_{k=1}^{L-i} w_{i+k} w_k}{w_i}}_{D}  -1 ].
\label{eq:Z_def}
\end{equation*}

We substitute the upper bounds of \( \sigma_e^2 \) and \( D \) derived previously. If the upper bound of \( \sigma_e^2 \) is given by:
\[
\sigma_e^2 \le \sigma^2 \left( \frac{4}{L} + 1 \right),
\]
and from Eq.~\eqref{eq:D_numeric_bound}, the upper bound of \( D - 1 \) is:
\[
D - 1 \le \frac{1}{15.14 \cdot L},
\]
then the upper bound of \( Z \) becomes:
\begin{equation*}
Z \le \sigma^2 \left( \frac{4}{L} + 1 \right) + 2\sigma^2 \cdot \left( \frac{1}{15.14 \cdot L} \right)
\label{eq:Z_bound_1}.
\end{equation*}

Combining the terms yields:
\begin{equation*}
Z \le \sigma^2 \left( \frac{4 + \frac{2}{15.14}}{L} + 1 \right) \approx \sigma^2 \left( \frac{4.132}{L} + 1 \right)
\label{eq:Z_bound_final}.
\end{equation*}

\subsection{Conclusion}

At 95\% confidence level, the dynamic replacement strategy will effectively reduce prediction error and improve detection performance when the second moment of anomaly deviation satisfies:

\begin{equation}
\mathbb{E}[\Delta^2] = \sigma_\Delta^2 + \mu_\Delta^2 > \left(\frac{4.132}{L} + 1\right)\sigma^2.
\end{equation}

This establishes a quantitative threshold for anomaly detection effectiveness based on window length $L$ and noise variance $\sigma^2$.

\subsection{Special Case: No Gaussian Noise in the Test Set}

\paragraph{Control Group (No Replacement of Anomalous Value)}  
Assume the input window contains an anomaly \( x_{t-i} = f(t - i) + \Delta \), then the predicted value is:
\[
\hat{x}_t = \sum_{j=1}^{L} w_j \sin(t - j) + b = f(t) + w_i \Delta
\]
where \( \sum_{j=1}^{L} w_j f(t - j) + b = f(t) \) is the normal prediction term and \( w_i \Delta \) is the contribution of the anomaly.

The prediction error is:
\[
e_t = \hat{x}_t - f(t) = w_i \Delta
\]

The mean squared error (MSE) is:
\[
\mathrm{MSE}_{\text{Control}} = (w_i \Delta)^2
\]

\paragraph{Experimental Group (Dynamic Replacement of Anomalous Value)}  
Replace the anomalous input \( x_{t-i} = f(t - i) + \Delta \) with the predicted value \( \hat{x}_{t-i} = f(t - i) \), so that the input window is free of anomalies. Then the predicted value becomes:
\[
\hat{x}_t^\prime = \sum_{j=1}^{L} w_j f(t - j) + b = f(t)
\]

The prediction error is:
\[
e_t^\prime = \hat{x}_t^\prime - f(t) = 0
\]

The MSE is:
\[
\mathrm{MSE}_{\text{Experimental}} = 0
\]

Since the test set contains no noise, the experimental group's MSE is strictly zero, while the control group’s MSE is \( (w_i \Delta)^2 \). Therefore:
\[
\mathrm{MSE}_{\text{Experimental}} = 0 < \mathrm{MSE}_{\text{Control}} = (w_i \Delta)^2
\]

This inequality strictly holds, indicating that the dynamic replacement strategy is effective in this special case.

\subsection{Dynamic Prediction Replacement Experiments}

This experiment aims to evaluate the effectiveness of the dynamic prediction replacement (DPR) strategy in handling time series anomalies.

\subsubsection*{Data Generation}

Two types of synthetic time series with anomalies are generated:

\begin{itemize}
  \item \textbf{Sequential Anomalies Dataset:} Based on a sine wave with added random noise. Several contiguous anomaly segments are inserted at random locations, each consisting of 6 to 16 consecutive points. Anomalies are generated by injecting large random perturbations (standard deviation = 0.8).
  
  \item \textbf{Point Anomalies Dataset:} Also based on a sine wave. Anomalous points are scattered randomly, making up 5\% of the total data. Anomalies are generated by adding large noise perturbations (standard deviation = 0.9).
\end{itemize}

Both datasets contain 1200 time steps, with a sliding window size of 40.

\subsubsection*{Model Architecture}

A simple single-layer fully connected network is used for prediction:
\[
f(X) = W \cdot X + b
\]
where $X$ is the input window of length 40, and $W$, $b$ denote the weight matrix and bias term. The model is trained using Mean Squared Error (MSE) loss and the Adam optimizer for 50 epochs. Training is conducted on noise-added but anomaly-free data to simulate realistic deployment scenarios.

\subsubsection*{Dynamic Prediction Replacement Algorithm}

The DPR algorithm operates as follows:

\begin{enumerate}
  \item For each time step $t$, predict the value at $t$ using observations from window $[t-w, t-1]$.
  \item Compute the squared error between the predicted and observed value.
  \item If the error exceeds a predefined threshold (set as the 95th percentile of the baseline error distribution), flag it as an anomaly.
  \item Replace the detected anomalous value with the prediction for use in subsequent forecasts.
\end{enumerate}

\subsubsection*{Experimental Results}

\begin{figure*}[h]
  \centering
  \includegraphics[width=\textwidth]{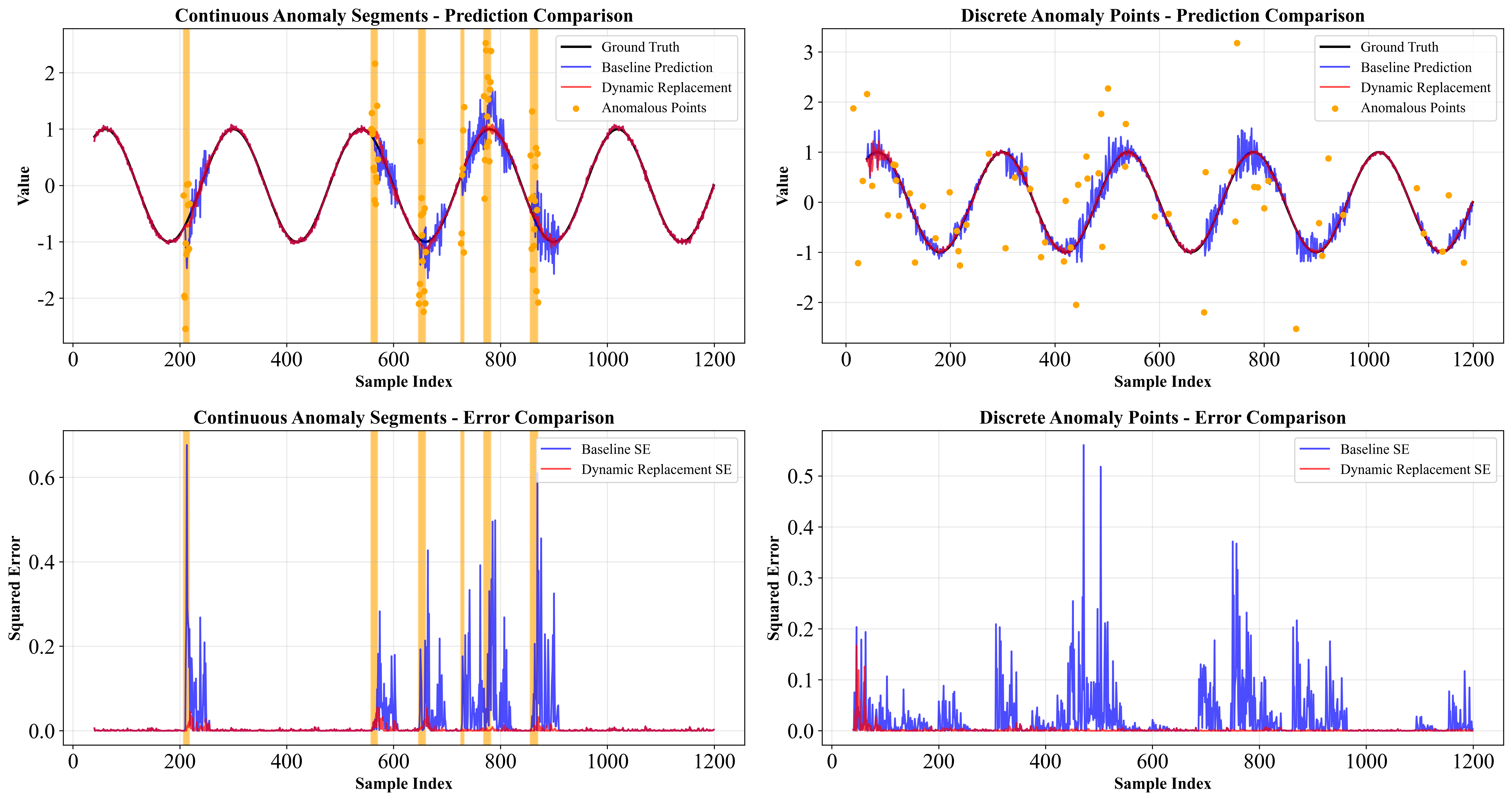}
  \caption{Comparison of prediction and squared error between the baseline and Dynamic Prediction Replacement methods under two scenarios: sequential anomaly segments (left) and scattered anomaly points (right). DPR consistently reduces the influence of anomalies on both prediction and error.}
  \label{fig:dpr_comparison}
\end{figure*}

We compare two groups:
\begin{itemize}
  \item \textbf{Baseline Group:} Forecasting directly on data with anomalies, without replacement.
  \item \textbf{DPR Group:} Forecasting after applying the dynamic prediction replacement strategy.
\end{itemize}
Figure~\ref{fig:dpr_comparison} provides a visual comparison of predictions and errors for both scenarios. It highlights how the DPR method effectively reduces anomaly-induced distortion in both the prediction curves and the squared error.

In both sequential and point anomaly scenarios, the DPR method consistently demonstrated substantial error reduction, highlighting its robustness across different anomaly types. As shown in Table~\ref{tab:dpr_results}, DPR reduced forecasting errors by 88.98\% in the presence of sequential anomalies, and by an even higher 92.58\% when facing scattered point anomalies. The greater improvement in the latter case may stem from the relative ease of identifying and isolating point anomalies, compared to sustained anomalous segments.

\begin{table}[h]
  \centering
  \caption{Forecasting Error (MSE) and Error Reduction of DPR under Different Anomaly Types}
  \label{tab:dpr_results}
  \begin{tabular}{llcc}
    \toprule
    Anomaly Type & Method   & MSE     & Error Reduction \\
    \midrule
    \multirow{2}{*}{Sequential} 
                 & Baseline & 0.0203  & -- \\
                 & DPR      & 0.0022  & 88.98\% \\
    \midrule
    \multirow{2}{*}{Point} 
                 & Baseline & 0.0215  & -- \\
                 & DPR      & 0.0016  & 92.58\% \\
    \bottomrule
  \end{tabular}
\end{table}

The experimental results demonstrate the strong capability of the DPR method in reducing the adverse effects of anomalies—both sequential and scattered—in time series data, with approximately 90\% error reduction in both scenarios.

\subsection{Proof of the Universality of the Dynamic Replacement Strategy in Nonlinear Models}
\label{Nonlinear}

Although the above theoretical analysis is based on linear models, this section validates the effectiveness of the dynamic replacement strategy in nonlinear models, specifically a fully connected neural network with ReLU activation. This further demonstrates the universality of the proposed method.

After introducing nonlinear activation functions, the propagation of prediction errors is affected by the nonlinearity. Therefore, the derivation must additionally account for the nonlinear transformation's influence on the prediction error. To this end, we consider the ReLU activation function:
\[
\phi(z) = \max(z, 0),
\]
and analyze the error propagation mechanism in nonlinear models, comparing it with the linear case to explore the applicability of the dynamic replacement strategy under more complex model structures.

\subsubsection*{1. Model Definition}

Consider a single-layer fully connected network with ReLU activation:
\[
\hat{x}_t = \phi\left(\sum_{j=1}^{L} w_j x_{t-j} + b\right), \quad \phi(z) = \max(z, 0).
\]
Assume the model has been trained on clean (normal) data, and the weights $\{w_j\}$ and bias $b$ have converged to optimal values such that for normal data:
\[
\phi\left(\sum_{j=1}^{L} w_j \sin(t-j) + b\right) \approx \sin(t).
\]

\subsubsection*{2. Effect of Anomalies on Prediction}

\paragraph{Control Group (Without Replacement).}  
Assume the input window contains an anomalous value at position $t-i$, such that:
\[
x_{t-i} = \sin(t-i) + \varepsilon_{t-i} + \Delta,
\]
where $\Delta$ represents the anomaly. Then the predicted output becomes:
\[
\hat{x}_t = \phi\left(\sum_{j=1}^{L} w_j \sin(t-j) + w_i \Delta + \sum_{j=1}^{L} w_j \varepsilon_{t-j} + b \right).
\]

Due to ReLU’s nonlinearity, two cases arise:
\begin{itemize}
    \item \textbf{Linear region:} If the expression inside $\phi(\cdot)$ is positive, i.e., $\text{normal linear term} + w_k \Delta > 0$, then the output is a linear combination, and the anomaly directly affects the output.
    \item \textbf{Truncation region:} If the expression is non-positive, i.e., $\text{normal linear term} + w_k \Delta \le 0$, then $\hat{x}_t = 0$, and the anomaly is completely suppressed.
\end{itemize}

\paragraph{Experimental Group (With Dynamic Replacement).}  
Replace the anomalous input $x_{t-i}$ with a historical prediction $\hat{x}_{t-i}$:
\[
x_{t-i}^\prime = \hat{x}_{t-i} = \phi\left(\sum_{j=1}^{L} w_j x_{t-i-j} + b\right).
\]
Since $\hat{x}_{t-i}$ has already been filtered through ReLU, the influence of the anomaly is suppressed in the input window.

\subsection*{3. Error Analysis}

\paragraph{Control Group MSE.}

\begin{itemize}
    \item \textbf{Case 1 (Linear region):} The prediction error is:
    \[
    e_t = \left(\sum_{j=1}^{L} w_j \varepsilon_{t-j} + w_i \Delta \right) - \varepsilon_t.
    \]
    The MSE contains a $\Delta^2$ term, similar to the linear model.

    \item \textbf{Case 2 (Truncation region):} The prediction is zero, so the error becomes:
    \[
    e_t = 0 - (\sin(t) + \varepsilon_t),
    \]
    and
    \[
    \mathrm{MSE} = \sin^2(t) + \sigma^2,
    \]
    which is significantly higher than in the normal case.
\end{itemize}

The overall MSE of the control group is a weighted average of the two cases. However, since large $\Delta$ values often push the model into the linear region, the MSE remains close to the linear case. If the model enters the truncation region, the MSE increases significantly beyond the linear model's prediction.

\paragraph{Experimental Group MSE.}

Since the replaced value $x_{t-i}^\prime$ has already been filtered by ReLU, and assuming historical prediction error is small ($\sigma_e^2 \ll \Delta^2$), we have:
\[
x_{t-i}^\prime \approx \sin(t-i) + \varepsilon_{t-i},
\]
leading to:
\[
\hat{x}_t \approx \phi\left(\sum_{j=1}^{L} w_j \sin(t-j) + \sum_{j=1}^{L} w_j \varepsilon_{t-j} + b\right),
\]
and thus the prediction error is close to that of the experimental group in the linear model:

\begin{equation}
\resizebox{0.86\linewidth}{!}{$\displaystyle
\mathrm{MSE}_{\text{exp}} = \sigma^2\left(1 + \displaystyle\sum_{j=1}^{L} w_j^2\right) + w_i^2 \sigma_e^2 + 2w_i \sigma^2 \left(\displaystyle\sum_{k=1}^{L-i} w_{i+k}w_{k} - w_i\right)
$}
\label{eq:nonlinear_final_mse}
\end{equation}

\subsubsection*{Key Conclusions}

\begin{enumerate}
    \item \textbf{ReLU's Suppression Effect.}  
    In nonlinear models with ReLU activation, anomalies may cause the model to switch between activation regions, altering the MSE formulation.
    \begin{itemize}
        \item \textit{Linear region:} When the anomaly drives the model into ReLU's linear regime, the MSE reduction of the experimental group over the control group is consistent with the linear model ($\Delta^2 \gg \sigma_e^2$).
        \item \textit{Truncation region:} When the anomaly pushes the model into the zero-output region of ReLU, the control group's prediction collapses to zero, significantly increasing the MSE. In contrast, the dynamic replacement strategy in the experimental group avoids this truncation, substantially lowering MSE.
    \end{itemize}

    \item \textbf{Comparison Between Nonlinear and Linear Models.}  
    \begin{itemize}
        \item \textit{When the linear region dominates:} If the model mostly operates in the linear region (e.g., due to reasonable weight design), the experimental group still outperforms the control group in MSE, consistent with linear models.
        \item \textit{Amplification under extreme anomalies:} Due to ReLU’s truncation effect, the control group’s MSE in nonlinear models increases even more under large anomalies. Meanwhile, the dynamic replacement strategy amplifies its advantage, showing even greater MSE reduction than in linear cases.
    \end{itemize}
\end{enumerate}

\textbf{Conclusion:} The nonlinear nature of ReLU does not diminish the effectiveness of the dynamic replacement strategy. On the contrary, in specific anomaly patterns, it enhances the advantage of the experimental group. Therefore, the strategy is applicable to a broader range of nonlinear model scenarios.

\subsection{ Proof That the Prediction Error Satisfies $E[e_t] = 0$ for All $t$}
\label{E[e_t] = 0}

\subsubsection*{Problem Restatement and Notation}
\textbf{Objective}: Prove that after dynamically replacing detected anomalies, the prediction error at each time point
\begin{equation*}
    e_t = \hat{x}_t - \left( \sin(t) + \varepsilon_t \right)
\end{equation*}
satisfies
\begin{equation*}
    \mathbb{E}[e_t] = 0 \quad \forall t.
\end{equation*}

\subsubsection*{Base Model and Unbiasedness}
Assume the model is trained to convergence on clean (anomaly-free) data. When the input window contains no anomalies, the model prediction satisfies:
\begin{equation*}
    \hat{x}_t = \sum_{j=1}^{L} w_j x_{t-j} + b,
\end{equation*}
where all weights $w_j$ and bias $b$ are optimized to be unbiased, such that
\begin{equation*}
    \mathbb{E}[\hat{x}_t] = \sin(t).
\end{equation*}
In the absence of anomalies, the true target value is:
\begin{equation}
    x_t = \sin(t) + \varepsilon_t, \quad \varepsilon_t \sim \mathcal{N}(0, \sigma^2).
\end{equation}
Thus, the prediction error is:
\begin{equation*}
    e_t = \hat{x}_t - (\sin(t) + \varepsilon_t),
\end{equation*}
and the expectation is:
\begin{equation*}
    \mathbb{E}[e_t] = \mathbb{E}[\hat{x}_t] - \sin(t) - \mathbb{E}[\varepsilon_t] = 0.
\end{equation*}

\subsubsection*{Mathematical Description of Dynamic Replacement}
Suppose there are $m$ anomalies in the input window, located at positions $i_1, i_2, \ldots, i_m$. When an anomaly is detected at $x_{t - i^*} = \sin(t - i^*) + \varepsilon_{t - i^*} + \Delta_{i^*}$, it is replaced by:
\begin{equation*}
    x_{t - i^*}' = \hat{x}_{t - i^*} = \sin(t - i^*) + \varepsilon_{t - i^*} + e_{t - i^*}.
\end{equation*}
Here, $i^* \in \{i_1, i_2, \ldots, i_m\}$ indicates the position of an anomaly within the input window. The updated input sequence becomes:
\begin{equation*}
    x_s' =
    \begin{cases}
        x_s, & s \neq t - i^* \\
        \hat{x}_{t - i^*}, & s = t - i^*
    \end{cases}.
\end{equation*}

\subsubsection*{Mathematical Induction Proof of Recursive Unbiasedness}

\paragraph{Step 1: Base Case (No Replacement in Window)}  
When the input window contains no anomalies, we have:
\begin{equation*}
    \mathbb{E}[e_u] = 0 \quad \forall u.
\end{equation*}

\paragraph{Step 2: Inductive Hypothesis}  
Assume that for all times $s \leq k$, the prediction errors satisfy:
\begin{equation*}
    \mathbb{E}[e_s] = 0 \quad \forall s \leq k.
\end{equation*}

\paragraph{Step 3: Inductive Step ($t = k+1$)}  
At time $t = k + 1$, the model makes a prediction based on the window $\{x_{k+1 - j}'\}_{j=1}^{L}$:
\begin{equation*}
    \hat{x}_{k+1} = \sum_{j=1}^{L} w_j x_{k+1 - j}' + b.
\end{equation*}
Each $x_{k+1 - j}'$ in the input window may be:
\begin{enumerate}
    \item A normal (unreplaced) value:
    \begin{equation*}
        x_{k+1-j}' = \sin(k+1 - j) + \varepsilon_{k+1 - j},
    \end{equation*}
    \item A replaced value:
    \begin{equation*}
        x_{k+1-j}' = \sin(k+1 - j) + \varepsilon_{k+1 - j} + e_{k+1 - j}.
    \end{equation*}
\end{enumerate}
By the inductive hypothesis:
\begin{equation*}
    \mathbb{E}[e_{k+1 - j}] = 0 \quad \forall j \geq 1.
\end{equation*}
Therefore, for any $x_{k+1 - j}'$, its expectation is:
\begin{equation*}
    \mathbb{E}[x_{k+1 - j}'] = \sin(k+1 - j),
\end{equation*}
since $\mathbb{E}[\varepsilon_{k+1 - j}] = 0$ and $\mathbb{E}[e_{k+1 - j}] = 0$.

Thus, the expected prediction is:

\[
\resizebox{0.96\linewidth}{!}{$\displaystyle
\mathbb{E}[\hat{x}_{k+1}] = \displaystyle\sum_{j=1}^{L} w_j \mathbb{E}[x_{k+1 - j}'] + b = \displaystyle\sum_{j=1}^{L} w_j \sin(k+1 - j) + b = \sin(k+1).
$}
\]

The prediction error is:
\begin{equation*}
    e_{k+1} = \hat{x}_{k+1} - \left( \sin(k+1) + \varepsilon_{k+1} \right),
\end{equation*}
and its expectation is:
\begin{equation*}
    \mathbb{E}[e_{k+1}] = \mathbb{E}[\hat{x}_{k+1}] - \sin(k+1) - \mathbb{E}[\varepsilon_{k+1}] = 0.
\end{equation*}

\paragraph{Step 4: Inductive Conclusion}  
By mathematical induction, combining the base case
\begin{equation*}
    \mathbb{E}[e_u] = 0 \quad \forall u,
\end{equation*}
with the inductive hypothesis and inductive step, we conclude:
\begin{equation*}
    \mathbb{E}[e_t] = 0 \quad \forall t.
\end{equation*}

\subsection{Analytical Derivation of the Optimal Weights \texorpdfstring{$\boldsymbol{w}$}{w}}
\label{Weights}

\subsubsection{Problem Setup and Notation}
We consider a simple single-layer fully connected neural network for predicting a sine function based on past inputs. The setup is as follows:

\begin{itemize}
    \item Input window: 
    \begin{equation*}
        \boldsymbol{x}_t = \left[\sin(t-1), \sin(t-2), \ldots, \sin(t-L)\right].
    \end{equation*}
    
    \item Output target:
    \begin{equation*}
        x_t = \sin(t).
    \end{equation*}
    
    \item Model (no bias term, since $\mathbb{E}[x_t] = 0$):
    \begin{equation*}
        x_{\text{pred}} = \sum_{i=1}^{L} w_i \sin(t-i).
    \end{equation*}
    
    \item Objective: minimize the expected mean squared error:
    \begin{equation*}
        \mathcal{L}(\boldsymbol{w}) = \mathbb{E}\left[\left(\sum_{i=1}^{L} w_i \sin(t-i) - \sin(t) \right)^2\right].
    \end{equation*}
\end{itemize}

Assume that $t \sim \mathcal{U}[0, 2\pi)$, i.e., $t$ is uniformly distributed over one period.

\subsubsection{Orthogonality Conditions}
Since the model is trained using the gradient descent strategy, the partial derivative of the loss function with respect to each weight $w_j$ can be considered zero when the weights reach a local optimum.

\begin{equation*}
    \frac{\partial \mathcal{L}}{\partial w_j} = 0,\quad \forall j = 1,2,\ldots,L.
\end{equation*}

We expand the loss:

\[
\resizebox{0.96\linewidth}{!}{$\displaystyle
\mathcal{L}(\boldsymbol{w}) = \mathbb{E}\left[\left(\displaystyle\sum_{i=1}^{L} w_i \sin(t-i)\right)^2\right] - 2\mathbb{E}\left[\sin(t)\displaystyle\sum_{i=1}^{L} w_i \sin(t-i)\right] + \mathbb{E}[\sin^2(t)].
$}
\]

Taking the derivative w.r.t. $w_j$:

\begin{equation*}
\begin{aligned}
\frac{\partial \mathcal{L}}{\partial w_j}
&= 2\mathbb{E}\left[
    \left(\sum_{i=1}^{L} w_i \sin(t-i)\right)\sin(t-j)
\right] \\
&\quad - 2\mathbb{E}[\sin(t)\sin(t-j)] = 0 .
\end{aligned}
\end{equation*}

Rewriting:
\begin{equation*}
    \mathbb{E}\left[\left(\sum_{i=1}^{L} w_i \sin(t-i) - \sin(t)\right)\sin(t-j)\right] = 0,\quad \forall j.
\end{equation*}

This yields a system of linear equations:
\begin{equation}
    \sum_{i=1}^{L} w_i \mathbb{E}[\sin(t-i)\sin(t-j)] = \mathbb{E}[\sin(t)\sin(t-j)],\quad \forall j. \label{eq:linear_system}
\end{equation}

\subsubsection{Simplifying the Expectations}
We now compute the expectations in Equations~\eqref{eq:linear_system}. Since $t \sim \mathcal{U}[0,2\pi)$, we have:
\begin{equation*}
    \mathbb{E}[\sin(t-i)\sin(t-j)] = \frac{1}{2\pi} \int_{0}^{2\pi} \sin(t-i)\sin(t-j)\,dt.
\end{equation*}

Using the trigonometric identity:
\begin{equation*}
    \sin A \sin B = \frac{1}{2}\left[\cos(A-B) - \cos(A+B)\right].
\end{equation*}

Apply it to $\sin(t-i)\sin(t-j)$:
\begin{equation*}
    \sin(t-i)\sin(t-j) = \frac{1}{2}\left[\cos(j-i) - \cos(2t - (i + j))\right].
\end{equation*}

Then:

\begin{align*}
\mathbb{E}[\sin(t-i)\sin(t-j)]
&= \frac{1}{4\pi}
\Bigl[
    2\pi \cos(j-i)
\Bigr. \\
&\quad\Bigl.
    + \underbrace{
        \int_{0}^{2\pi}
        -\cos\!\bigl(2t-(i+j)\bigr)\,dt
    }_{=0}
\Bigr] \\
&= \frac{1}{2} \cos(j - i).
\end{align*}

Similarly:
\begin{equation}
    \mathbb{E}[\sin(t)\sin(t-j)] = \frac{1}{2} \cos(j). \label{eq:rhs_expect}
\end{equation}

Substituting  Equations~\eqref{eq:linear_system} and \eqref{eq:rhs_expect}, we obtain:
\begin{equation}
    \sum_{i=1}^{L} w_i \cos(i-j) = \cos(j),\quad \forall j = 1,2,\ldots,L. \label{eq:simplified_system}
\end{equation}

\subsubsection{Solving by Hypothesis}
We hypothesize a solution of the form:
\begin{equation*}
    w_i = k \cos(i).
\end{equation*}

Substitute into Equation~\eqref{eq:simplified_system}:
\begin{equation*}
    \sum_{i=1}^{L} k \cos(i) \cos(j - i) = k \sum_{i=1}^{L} \cos(i) \cos(j - i).
\end{equation*}

Using identity:
\begin{equation*}
    \cos(a-b)\cos(b) = \frac{1}{2}[\cos(a) + \cos(a - 2b)].
\end{equation*}

We obtain:
\begin{align*}
    k \sum_{i=1}^{L} \cos(i)\cos(j - i) &= \frac{k}{2} \sum_{i=1}^{L} \left[ \cos(j) + \cos(j - 2i) \right] \\
    &= \frac{kL}{2} \cos(j) + \frac{k}{2} \sum_{i=1}^{L} \cos(j - 2i).
\end{align*}

If $L$ is large and $\cos(j - 2i)$ is approximately uniformly distributed, the second term averages to 0:
\begin{equation*}
    \Rightarrow \frac{kL}{2} \cos(j) \approx \cos(j) \quad \Rightarrow \quad k = \frac{2}{L}.
\end{equation*}

Hence, the optimal weights are:
\begin{equation*}
    w_i = \frac{2}{L} \cos(i).
\end{equation*}

Note: If the input vector is reindexed as $\left[\sin(t - L), \ldots, \sin(t - 1)\right]$ corresponding to weights $\left[w_0, w_1, \ldots, w_{L-1}\right]$, then:
\begin{equation*}
    w_x = \frac{2}{L} \cos(x - L).
\end{equation*}

\subsubsection{Empirical Validation}

\subsubsection*{Experimental Setup}
This experiment investigates the empirical weight patterns learned by a neural network trained on pure sine signals. Specifically:

\begin{itemize}
    \item Generate sine function data as time series.
    \item Use a single fully connected layer (linear layer) neural network.
    \item Use sliding window input with window 
    
    sizes $L \in \{40, 45, 50, 55, 60, 65\}$.
    \item Run 500 independent training trials with random initializations.
    \item Analyze the mean and distribution of learned weights.
\end{itemize}

\subsubsection*{Research Objectives}
\begin{itemize}
    \item Examine whether the network consistently learns a similar weight pattern.
    \item Compare the learned weights with the theoretically optimal solution $w_x = \frac{2}{L} \cos(x - L)$.
\end{itemize}

\subsubsection*{Experimental Conclusion}
\begin{figure*}[h]
  \centering
  \includegraphics[width=0.8\textwidth]{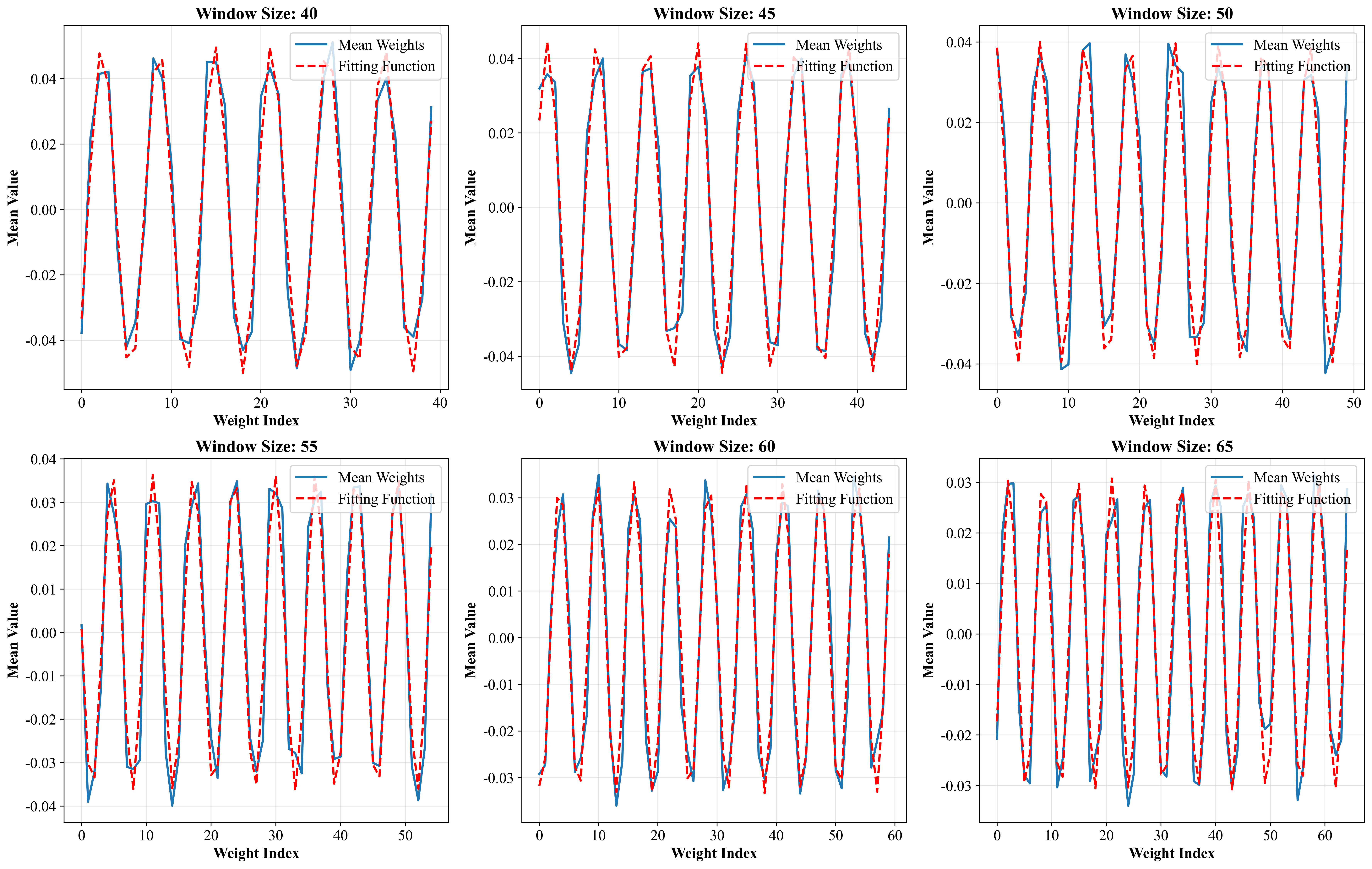}
  \caption{Weight distribution patterns across different window sizes (L = 40, 45, 50, 55, 60, 65) after training a linear model on sinusoidal data. Each subplot displays the mean weights (blue solid line) from 500 independent training runs and a theoretical fitting curve 2/L·cos(x-L) (red dashed line). The remarkable alignment between empirical weight distributions and theoretical predictions demonstrates that the learned representations consistently converge to optimal sinusoidal predictors regardless of the window size. This supports our hypothesis that linear predictors implicitly encode trigonometric representations when trained on time-series with cyclic patterns.}
  \label{fig:Weight distribution}
\end{figure*}

Across multiple training runs, the learned weights converge to a highly consistent pattern. The mean curve of the weights aligns closely with the theoretically optimal cosine function $w_x = \frac{2}{L} \cos(x - L)$, confirming the analytical derivation. The following plot~\ref{fig:Weight distribution} illustrates the results: the blue line is the empirical mean, while the red dashed line is the theoretical cosine shape.

\subsection{Theoretical Limitations and Future Directions}
\label{limitations}
\textbf{Theoretical Limitations:} Although this paper provides a comprehensive empirical evaluation of the dynamic replacement strategy, its theoretical analysis relies on several simplifying assumptions. In particular, the current proof assumes that the observation noise is independently and identically distributed (i.i.d.) and that each input window contains at most a single outlier. However, in practical scenarios, noise may exhibit autocorrelation or heteroscedasticity, and outliers may appear in clusters. Under such non-ideal conditions, the present error analysis may become biased, thereby affecting the accuracy of performance assessment for the proposed strategy. Consequently, the current theoretical results may not generalize well to situations involving clustered anomalies or non-i.i.d. noise, which limits our understanding of the method's behavior in more diverse settings.

\textbf{Future work:} We plan to extend our analysis to scenarios where multiple outliers or clustered anomalies appear within the input window. This direction is expected to provide a more comprehensive theoretical foundation for evaluating the robustness and applicability of the strategy in real-world environments. Due to the complexity of modeling non-i.i.d. noise, we leave its exploration to future work depending on application-specific demands.

\section{Proof of Complexity Reduction in the SN Module}
\label{appendix:math2}
\subsection{Empirical Validation of PELT Complexity}

To empirically validate the theoretical time complexity of the PELT algorithm, we conducted experiments by varying the input sequence length $n$ and recording the elapsed runtime. The measured data were then fitted against several candidate complexity models, namely $O(n)$, $O(n \log n)$, $O(n^2)$, and $O(\log n)$. The fitting quality was evaluated using the coefficient of determination ($R^2$).

For each input size $n$, we executed the standard PELT algorithm and measured the elapsed time in seconds. The sequence length was varied from 100 to 40,000. The observed runtimes are reported in Table~\ref{tab:runtime}.

\begin{table}[h!]
\centering
\caption{Runtime of PELT under Different Input Sizes.}
\label{tab:runtime}
\begin{tabular}{c c}
\toprule
$n$ & Elapsed Time (s) \\
\midrule
100 & 0.0104 \\
500 & 0.1938 \\
1000 & 0.6426 \\
2000 & 1.9772 \\
4000 & 4.7989 \\
8000 & 12.775 \\
12000 & 23.5916 \\
16000 & 42.1717 \\
20000 & 63.5235 \\
24000 & 81.3433 \\
40000 & 196.9832 \\
\bottomrule
\end{tabular}
\end{table}

\textbf{Model Fitting.} The recorded data were fitted to multiple complexity models. Table~\ref{tab:fit} reports the $R^2$ scores for each candidate model. The quadratic model $O(n^2)$ achieves the best fit with $R^2 = 0.9992$, significantly outperforming the alternatives.

\begin{table}[h!]
\centering
\caption{Goodness-of-fit of Different Complexity Models.}
\label{tab:fit}
\begin{tabular}{c c}
\toprule
Complexity Model & $R^2$ Score \\
\midrule
$O(n^2)$ & 0.999206 \\
$O(n \log n)$ & 0.956115 \\
$O(n)$ & 0.936277 \\
$O(\log n)$ & 0.425482 \\
\bottomrule
\end{tabular}
\end{table}

The empirical results strongly corroborate the theoretical analysis: the runtime of the PELT algorithm scales quadratically with input size $n$. The $O(n^2)$ model yields an almost perfect fit ($R^2 = 0.9992$), confirming that PELT exhibits quadratic time complexity in practice.

\subsection{Problem Definition}

Given a time series of length $n$, the task is to detect changepoints within the sequence. We compare the computational complexity of two approaches:

\begin{enumerate}
    \item \textbf{Direct PELT Method:} The standard PELT algorithm with time complexity $O\!\left(n^2\right)$.
    \item \textbf{Two-Stage Method:}
    \begin{itemize}
        \item \textit{Coarse Detection Stage:} Apply PELT with a jump parameter $\text{jump}=\lfloor0.001n\rfloor$ to reduce computational cost.
        \item \textit{Refined Detection Stage:} Around each coarse changepoint, perform local detection on a subsequence of size $n_{\mathrm{local}}$ using a window-based segmentation method. The time complexity is $O\!\left(w\cdot n_{\mathrm{local}}\right)$, where $w$ denotes the window size parameter.
    \end{itemize}
\end{enumerate}

The goal is to derive and compare the time complexities of these two approaches.  

\subsection{Direct PELT Method}

The PELT algorithm detects changepoints via dynamic programming. Its standard time complexity is
\[
T_{\mathrm{direct}} = O\!\left(n^2\right),
\]
which grows quadratically with the sequence length $n$.

\subsection{Two-Stage Method}

\subsubsection*{Coarse Detection Stage}

Using PELT with a jump parameter $\mathrm{jump}=\epsilon n$, where $\epsilon=0.001$, reduces computational cost. Specifically, the complexity decreases from $O\!\left(n^2\right)$ to $O\!\left(\tfrac{n^2}{\mathrm{jump}}\right)$.  

Substituting $\mathrm{jump}=0.001n$ yields:
\[
T_{\mathrm{coarse}} = O\!\left(\tfrac{n^2}{0.001n}\right) = O\!\left(1000n\right) = O\!\left(n\right).
\]
Thus, the coarse detection stage achieves linear time complexity.

\subsubsection*{Refined Detection Stage}

Suppose the coarse stage identifies $K$ changepoints $\tau_1,\tau_2,\ldots,\tau_K$.  
For each $\tau_i$, a local refinement is performed in the neighborhood $\left[\tau_i-S,\tau_i+S\right]$, where $S$ is the local window radius (chosen as a fixed value much smaller than $n$).  

The number of points in each neighborhood is $n_{\mathrm{local}}=2S$, leading to a total refined sample size:
\[
W = \sum_{i=1}^{K} n_{\mathrm{local}} = 2KS.
\]
(assuming non-overlapping neighborhoods, or equivalently $K\ll n$ so that $W\approx 2KS$).  

The window-based segmentation method has complexity $O\!\left(w\cdot n_{\mathrm{local}}\right)$ per neighborhood. Hence, the total refined detection cost is
\[
T_{\mathrm{fine}} = O\!\left(\sum_{i=1}^K w\cdot n_{\mathrm{local}}\right) = O\!\left(w\cdot W\right).
\]

Since $W=2KS$, and typically $K\ll n$, $S\ll n$, and $w\ll n$, we have
\[
T_{\mathrm{fine}} = O\!\left(wKS\right).
\]
If $K$, $S$, and $w$ are constants or grow much slower than $n$, then $T_{\mathrm{fine}} = O(1)$.

\subsubsection{Total Complexity of the Two-Stage Method}

The overall cost is
\[
T_{\mathrm{proposed}} = T_{\mathrm{coarse}} + T_{\mathrm{fine}} = O\!\left(n\right) + O\!\left(wW\right).
\]

Since $W\ll n$ and $w\ll n$, the second term is dominated by the linear term, leading to
\[
T_{\mathrm{proposed}} = O\!\left(n\right).
\]

\subsection{Complexity Comparison}

In summary, the direct PELT method scales quadratically as $O\!\left(n^2\right)$, whereas the proposed two-stage method achieves linear complexity $O\!\left(n\right)$. This represents an improvement by a factor of $O(n)$.

\section{Related works}
\label{appendix: related Work}

\subsection{Time Series Anomaly Detection Methods}
To tackle the problem of \emph{unsupervised time series anomaly detection}, a variety of techniques have been proposed, including \emph{forecasting-based methods} \cite{GTA,zhao2020multivariate[6],zhang2022cat[7],deng2021graph[8]}, \emph{reconstruction-based methods} \cite{tuli2022tranad15,zhang2021unsupervised16,xu2021anomaly17,audibert2020usad18}, \emph{density estimation} approaches \cite{DAGMM,dai2022graph20}, and \emph{clustering-based methods} \cite{xu2024calibrated13,ruff2018deep21}.

\textbf{Forecasting-based Methods.} Forecasting-based anomaly detection is one of the most extensively studied directions, where the core challenge lies in extracting informative features from input sequences. To enhance the modeling capacity, prior works have incorporated mechanisms such as \emph{contrastive learning} \cite{yue2022ts2vec22}, \emph{2D convolutions} \cite{wu2022timesnet23} to improve the representation of multivariate sequences. In addition to feature extraction, some approaches introduce auxiliary mechanisms to improve detection performance. For instance, \textsc{CAT} \cite{zhang2022cat[7]} integrates \emph{one-class classification loss} \cite{guo2021logbert24,wang2021multi25} into the forecasting objective; \textsc{MTAD-GAT} \cite{zhao2020multivariate[6]} trains two networks jointly for forecasting and reconstruction; \textsc{GDN} \cite{GDN} transforms prediction errors into normalized graph-structured deviation scores; and \textsc{LSTM-NDT} \cite{hundman2018detecting11} proposes a dynamic thresholding method based on exponential smoothing. While these methods incorporate various enhancements beyond forecasting, their primary focus remains on the design of forecasting models, with other components playing a supportive role. In contrast, this work aims to propose a \emph{more general forecasting framework}, rather than improving a specific model.

\textbf{Density Estimation Methods.} These methods assume that anomalies lie in low-probability regions and thus exhibit low data density. Early methods such as \textsc{LOF} \cite{breunig2000lof26} and \textsc{COF} \cite{tang2002enhancing27} estimate sample density based on the $k$-nearest neighbors. \textsc{DAGMM} \cite{DAGMM} combines reconstruction errors from autoencoders with Gaussian Mixture Models (GMMs) to jointly model low-dimensional embeddings and reconstruction loss. More recently, \textsc{GANF} \cite{dai2022graph20} utilizes Bayesian networks with \emph{normalizing flows} for density estimation, learning flow parameters to improve estimation accuracy.

\textbf{Clustering-based Methods.} These methods assume that normal data points cluster densely, while those far from the center are likely anomalies. Typical approaches include \textsc{SVDD} \cite{ruff_DeepOneclassClassification_2018} and its deep variant \textsc{Deep SVDD} \cite{ruff2018deep21}. \textsc{THOC} \cite{shen2020timeseries} extends this idea by introducing multiple latent spaces and computing weighted distances to all centers as anomaly scores. \textsc{CPOD} \cite{tran_RealtimeDistancebasedOutlier_2020} propose enhancements from the perspectives of efficiency and streaming data processing, respectively. \textsc{COUTA} \cite{xu2024calibrated13} generates pseudo-anomalies via data augmentation to guide the model in learning decision boundaries for anomalies.

\textbf{Reconstruction-based Methods.} These approaches train models to reconstruct the original time series, under the assumption that anomalies are harder to reconstruct and thus can be identified. To prevent models from simply learning identity mappings, various techniques have been introduced to enhance anomaly discriminability. Most existing methods are based on generative models such as \emph{Variational Autoencoders (VAEs)} \cite{kingma2013auto32} and \emph{Generative Adversarial Networks (GANs)} \cite{goodfellow2014generative33}. \textsc{LSTM-VAE} \cite{park_MultimodalAnomalyDetector_2018} is a representative method that combines sequential modeling with the VAE framework. Omni-Anomaly \cite{shi_RobustAnomalyDetection_2023} and InterFusion~\cite{li_MultivariateTimeSeries_2021} further integrate techniques such as normalizing flows, hierarchical structures, and bidirectional temporal modeling to improve detection performance. GAN-based methods often adopt adversarial training strategies, with implementations ranging from multi-objective min-max optimization to more complex variants \cite{tuli2022tranad15,xu2021anomaly17,audibert2020usad18,li_MADGANMultivariateAnomaly_2019,geiger_TadganTimeSeries_2020,bashar_TAnoGANTimeSeries_2020}.

\textbf{Model Selection and Meta-Learning Approaches.}
Beyond designing new detection models, recent research has begun to explore \emph{model selection frameworks} that automatically choose the most suitable anomaly detection algorithm for a given time series. 
For example, \textsc{KDSelector}~\cite{liang2025kdselector} proposes a \emph{knowledge-enhanced and data-efficient neural framework} for time series anomaly detection model selection. 
Instead of detecting anomalies directly, it learns a neural \emph{selector} to predict which TSAD model should be applied to each input series, integrating three plug-and-play modules: performance-informed soft labeling, meta-knowledge integration via large language models, and pruning-based acceleration for efficient training. 
This line of work focuses on \emph{meta-level optimization} of anomaly detection systems, aiming to improve overall detection accuracy and efficiency by learning how to select or combine models adaptively, rather than refining a specific detection model.

\subsection{Time Series Forecasting Methods}
Time series forecasting models can be broadly categorized based on the neural network architecture they employ, including:  
(1) \emph{Transformer-based models} \cite{wu2022timesnet23,wang_GraphformerAdaptiveGraph_2024,huang_FLNetMultiscaleCrossdecomposition_2024},  
(2) \emph{Multi-Layer Perceptrons (MLPs)} \cite{zeng_AreTransformersEffective_2022,challu_NHITSNeuralHierarchical_2023,zhou2023one47} ,  
(3) \emph{Recurrent Neural Networks (RNNs)} \cite{salinas_DeepARProbabilisticForecasting_2020,lai_ModelingLongShortTerm_2018},  
(4) \emph{Convolutional Neural Networks (CNNs)} \cite{luo2024moderntcn50,liu2022scinet51}, and  
(5) \emph{Graph Neural Networks (GNNs)} \cite{zhou_GraphattentionBasedSpatialtemporal_2023,liu2022multivariate53}.It is important to note that this categorization is not exhaustive. As these directions are beyond the scope of this work, we do not elaborate on them here.

In our experiments, we further demonstrate that \textsc{DRPAD} can be seamlessly integrated into all of the above forecasting models, effectively transforming them into anomaly detection methods.

\subsection{Change Point Detection Methods}

\emph{Change Point Detection (CPD)} aims to identify positions in a time series where statistical properties—such as mean, variance, or distribution—undergo significant changes. CPD has found wide applications in fields such as finance, industrial monitoring, and anomaly detection. Existing approaches can be broadly categorized into \emph{supervised} and \emph{unsupervised} methods.

\textbf{Supervised methods} typically formulate CPD as a classification task, training classifiers based on labeled data. Depending on the problem formulation, these methods can be further divided into multi-class classifiers (e.g., decision trees~\cite{DecisionTree}, $k$-nearest neighbors~\cite{nearest_neighbor}, Hidden Markov Models (HMM)~\cite{maerkefu}) and binary classifiers (e.g., SVM~\cite{SVM,logistic_regression}, Naïve Bayes~\cite{logistic_regression}, logistic regression~\cite{logistic_regression}). Although supervised methods generally perform well when high-quality labeled data are available, their applicability is limited due to the scarcity of such data in real-world scenarios.

In contrast, \textbf{unsupervised methods} do not rely on labeled data, making them more generalizable in practice. Based on different modeling strategies, mainstream unsupervised CPD approaches can be grouped into the following categories:  
(1) \emph{Likelihood-ratio-based methods}, which detect change points by computing the difference or ratio of probability densities before and after a segment (e.g., \textsc{KLIEP}~\cite{cpd:uLSIF_and_KLIEP_and_SI}, \textsc{uLSIF}~\cite{cpd:uLSIF_and_KLIEP_and_SI});  
(2) \emph{Subspace modeling methods} (e.g., \textsc{SI}~\cite{cpd:uLSIF_and_KLIEP_and_SI}, \textsc{PELT}~\cite{killick2012optimal}), which analyze structural variations in the embedded space of the time series;  
(3) \emph{Probabilistic modeling methods} (e.g., Gaussian Processes~\cite{cpd:2010gaussian}), which estimate changes from a generative modeling perspective;  
(4) Other methods based on kernel techniques, graph-based structures, or clustering under sliding windows.

These methods exhibit different strengths and are suited for varying data characteristics and application scenarios.

In this study, we adopt a strategy that combines both global and local features:  
We first perform coarse-grained detection using the \textsc{PELT}~\cite{killick2012optimal} (Pruned Exact Linear Time) algorithm. \textsc{PELT} is an unsupervised subspace modeling method that minimizes a weighted cost function, allowing linear-time detection while preserving optimality. This makes it suitable for large-scale time series.  
To further improve precision, we introduce a local refinement strategy based on a sliding window~\cite{ruptures}, which scans the candidate change point regions at a finer granularity. This hybrid mechanism significantly enhances the robustness and accuracy of segmentation, providing high-quality structural support for subsequent \emph{segment-based normalization}.

\subsection{Comparison with Related Work}

The \textsc{AFMF} framework~\cite{afmf} introduces a technique called \emph{Local Instance Normalization (LIN)} with a similar goal to our proposed \emph{Segment-wise Normalization (SN)}: both aim to mitigate the effect of varying data scales during anomaly detection. LIN independently normalizes data within each fixed-length input window, reducing the influence of amplitude shifts on detection performance.

When the data distributions across adjacent windows differ significantly—for instance, if the previous window contains large-magnitude values while the next has small-scale fluctuations—LIN effectively balances the scale across windows, thereby improving the overall Mean Squared Error (MSE) performance. This helps prevent small-amplitude anomalies from being undetected due to diminished MSE values in such regions.

However, LIN has limitations in another common scenario. As illustrated in Figure~1, when large-valued points dominate the early portion of the input window, the normalization scale is skewed, causing subsequent small-scale anomalies to be masked, with reduced MSE and thus harder to detect.

To address this issue, our proposed \textsc{SN} method employs \emph{change point detection} to adaptively segment the sequence. Normalization is then performed \emph{within each segment}, preserving local scale variations. This segment-aware normalization effectively alleviates the problem of large values "overshadowing" small anomalies, leading to improved robustness and precision in anomaly detection.

Moreover, the \textsc{AFMF} framework introduces a mechanism called \emph{Progressive Adjacent Masking (PAM)} that works in conjunction with LIN to further enhance anomaly detection performance. The normalization in LIN adjusts the data toward a zero-centered distribution, laying the foundation for PAM's zero-masking operation. The core idea of PAM is to observe how masking affects prediction error, helping distinguish between false positives caused by nearby anomalies and true anomalies.

Specifically, when anomalies are surrounded by adjacent anomalous points, masking these neighboring values reduces prediction errors significantly. Conversely, masking normal data introduces noise and increases the prediction error. PAM leverages this behavior by comparing the prediction errors before and after masking to better separate true anomalies from false positives.

Despite its conceptual validity, PAM's rigid zero-masking strategy risks distorting the input, especially in smoothly varying sequences. Such abrupt changes may disrupt the continuity and introduce unnatural patterns that did not appear during training, making it harder for models to generalize and potentially causing misclassifications.

To resolve this, we propose a novel \emph{Dynamic Prediction Replacement} mechanism: when an anomaly is detected, it is directly replaced by the model's predicted value, which is then used as input for subsequent steps. This smooth substitution suppresses the propagation of anomalous information, maintaining continuity and stability in the input sequence. Particularly in scenarios with consecutive anomalies or frequent distribution shifts, the replacement mechanism allows real-time window updates and enhances the adaptability of the detection process.

\section{Detailed description and sources of datasets}
\label{appendix:benchmark}

The following provides a detailed introduction to the nine real-world time series anomaly detection benchmarks, with numerical details summarized in Table~\ref{tab:benchmark_details}. The processing methods for all datasets are consistent with AFMF~\cite{afmf}.

\textbf{SMD} (Server Machine Dataset)~\cite{SMD} is a one-minute-level dataset consisting of 38 dimensions, collected from a large Internet company over a period of five weeks.

\textbf{PSM} (Pooled Server Metrics)~\cite{PSM} contains 25 dimensions and is collected from internal nodes of multiple application servers at eBay.

\textbf{MSL} (Mars Science Laboratory Rover) and \textbf{SMAP} (Soil Moisture Active Passive Satellite)~\cite{MSL_SMAP} are public datasets originating from Incident Surprise Anomalies (ISA) and contain telemetry anomaly data from spacecraft monitoring systems, with 55 and 25 dimensions, respectively.

\textbf{SWaT} (Secure Water Treatment)~\cite{SWaT} is a dataset collected from a water treatment plant, containing 51 dimensions, including 7 days of normal operation and 4 days of artificially induced attack scenarios.

\textbf{WADI} (Water Distribution)~\cite{WADI} is an extended testbed of SWaT, involving 123 sensors and actuators. The dataset includes 14 days of normal operation and 2 days of attack scenarios.

\textbf{MBA} (MIT-BIH Supraventricular Arrhythmia Database)~\cite{MBA} is a popular large-scale dataset comprising electrocardiogram (ECG) recordings from four patients, including two types of arrhythmias (supraventricular premature beats and premature ventricular contractions).

\textbf{NAB} (Numenta Anomaly Benchmark)~\cite{NAB} is a dataset containing multiple univariate sub-datasets, such as ambient temperature and CPU usage.

\textbf{MSDS} (Multi-Source Distributed System)~\cite{MSDS} records CPU, memory, and load metrics from a distributed IT system consisting of one controller and four computing nodes.

The LF component employed in DRPAD is adapted from the AFMF framework, and we follow its original configuration when applying it. When integrating Transformer-based models with DRPAD, the values of discrete variates at prediction timestamps are not used as decoder inputs. Transformer-based architectures typically require decoder inputs at prediction timestamps to be initialized, often utilizing representations such as trend features derived from encoder inputs. This initialization strategy conflicts with the design of LF, which provides masked continuous variates and full discrete variates to the decoder. Therefore, following its original configuration, we abandon the use of discrete variates' values at prediction timestamps as decoder inputs and continue to use the initialization method of Transformer-based models when combining it with DRPAD.

\begin{table*}[!h]
\centering
\caption{Detailed Information of the Nine Benchmarks.}
\label{tab:benchmark_details}
\resizebox{\textwidth}{!}{
\begin{tabular}{lccccccc}
\toprule
Benchmark & Application & N (Dimensions) & Window Size & Train & Validation & Test & Anomalies (\%) \\
\midrule
SMD   & Server   & 38  & 720 & 566,724 & 141,681 & 708,420 & 4.16  \\
PSM   & Server   & 25  & 48  & 105,984 & 26,497  & 87,841  & 27.76 \\
MSL   & Space    & 55  & 24  & 46,653  & 11,664  & 73,729  & 10.72 \\
SMAP  & Space    & 25  & 720 & 108,146 & 27,037  & 427,617 & 13.13 \\
SWaT  & Water    & 51  & 720 & 396,000 & 99,000  & 449,919 & 11.98 \\
WADI  & Water    & 123 & 100 & 627,656 & 156,915 & 172,801 & 5.99  \\
MBA   & ECG      & 2   & 100 & 6,144   & 1,536   & 7,680   & 5.60  \\
NAB   & Various  & 1   & 360 & 2,325   & 807     & 4,032   & 0.60  \\
MSDS  & Server   & 2   & 720 & 249,168 & 62,293  & 14,457  & 3.24  \\
\bottomrule
\end{tabular}
}
\end{table*}

\bibliography{aaai2027}

\end{document}